\pdfoutput=1
\documentclass[10pt,twocolumn,letterpaper]{article}
\usepackage[T1]{fontenc}
\usepackage[pagenumbers]{cvpr}
\usepackage{graphicx,booktabs,amsmath,amssymb,microtype,xcolor,colortbl,placeins,balance,tabularx,multicol}
\definecolor{linkblue}{rgb}{0.12,0.35,0.48}
\definecolor{ourslight}{HTML}{EEF7FD}
\definecolor{oursrow}{HTML}{D6ECFA}
\usepackage[breaklinks,colorlinks,allcolors=linkblue]{hyperref}
\def\confName{Preprint}\def\confYear{2026}
\title{LoupeAD: Training-Free Matched-Window Retrieval\\for Few-Shot Industrial Anomaly Detection}
\author{Kaige Liang\textsuperscript{1}\qquad Zhongqi Zhang\textsuperscript{1}\\
\textsuperscript{1}The Hong Kong University of Science and Technology (Guangzhou)\\
{\tt\small \{kgliang033, zzhang871\}@connect.hkust-gz.edu.cn}}
\hypersetup{
  pdftitle={LoupeAD: Training-Free Matched-Window Retrieval for Few-Shot Industrial Anomaly Detection},
  pdfauthor={Kaige Liang, Zhongqi Zhang},
  pdfsubject={Few-shot industrial visual anomaly detection and localization},
  pdfkeywords={few-shot anomaly detection, LoupeAD, VisA, MVTec AD, DINOv2, DINOv3}
}

\makeatletter
\renewcommand{\paragraph}{\@startsection{paragraph}{4}{\z@}{1.3ex plus 0.4ex minus 0.2ex}{-0.8em}{\normalfont\normalsize\bfseries}}
\makeatother

\begin{document}
\raggedbottom
\maketitle

\begin{abstract}
Few-shot industrial inspection must localize defects from a handful of normal images, yet frozen-feature detectors such as AnomalyDINO resize the whole image to a fixed input, so a pinhole or broken trace can occupy less than one patch.
Upscaling the whole image restores resolution but still encodes each patch in the context of the entire object.
We find that local framing matters: nearest-neighbor retrieval separates defects best when query and normal patches are encoded from the same local windows.
LoupeAD encodes four overlapping corner windows of each query and reference with a frozen DINOv3-B/16, retrieves cosine nearest neighbors from a shared bank, and refines the stitched map with RGB-guided filtering; one additional crop refines the image score.
At comparable encoder FLOPs, the windows raise four-shot pixel average precision (AP) over $896^2$ whole-image retrieval from 59.77\% to 62.55\% on VisA and cover more defects under 200 pixels on both VisA and MVTec AD.
Averaged over 1--8 shots and without training, LoupeAD reaches 61.02\% pixel AP and 95.95\% image AUROC on VisA-12 and 71.04\% and 97.65\% on MVTec AD-15.
Code, splits, and demo are available at \url{https://github.com/kaigeliang/LoupeAD}.
\end{abstract}

\section{Introduction}\label{sec:intro}
\begin{figure*}[t]
\centering
\includegraphics[width=0.95\textwidth]{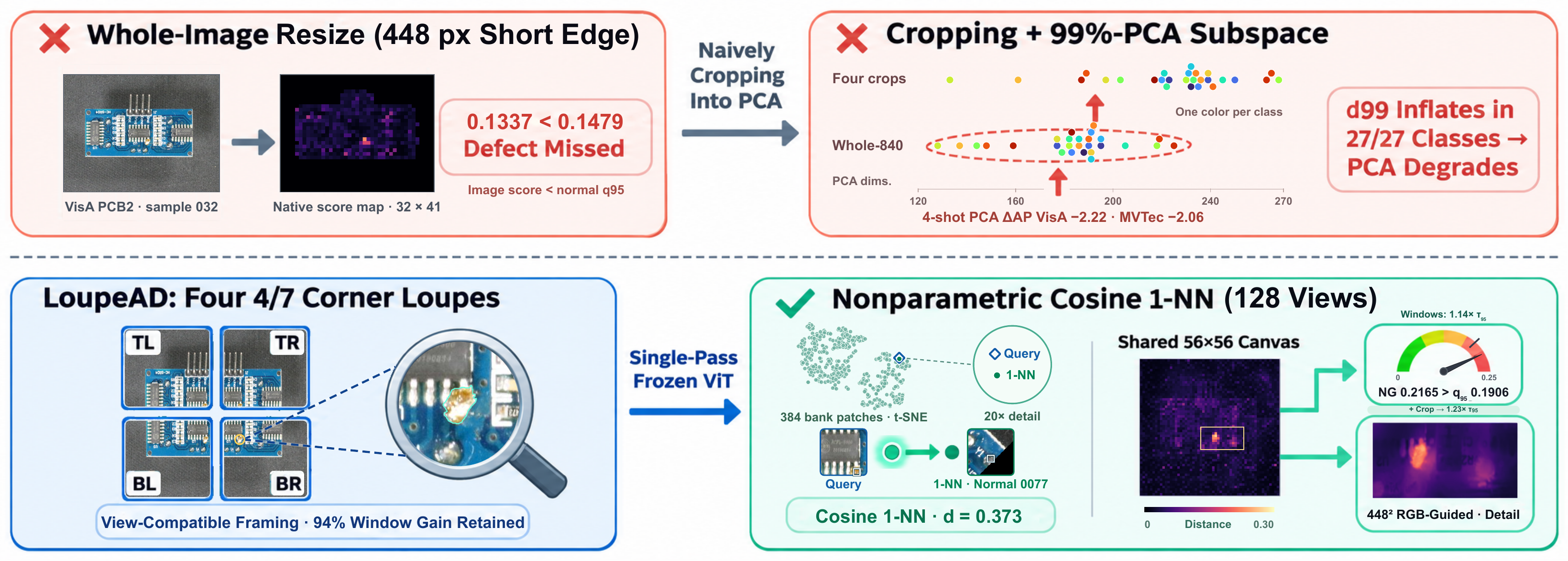}\vspace{-3pt}
\caption{\textbf{Four matched windows recover a broken trace missed by whole-image retrieval.} On \texttt{VisA pcb2/032}, resizing to a 448-pixel short edge yields a score below the cutoff. The spectrum panel compares four crops with Whole-840 across 27 categories. Four matched windows flag the defect ($s=0.2165>\tau_{95}=0.1906$), RGB guidance aligns the map to the trace, and the crop raises the alarm ratio from $1.14\times$ to $1.23\times$.}
\label{fig:teaser}
\vspace{-7pt}
\end{figure*}

A new inspection line may have only a handful of defect-free reference images per product. Template differencing and normal-only autoencoders confuse pose, background, and glare with defects (Sec.~\ref{sec:baselines}). Frozen self-supervised features remove much of this sensitivity: AnomalyDINO~\cite{anomalydino} scores each query patch by its distance to the nearest normal patch from DINOv2~\cite{dinov2}, and SubspaceAD~\cite{subspacead} scores the residual from a principal component analysis (PCA) subspace. Both encode a resized whole image, so a broken copper trace can occupy less than one patch and vanish from the score grid (Fig.~\ref{fig:teaser}). AnomalyDINO's PCA foreground mask can also discard valid regions when the material fills the frame, as in the texture categories of MVTec AD~\cite{mvtec}.

The obvious remedy is to upscale the whole image, but resolution is only part of the problem. Self-attention encodes every patch in the context of its view, so a normal patch is a useful exemplar only if it was encoded under comparable framing. With DINOv2 held fixed and equal bank capacity, matching query and reference framing yields a 12.76-point interaction in pixel AP on VisA~\cite{visa}. Downsampling each photograph before cropping retains about 94\% of the windowing gain, so the effect does not come from extra source pixels alone (Sec.~\ref{sec:mechanism}). Matched windows also broaden the normal feature spectrum, which favors exemplar retrieval over a PCA residual.

Our comparison begins with Template Difference and official AnomalyDINO as baselines. Our windowed variant, \emph{AnomalyDINO + windows}, keeps the frozen DINOv2-S/14 encoder and matches four query windows to normal windows at the same scale (Tables~\ref{tab:main} and~\ref{tab:percat}). The full \textbf{LoupeAD} extension uses a frozen DINOv3-B/16~\cite{dinov3}, RGB-guided localization~\cite{guidedfilter}, and a fifth crop for the image score. Its pixel map uses only the four corner windows.

With the encoder fixed, four windows reach 62.55\% four-shot pixel AP on VisA, compared with 59.77\% for an $896^2$ whole image at similar encoder FLOPs, and cover more defects under 200 pixels on VisA and MVTec AD. Under the same FLOP budget, frozen cross-dataset selection keeps the four-window layout. Averaged over 1--8 shots, LoupeAD reaches 61.02\% pixel AP on VisA-12 and 71.04\% on MVTec AD-15 without training, and a 20-normal cutoff lowers the VisA Core-6 false-positive rate from 15.3\% for AnomalyDINO to 10.5\%.

\begin{itemize}\itemsep=0.5pt\parskip=0pt\topsep=2pt
\item An analysis showing that frozen-feature retrieval misses small defects because of coarse sampling and incompatible framing, with controls at matched encoders, bank capacity, and encoder FLOPs (Secs.~\ref{sec:mechanism} and~\ref{sec:matched}).
\item LoupeAD, a training-free detector that combines matched-window retrieval, RGB-guided localization, and a crop-refined image score (Sec.~\ref{sec:method}).
\item An evaluation from classical and zero-shot baselines to controlled ablations, budget-matched parameter selection, calibrated alarms, and categorized failures (Sec.~\ref{sec:experiments}).
\end{itemize}

\section{Related Work}\label{sec:related}
\paragraph{Benchmarks and normality modeling.}
MVTec AD~\cite{mvtec} and VisA~\cite{visa} provide image labels and pixel masks across industrial objects and textures. Real-IAD~\cite{realiad} adds multiple views of inspected products, and MVTec AD~2~\cite{mvtecad2} extends evaluation to more challenging inspection conditions. PaDiM~\cite{padim} models normal patch embeddings with spatially indexed Gaussians, and PatchCore~\cite{patchcore} stores a coreset of normal patches for retrieval. CutPaste~\cite{cutpaste} learns from pasted patch perturbations, while DRAEM~\cite{draem} couples reconstruction and discrimination through synthetic defects. EfficientAD~\cite{efficientad} distills patch descriptors into a fast student for millisecond inference. In few-shot inspection, only a handful of normal images are available to represent variation within each product category.

\paragraph{Frozen features and prompt learning.}
WinCLIP+~\cite{winclip} combines multiscale CLIP~\cite{clip} windows with normal references. AnomalyCLIP~\cite{anomalyclip} learns object-agnostic prompts on auxiliary data, and ReMP-AD~\cite{rempad} retrieves visual tokens to guide multimodal prompt fusion. Segment Anything (SAM)~\cite{sam} supplies promptable foreground masks. Self-supervised DINOv2~\cite{dinov2} and DINOv3~\cite{dinov3} provide dense descriptors for normality modeling. AnomalyDINO~\cite{anomalydino} searches rotation-augmented reference tokens, and SubspaceAD~\cite{subspacead} fits a PCA subspace retaining 99\% of the variance. UniVAD~\cite{univad} compares components and their relations, while VisionAD~\cite{visionad} augments support and query views for multilayer nearest-neighbor search. FastRef~\cite{fastref} refines normal prototypes, and DictAS~\cite{dictas} learns a class-generalizable dictionary. FoundAD~\cite{foundad} trains an adaptation head on frozen features, and GATE-AD~\cite{gatead} trains a graph model for each product category.

\paragraph{Local views and boundary refinement.}
Divide and Conquer~\cite{tiles} ensembles tiled PatchCore banks, and HiAD~\cite{hiad} combines features from two spatial scales. CostFilter-AD~\cite{costfilterad} learns to refine a cost volume, while guided image filtering~\cite{guidedfilter} transfers edges from the query image in linear time. Unlike tiled ensembles that keep one bank per tile, LoupeAD pools windows from all positions into one shared bank, requires queries and references to share the same framing, and applies RGB guidance to the stitched map.

\section{Why Whole-Image Retrieval Misses Small Defects}\label{sec:mechanism}
\begin{figure*}[t]
\centering
\includegraphics[width=0.97\textwidth]{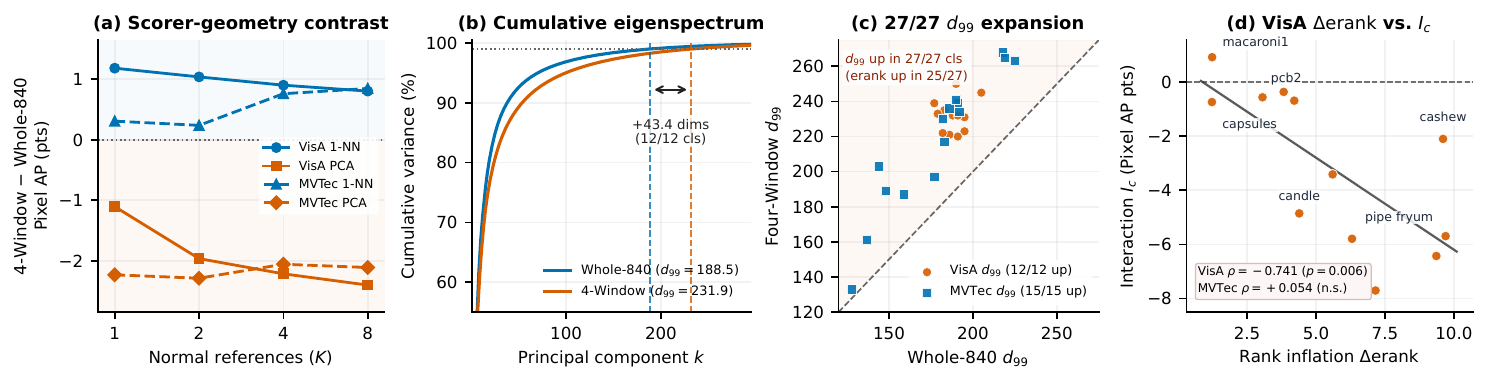}\vspace{-6pt}
\caption{\textbf{Windowing broadens the normal spectrum and favors cosine 1-NN.} (a) Four-Window minus Whole-840 pixel AP with cosine 1-NN and 99\%-variance PCA on frozen DINOv2-S/14 at each shot budget. (b,c) The 99\%-variance dimension $d_{99}$ increases in 27/27 VisA and MVTec AD categories, and effective rank $\operatorname{erank}$ increases in 25/27. (d) On VisA, $\Delta\operatorname{erank}$ correlates with the category-level interaction $I_c$ ($\rho=-0.741$, $p=0.006$).}
\label{fig:spectral}
\vspace{-7pt}
\end{figure*}

We retain AnomalyDINO's frozen \texttt{dinov2\_vits14} encoder, \texttt{agnostic} mask, eight reference rotations at $45^\circ$ intervals, and shared reference draws. Replacing the whole image at a 448-pixel short edge with four $4/7$ corner crops ($448^2$ each, $32K$ views) raises 4-shot pixel AP from 40.02\% to 48.78\% on VisA-12 and from 48.04\% to 54.03\% on MVTec AD.

\subsection{Sampling Density}\label{sec:density}
A whole-image grid assigns each small defect to few patches. On VisA, the four windows gain 9.86 points of component coverage at 1\% pixel FPR for defects up to 200 pixels, the size bin with the largest gain (Table~\ref{tab:app:coverage}). Upscaling the whole image to 840 pixels yields 3,600 patches, comparable to the 4,096 window patches, yet the windows still add 0.24--1.18 pixel AP points with cosine 1-NN at every shot budget (Fig.~\ref{fig:spectral}a). Density alone therefore does not explain the gain.

\subsection{View-Compatible Framing}\label{sec:controlled}
Denser local sampling recovers most of the gain after input downsampling. Resizing the photograph to $448^2$ before cropping and resizing the four windows to the encoder input retains 94.3\% of the native-source pixel AP gain on VisA and 94.0\% on MVTec AD. The same control retains 71.7\% on MVTec AD with WideResNet-50-2 (Table~\ref{tab:app:three}).

A denser query grid is most effective when references share its framing. At the same bank capacity of $8{,}192K$ tokens, cropped VisA queries reach 47.10\% pixel AP with cropped references and 39.84\% with whole-image references. The framing interaction is $+12.76$ points on VisA and $+4.56$ on MVTec AD (Table~\ref{tab:app:cross}). Matching window geometry gives query and reference patches similar context.

\subsection{Scorer Choice}\label{sec:spectral}
The same geometry change lowers pixel AP by 1.11--2.40 points for a 99\%-variance PCA residual~\cite{subspacead}, and all eight paired confidence intervals for the scorer interaction lie below zero (Fig.~\ref{fig:spectral}a and Table~\ref{tab:scoreeffect}). The windows encode patches with less of the whole object's layout, so the normal spectrum broadens: mean $d_{99}$ rises from 188.5 to 231.9 on VisA and from 178.6 to 217.5 on MVTec AD, effective rank increases in 25 of 27 categories, and VisA categories with larger rank increases show a more negative interaction ($\rho=-0.741$, $p=0.006$, Fig.~\ref{fig:spectral}b--d, Table~\ref{tab:app:spectral}). Fixing the cropped PCA rank recovers only 0.27 of the 3.14-point loss (Table~\ref{tab:app:fixed_rank}), so cropping changes which directions PCA treats as normal. LoupeAD therefore scores each query patch against individual normal exemplars from compatible windows with cosine nearest-neighbor retrieval.

\section{LoupeAD}\label{sec:method}
\begin{figure*}[t]
\centering
\includegraphics[width=0.93\textwidth]{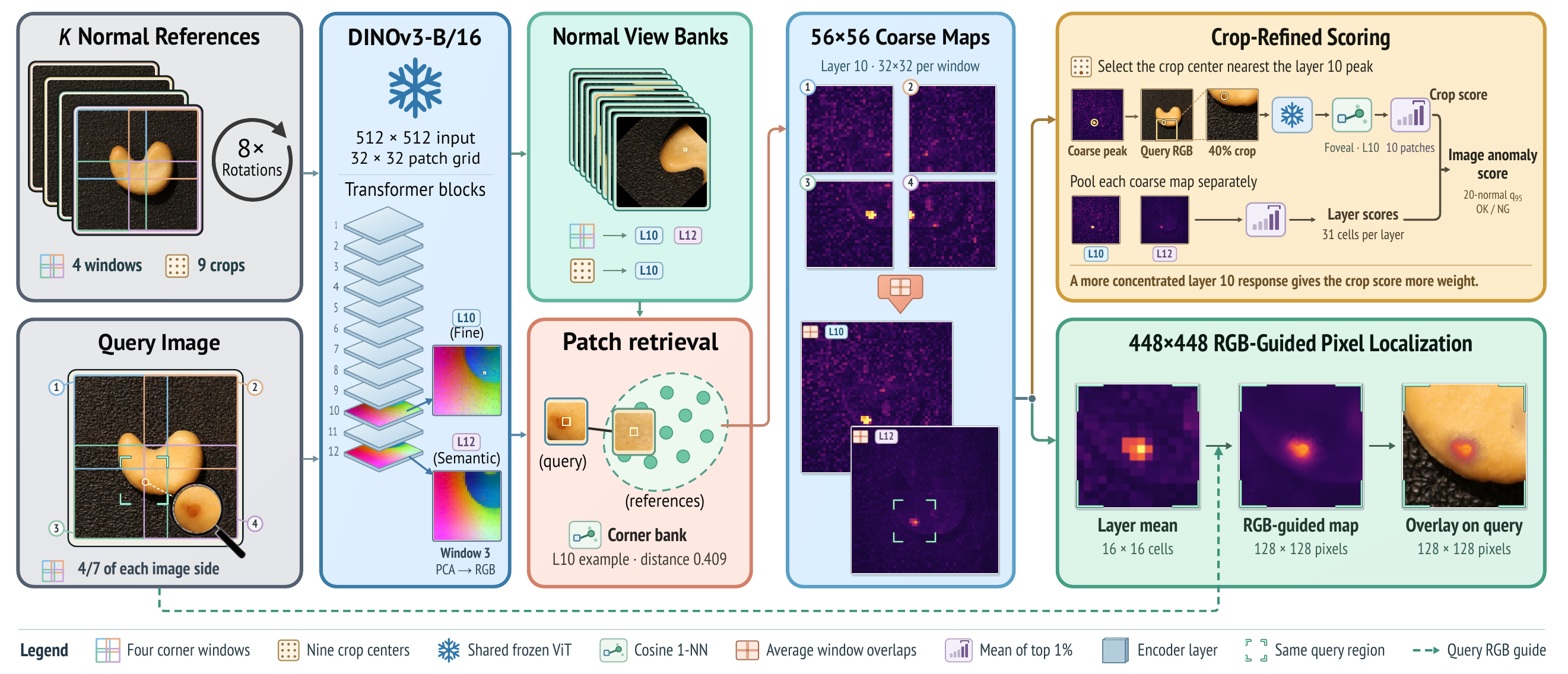}\vspace{-3pt}
\caption{\textbf{LoupeAD} (\texttt{VisA cashew/000}). A shared frozen DINOv3-B/16 encodes eight rotations of each normal reference's four $4/7$ corner windows (\texttt{L10}, \texttt{L12}) and nine 40\% crops (\texttt{L10}). Cosine 1-NN distances from the query windows are stitched into $56{\times}56$ layer maps, whose mean feeds $448{\times}448$ RGB-guided localization. The image score adds the 40\% crop nearest the \texttt{L10} peak, weighted by the coarse \texttt{L10} upper-tail contrast (Eq.~\eqref{eq:foveated}). The 20-normal $q_{95}$ sets the OK/NG cutoff.}
\label{fig:method}
\vspace{-7pt}
\end{figure*}

Given $K\in\{1,2,4,8\}$ normal references and a query image $I$, LoupeAD retrieves patches from matched windows with frozen, mask-free DINOv3-B/16~\cite{dinov3} and returns the complete $448^2$ pixel map from a single four-window pass (Fig.~\ref{fig:method}). One additional crop refines the image score, and 20 calibration normals set the OK/NG threshold (Algorithm~\ref{alg:loupead}, Table~\ref{tab:app:hyper}).

\subsection{Matched-Window Banks}
To resolve sub-patch flaws without exhaustive sliding-window tiling, we extract four corner-anchored peripheral windows of size $\operatorname{round}(\frac{4}{7}W)\times\operatorname{round}(\frac{4}{7}H)$ from any $W\times H$ image. Adjacent windows overlap by $1/7$ along each axis for seamless center coverage. Each window is resized to $512^2$ for the stride-16 encoder ($448^2$ for stride-14 DINOv2 in the controlled study), giving a $32\times32$ patch grid. Since $32/(4/7)=56$, the four grids align onto an exact $56\times56$ canvas with an 8-cell overlap band, giving an exact $8\times8$ pixel cell size on the $448^2$ evaluation grid.

\paragraph{Rotation-augmented banks.}
Each reference contributes four peripheral windows rotated in eight $45^\circ$ steps. We encode these once into $\ell_2$-normalized banks $\mathcal{B}^{(\ell)}$ of $32K$ views at blocks $\ell\in\{10,12\}$. The crop branch indexes $72K$ additional block-10 views from a $3\times3$ grid of 40\% anchors at the same rotations. A mean-pooled unit descriptor per view supports top-four view selection per reference.

\subsection{Mask-Free Scoring}
At test time, the query's four peripheral windows pass through the frozen ViT as one batch. Each normalized token $z_p^{(\ell)}$ at block $\ell$ receives the cosine distance to its nearest bank token
\begin{equation}\vspace{-3pt}
  d^{(\ell)}(p) = 1 - \max_{b \in \mathcal{B}^{(\ell)}} \langle z_p^{(\ell)}, b \rangle.
  \label{eq:1nn}\vspace{-3pt}
\end{equation}

LoupeAD scatter-averages the four $32\times32$ distance grids onto $56\times56$ canvases $M^{(10)}$ and $M^{(12)}$ with \textbf{uniform unit spatial weights}. Within one 12-block pass, intermediate block $\ell{=}10$ preserves sharp local contrast before final-block attention smooths isolated peaks into global context, whereas final block $\ell{=}12$ strengthens semantic part invariance. Using the uniform top-1\% tail operator $T_{1\%}$ ($k=31$ of $56^2=3{,}136$ canvas cells), the four-window score is $b_{10} = T_{1\%}(M^{(10)})$.

\paragraph{Crop-refined image score.}
Corner windows leave no view centered on the part, and averaging 31 coarse cells can dilute a pinhole response. We therefore add one finer view at the strongest coarse response and weight it with a fixed concentration ratio that has no learned weights. Writing $T_k$ for the mean of the top $k$ scores on $M^{(10)}$, we set
\begin{equation}\vspace{-3pt}
  g=\begin{cases}1-T_{125}/T_4,&T_4>10^{-12},\\0,&T_4\le 10^{-12}.\end{cases}
  \label{eq:conc}\vspace{-3pt}
\end{equation}
For nonnegative scores, $0\le g\le 1-4/125=0.968$. We extract the single $40\%$ query crop nearest $\arg\max M^{(10)}$ and encode it at $512^2$ with the same ViT. Each query patch matches block-10 tokens from the four most similar crop views per reference. The same top-1\% operator ($10$ of $32^2{=}1{,}024$ tokens) gives $f = T_{1\%}(F^{(10)})$. Setting $\bar{b} = \sqrt{b_{10}\,b_{12}}$ where $b_{12} = T_{1\%}(M^{(12)})$, LoupeAD combines both scales through a nested geometric mean
\begin{equation}\vspace{-3pt}
  s(I) = \sqrt{\,b_{10}\cdot\Big(f^{\,g}\;\bar{b}^{\,1-g}\Big)\,}.
  \label{eq:foveated}\vspace{-3pt}
\end{equation}
When the upper-tail scores are nearly equal, $g$ is small and the two peripheral layers dominate. A few standout scores increase the weight on the crop. Changing the constants 125 and 4 moves image AUROC by at most 0.10 points (Table~\ref{tab:app:foveation}). Ranking uses $s(I)$, and the OK/NG alarm flags $s(I)>\tau_{95}$ using the 95th percentile of 20 calibration normals.

\subsection{Training-Free RGB-Guided Localization}
The pixel map uses only the four-window pass, $M_{\mathrm{coarse}}=\frac{1}{2}(M^{(10)}+M^{(12)})$. Because Gaussian smoothing after bilinear upsampling (\texttt{Bilin.+$\sigma{=}4$}) spreads thin responses across boundaries, we upsample $M_{\mathrm{coarse}}$ to $\tilde{M}\in\mathbb{R}^{448\times448}$ by nearest neighbor and refine it with the three-channel query image $I_{\mathrm{RGB}}\in[0,1]^{448\times448\times3}$ using Guided Image Filtering~\cite{guidedfilter}
\begin{equation}\vspace{-3pt}
  M_{\mathrm{pix}} = \operatorname{GuidedFilter}\!\left(I_{\mathrm{RGB}},\,\tilde{M};\,r{=}8,\,\epsilon{=}0.04^2\right),
  \label{eq:guided}\vspace{-3pt}
\end{equation}
where $r{=}8$ equals one canvas cell on the evaluation grid. The fixed $\epsilon{=}0.04^2$ sets the regularization. The filter sharpens defect boundaries in $O(HW)$ time with no learned weights and leaves $s(I)$ and $\tau_{95}$ unchanged. Because the crop affects only $s(I)$, every pixel-level comparison with whole-image retrieval uses the four-window encoder budget.

\section{Experiments}\label{sec:experiments}
\subsection{Experimental Setup}
\paragraph{Benchmarks and splits.}
We evaluate VisA-12~\cite{visa} (2,162 official \texttt{1cls} test images) and MVTec AD-15~\cite{mvtec} (1,725 test images across 10 object and five texture categories). VisA Core-6 includes \texttt{candle}, \texttt{capsules}, \texttt{cashew}, \texttt{chewinggum}, \texttt{fryum}, and \texttt{pipe\_fryum}, with 360 normal and 600 anomalous test images. For these benchmarks, we reserve the first 20 sorted normal training images per category exclusively for calibration and draw $K\in\{1,2,4,8\}$ references from the remaining normals using shared manifests and seeds 0, 1, and 2. For each draw and scoring method, the linear 95th percentile of the calibration scores sets $\tau_{95}$. The reserved images are excluded from model fitting and all reference banks under this protocol.

Official VisA and MVTec AD test results informed our default window geometry, spatial weights and pixel refinement. Those scores describe development performance even with normal-only alarm calibration. Section~\ref{sec:ablation} distinguishes label-based transfers from selection on training-normal CutPaste images. We held the historical default fixed for six single-view Real-IAD categories~\cite{realiad} (4,050 test images, seed~0; Sec.~\ref{sec:qualitative}).

\paragraph{Baselines and metrics.}
Template Difference resizes the short edge to 448 pixels and selects the reference with the smallest $56^2$ RGB mean squared error. It scores the top 1\% of a $448^2$ absolute RGB difference map after Gaussian smoothing with $\sigma{=}4$. We reproduce official AnomalyDINO~\cite{anomalydino} using \texttt{dinov2\_vits14}, a 448-pixel short edge, the \texttt{agnostic} PCA mask, and eight reference rotations at $45^\circ$ intervals. Its controlled counterpart, AnomalyDINO + windows, keeps that encoder, mask, and rotations, crops four $448^2$ windows, interpolates final-block window maps onto $448^2$, applies the whole-image PCA mask and Gaussian blur with $\sigma{=}4$, and averages the top 1\% of pixels. LoupeAD uses $512^2$ windows and unit spatial weights. Appendix~\ref{app:p1p2} details implementation and the ECC alignment, Conv-AE, and AnomalyCLIP comparisons.

Image AUROC and AP use raw scores before thresholding. Pixel metrics use a common $448^2$ grid, one score scale across test images within a category, and all-zero masks for normal images. DictAS uses its native transductive normalization across a category's test images. We average categories equally within each seed and compute the mean and sample SD across seeds. AUPRO@0.30 integrates overlap across 8-connected defect regions up to 0.30 pixel false-positive rate (FPR) and normalizes by 0.30. Image FPR and recall use the normal-calibrated $q_{95}$ cutoff.

\subsection{From Classical to Foundation Baselines}\label{sec:baselines}
\begin{table}[t]\centering\scriptsize\setlength{\tabcolsep}{3pt}
\caption{\textbf{Historical VisA-12 baseline comparison.} Square $448^2$ inputs, equal category means (\%). Template uses four references at seed~17; AnomalyDINO averages four references at seeds~17/29/43. AnomalyCLIP uses MVTec-trained prompts. Conv-AE fits normal images. The cutoff uses 100 held-out normals. Table~\ref{tab:main} uses seeds~0/1/2 and 20 calibration normals (Table~\ref{tab:app:p1}, Appendix~\ref{app:clip}).}\label{tab:baselines}
\begin{tabular*}{\columnwidth}{@{\extracolsep{\fill}}lrrrrr@{}}\toprule
Method & I-AUC & P-AUC & P-AP & Recall & FPR\\\midrule
Template difference & 64.72 & 83.65 & 6.30 & 13.42 & 5.16\\
Template + ECC & 70.78 & 85.20 & 12.75 & 24.17 & 5.08\\
Conv-AE & 78.22 & 81.97 & 8.01 & 35.50 & \textbf{4.69}\\
AnomalyCLIP (zero-shot) & 82.10 & 95.47 & 21.31 & 50.92 & 6.00\\
AnomalyDINO (4-shot) & \textbf{91.62} & \textbf{98.26} & \textbf{41.58} & \textbf{70.92} & 7.68\\\bottomrule
\end{tabular*}\vspace{-6pt}\end{table}

Under the historical protocol (Table~\ref{tab:baselines}), pose shifts, background edges and glare limit template differencing to 64.72\% image AUROC. ECC registration raises it to 70.78\%. Conv-AE ranks images better (78.22\%) but localizes poorly (8.01\% pixel AP). Zero-shot AnomalyCLIP reaches 82.10\% image AUROC and four-shot AnomalyDINO reaches 91.62\%. Under the few-shot protocol, four-shot VisA-12 Template and AnomalyDINO reach 62.39\% and 92.28\%, respectively (Table~\ref{tab:main}). The reference draws and input geometry differ between these comparisons.

\subsection{Matched Windows versus Whole-Image Upscaling}\label{sec:matched}
\begin{table}[t]\centering\scriptsize\setlength{\tabcolsep}{2.6pt}
\caption{\textbf{Matched DINOv3-B/16 controls at four shots.} Three-seed means (\%). All rows share blocks 10/12, eight reference rotations, and the $448^2$ evaluation grid. Whole-image and window rows use RGB guidance; PCA and PatchCore-style rows use Gaussian blur. GFLOPs count the query encoder, and ms is the mean score-and-map time on 120 Core-6 queries (shared A6000). Cov.\ is VisA component coverage for defects $\le$200 pixels at 1\% pixel FPR (Tables~\ref{tab:app:same_enc}, \ref{tab:app:coverage_v3}, and~\ref{tab:app:res_cost}).}\label{tab:matched}
\begin{tabular*}{\columnwidth}{@{\extracolsep{\fill}}lrrrrr@{}}\toprule
Method & GFLOPs & ms & V-AP & Cov. & M-AP\\\midrule
Whole-$512^2$ & 215.0 & 81.7 & 55.37 & 68.85 & 70.60\\
Whole-$896^2$ & 901.0 & 159.9 & 59.77 & 73.07 & 72.32\\
Whole-$1024^2$ & 1,321.5 & 207.9 & 60.02 & 71.95 & 71.84\\
PCA-$512^2$ & 215.0 & -- & 45.98 & 58.77 & 63.36\\
PatchCore-style $512^2$ & 215.0 & -- & 42.55 & 32.95 & 64.92\\
\rowcolor{oursrow}\textbf{Four windows (ours)} & 860.1 & 200.2 & 62.55 & \textbf{75.91} & 72.40\\
Nine windows ($3\times3$) & 1,935.3 & 503.4 & \textbf{63.03} & -- & \textbf{73.30}\\\bottomrule
\end{tabular*}\vspace{-6pt}\end{table}

Table~\ref{tab:matched} tests whether the gain is simply resolution. Whole-$896^2$ produces the same $56^2$ grid as the stitched windows at similar encoder FLOPs (901 vs.\ 860 GFLOPs), and Whole-$1024^2$ matches the 4,096 raw patches. Four windows reach 62.55\% VisA pixel AP versus 59.77\% and 60.02\%, and cover 75.91\% of defect components up to 200 pixels versus 73.07\% and 71.95\%. On MVTec AD, small-defect coverage is 74.61\% versus 70.07\% and 69.76\% (Table~\ref{tab:app:coverage_v3}), while pixel AP nearly ties Whole-$896^2$ (72.40\% vs.\ 72.32\%) and the whole image ranks images slightly better (98.48\% vs.\ 98.15\% AUROC). PCA residuals at $512^2$ or $672^2$ and PatchCore-style scoring on the same encoder trail by 13.63--20.01 pixel AP points on VisA. Despite fewer FLOPs, the window pass takes 200.2\,ms versus 159.9\,ms for Whole-$896^2$, so its benefit is localization at a comparable encoder budget rather than speed. Nine windows add 0.48 and 0.90 pixel AP points on VisA and MVTec AD at $2.25\times$ the encoder FLOPs and $2.5\times$ the latency (Sec.~\ref{sec:ablation}).

\subsection{Comparison with Published Methods}
\begin{table*}[t]
\centering\scriptsize\setlength{\tabcolsep}{3.0pt}\renewcommand{\arraystretch}{0.92}
\caption{\textbf{Few-shot detection and localization on VisA and MVTec AD.} The upper panel gives 4-shot and equal-weight all-shot means ($K\in\{1,2,4,8\}$, seeds 0--2 unless marked). AnomalyDINO + windows adds matched windows to AnomalyDINO on the same DINOv2-S/14 encoder, and LoupeAD w/o crop omits the crop-refined image score. Bold marks the best value per benchmark, and italics denote auxiliary supervision or per-budget training. The lower panel gives Core-6 means $\pm$ sample SD. Scores are percentages. I-/P-AUC denote image/pixel AUROC, P-AP denotes pixel average precision, and PRO@.30 denotes AUPRO at 30\% pixel FPR.}
\label{tab:main}
\begin{tabularx}{\textwidth}{l>{\raggedright\arraybackslash}Xrrrrrrrr}\toprule
& & \multicolumn{4}{c}{4-Shot (3-seed mean, \%)} & \multicolumn{4}{c}{All-Shot Mean ($K\in\{1,2,4,8\}$, \%)}\\
\cmidrule(lr){3-6}\cmidrule(l){7-10}
Method & Backbone (Regime) & I-AUC$\uparrow$ & P-AUC$\uparrow$ & P-AP$\uparrow$ & PRO@.30$\uparrow$ & I-AUC$\uparrow$ & P-AUC$\uparrow$ & P-AP$\uparrow$ & PRO@.30$\uparrow$\\\midrule
\multicolumn{10}{l}{\itshape VisA-12 (2,162 test images, 3-seed mean)}\\
Template Difference & Pixel $L_1$ (Training-Free) & 62.39 & 83.77 & 6.91 & 51.77 & 61.87 & 83.46 & 6.19 & 51.26\\
HiAD + PatchCore~\cite{hiad} & Memory bank / WideResNet-50-2 & 79.95 & 96.53 & 30.66 & 92.27 & 76.86 & 96.27 & 26.97 & 90.69\\
D\&C + PatchCore~\cite{tiles} & Memory bank / WideResNet-50-2 & 83.31 & 96.72 & 31.79 & 85.58 & 80.95 & 96.17 & 28.45 & 83.95\\
WinCLIP+~\cite{winclip} & VLM / CLIP-L (Training-Free) & 86.79 & 94.54 & 22.20 & 82.34 & 85.18 & 94.40 & 20.47 & 82.01\\
AnomalyDINO~\cite{anomalydino} & DINOv2-S (\texttt{agnostic}, Training-Free) & 92.28 & 97.93 & 40.02 & 92.87 & 91.35 & 97.77 & 39.14 & 92.38\\
SubspaceAD~\cite{subspacead} & 99\%-PCA / DINOv2-G 1.1B (Free) & 94.97 & 98.45 & 41.53 & 96.13 & 94.43 & 98.36 & 40.19 & \textbf{95.88}\\
\emph{DictAS}~\cite{dictas} & \emph{Auxiliary supervision / CLIP-L} & \emph{91.48} & \emph{98.71} & \emph{39.33} & \emph{91.16} & \emph{89.86} & \emph{98.48} & \emph{36.98} & \emph{90.39}\\
\emph{FoundAD}~\cite{foundad} (\emph{seed~0})$^\ddagger$ & \emph{Trained / DINOv3-B (8--16\,h/budget)} & \emph{94.59} & \emph{98.58} & \emph{46.47} & \emph{94.98} & \emph{94.20} & \emph{98.46} & \emph{44.73} & \emph{94.55}\\
\emph{GATE-AD}~\cite{gatead} & \emph{Graph neural network / frozen DINOv3-B} & \emph{96.00} & \emph{98.12} & \emph{39.81} & \emph{94.81} & \emph{95.18} & \emph{97.85} & \emph{38.11} & \emph{94.17}\\
\rowcolor{ourslight}AnomalyDINO + windows & DINOv2-S (\texttt{agnostic}, $32K$ views) & 93.80 & 98.42 & 48.78 & 95.32 & 92.89 & 98.30 & 47.59 & 94.91\\
\rowcolor{ourslight}LoupeAD w/o crop & DINOv3-B (Mask-Free, $32K$ views) & 95.73 & \textbf{99.06} & \textbf{62.56} & \textbf{96.23} & 95.09 & \textbf{98.95} & \textbf{61.02} & 95.84\\
\rowcolor{oursrow}\textbf{LoupeAD (Ours)} & \textbf{DINOv3-B (Mask-Free, $104K$ views)} & \textbf{96.64} & \textbf{99.06} & \textbf{62.56} & \textbf{96.23} & \textbf{95.95} & \textbf{98.95} & \textbf{61.02} & 95.84\\\midrule
\multicolumn{10}{l}{\itshape MVTec AD-15 (1,725 test images: 10 object + 5 full-frame texture categories, 3-seed mean)}\\
Template Difference & Pixel $L_1$ (Training-Free) & 65.89 & 78.98 & 17.70 & 53.20 & 65.56 & 78.05 & 17.05 & 51.73\\
WinCLIP+~\cite{winclip} & VLM / CLIP-L (Training-Free) & 95.36 & 94.56 & 42.21 & 85.79 & 94.72 & 94.34 & 41.43 & 85.47\\
AnomalyDINO~\cite{anomalydino} & DINOv2-S (\texttt{agnostic}, Training-Free) & 97.59 & 81.21 & 48.04 & 71.88 & 96.98 & 81.08 & 47.47 & 71.60\\
SubspaceAD~\cite{subspacead} & 99\%-PCA / DINOv2-G 1.1B (Free) & 97.96 & 97.91 & 61.68 & 95.12 & 97.22 & 97.78 & 60.41 & 94.92\\
\rowcolor{ourslight}AnomalyDINO + windows & DINOv2-S (\texttt{agnostic}, $32K$ views) & 96.40 & 82.19 & 54.03 & 72.81 & 95.63 & 82.06 & 53.11 & 72.54\\
\rowcolor{ourslight}LoupeAD w/o crop$^\dagger$ & DINOv3-B (Mask-Free, $32K$ views) & 98.15 & \textbf{98.15} & \textbf{72.40} & \textbf{96.13} & 97.42 & \textbf{97.99} & \textbf{71.04} & \textbf{95.75}\\
\rowcolor{oursrow}\textbf{LoupeAD (Ours)}$^\dagger$ & \textbf{DINOv3-B (Mask-Free, $104K$ views)} & \textbf{98.43} & \textbf{98.15} & \textbf{72.40} & \textbf{96.13} & \textbf{97.65} & \textbf{97.99} & \textbf{71.04} & \textbf{95.75}\\\midrule
\multicolumn{10}{l}{\itshape VisA Core-6 Subset (\texttt{candle, capsules, cashew, chewinggum, fryum, pipe\_fryum}; 960 test images)}\\
Template Difference & Pixel $L_1$ (Training-Free) & 62.71 & 78.63 & 11.12 & 48.77 & 62.81 & 78.41 & 9.89 & 48.35\\
WinCLIP+~\cite{winclip} & VLM / CLIP-L (Training-Free) & 93.38 & 94.69 & 27.60 & 87.03 & 92.92 & 94.61 & 27.28 & 86.74\\
AnomalyDINO~\cite{anomalydino} & DINOv2-S (\texttt{agnostic}, Training-Free) & 96.51 & 98.08 & 46.87 & 95.54 & 96.06 & 97.98 & 46.00 & 95.43\\
\emph{GATE-AD}~\cite{gatead} & \emph{Graph neural network / frozen DINOv3-B} & \emph{\textbf{98.54}} & \emph{98.49} & \emph{42.56} & \emph{97.12} & \emph{98.21} & \emph{98.22} & \emph{41.11} & \emph{96.94}\\
\rowcolor{ourslight}AnomalyDINO + windows & DINOv2-S (\texttt{agnostic}, $32K$ views) & 97.00 & 98.62 & 55.68 & 96.87 & 96.74 & 98.52 & 54.27 & 96.72\\
\rowcolor{ourslight}LoupeAD w/o crop & DINOv3-B (Mask-Free, $32K$ views) & 97.60 & \textbf{99.26} & \textbf{70.91} & \textbf{97.41} & 97.43 & \textbf{99.19} & \textbf{69.58} & \textbf{97.24}\\
\rowcolor{oursrow}\textbf{LoupeAD (Ours)} & \textbf{DINOv3-B (Mask-Free, $104K$ views)} & 98.45 & \textbf{99.26} & \textbf{70.91} & \textbf{97.41} & \textbf{98.30} & \textbf{99.19} & \textbf{69.58} & \textbf{97.24}\\\midrule
\end{tabularx}\par\nointerlineskip
\setlength{\tabcolsep}{2.2pt}
\begin{tabularx}{\textwidth}{>{\raggedright\arraybackslash}Xrrrrrrrr}
\textit{VisA Core-6 stability} & \multicolumn{4}{c}{Image AUROC ($\text{mean}\pm\text{SD}$, \%)} & \multicolumn{4}{c}{Pixel AUROC ($\text{mean}\pm\text{SD}$, \%)}\\
\cmidrule(lr){2-5}\cmidrule(l){6-9}
Method & 1-shot & 2-shot & 4-shot & 8-shot & 1-shot & 2-shot & 4-shot & 8-shot\\
Template Difference & $61.36\pm0.58$ & $62.78\pm1.01$ & $62.71\pm1.91$ & $64.38\pm0.84$ & $77.74\pm0.90$ & $78.45\pm0.89$ & $78.63\pm0.57$ & $78.84\pm0.39$\\
AnomalyDINO & $94.55\pm0.90$ & $96.20\pm0.37$ & $96.51\pm0.16$ & $96.97\pm0.18$ & $97.67\pm0.14$ & $97.95\pm0.04$ & $98.08\pm0.04$ & $98.20\pm0.01$\\
\rowcolor{ourslight}AnomalyDINO + windows & $95.85\pm0.68$ & $96.77\pm0.24$ & $97.00\pm0.08$ & $97.35\pm0.17$ & $98.25\pm0.13$ & $98.49\pm0.03$ & $98.62\pm0.04$ & $98.70\pm0.02$\\
\rowcolor{ourslight}LoupeAD w/o crop & $96.86\pm0.22$ & $97.42\pm0.02$ & $97.60\pm0.24$ & $97.82\pm0.11$ & $\mathbf{99.00\pm0.10}$ & $\mathbf{99.18\pm0.02}$ & $\mathbf{99.26\pm0.03}$ & $\mathbf{99.31\pm0.01}$\\
\rowcolor{oursrow}\textbf{LoupeAD (Ours)} & $\mathbf{97.77\pm0.26}$ & $\mathbf{98.28\pm0.07}$ & $\mathbf{98.45\pm0.17}$ & $\mathbf{98.68\pm0.01}$ & $\mathbf{99.00\pm0.10}$ & $\mathbf{99.18\pm0.02}$ & $\mathbf{99.26\pm0.03}$ & $\mathbf{99.31\pm0.01}$\\\bottomrule
\end{tabularx}
\par\vspace{2pt}
{\raggedright\scriptsize $^\dagger$Both mask-free DINOv3-B/16 modes share the RGB-guided map. $^\ddagger$Official FoundAD uses seed~0 (3-seed $K{=}4$: 94.24 I-AUC / 45.61 P-AP).\par}
\vspace{-4pt}
\end{table*}

\begin{table*}[t]
\centering\scriptsize
\caption{\textbf{LoupeAD leads in pixel AP across all 12 VisA categories.} The 4-shot comparison reports means over seeds 0, 1, and 2 (\%). Bold marks the highest image AUROC, pixel AUROC, and pixel AP at displayed precision.}
\label{tab:percat}
\setlength{\tabcolsep}{3.6pt}\renewcommand{\arraystretch}{0.92}
\begin{tabularx}{\textwidth}{>{\raggedright\arraybackslash}Xrrrrrrrrrrrr}\toprule
& \multicolumn{2}{c}{Template Difference} & \multicolumn{3}{c}{AnomalyDINO} & \multicolumn{3}{c}{AnomalyDINO + windows} & \multicolumn{4}{c}{\cellcolor{oursrow}\textbf{LoupeAD}}\\
\cmidrule(lr){2-3}\cmidrule(lr){4-6}\cmidrule(lr){7-9}\cmidrule(l){10-13}
Category & I-AUC & P-AUC & I-AUC & P-AUC & P-AP & I-AUC & P-AUC & P-AP & \cellcolor{oursrow}I-AUC & \cellcolor{oursrow}P-AUC & \cellcolor{oursrow}P-AP & \cellcolor{oursrow}PRO@.30\\\midrule
\multicolumn{13}{l}{\itshape VisA Core-6 Subset (official \texttt{1cls} split, 4-shot, 3-seed mean)}\\
\texttt{candle} & 73.0 & 79.7 & 93.1 & 98.3 & 30.3 & 96.1 & 98.3 & 39.6 & \cellcolor{oursrow}\textbf{96.5} & \cellcolor{oursrow}\textbf{99.8} & \cellcolor{oursrow}\textbf{61.5} & \cellcolor{oursrow}98.3\\
\texttt{capsules} & 63.5 & 77.9 & 98.8 & 95.4 & 41.2 & \textbf{99.4} & 97.4 & 47.5 & \cellcolor{oursrow}\textbf{99.4} & \cellcolor{oursrow}\textbf{98.9} & \cellcolor{oursrow}\textbf{67.5} & \cellcolor{oursrow}97.9\\
\texttt{cashew} & 66.8 & 76.2 & 93.0 & 99.2 & 56.5 & 94.4 & 99.5 & 66.3 & \cellcolor{oursrow}\textbf{97.8} & \cellcolor{oursrow}\textbf{99.8} & \cellcolor{oursrow}\textbf{80.5} & \cellcolor{oursrow}98.5\\
\texttt{chewinggum} & 53.6 & 57.3 & 98.8 & 99.5 & 66.8 & 98.5 & \textbf{99.6} & 77.1 & \cellcolor{oursrow}\textbf{98.9} & \cellcolor{oursrow}\textbf{99.6} & \cellcolor{oursrow}\textbf{88.1} & \cellcolor{oursrow}94.9\\
\texttt{fryum} & 67.4 & 84.6 & 98.2 & 96.8 & 40.8 & 96.7 & 97.4 & 47.2 & \cellcolor{oursrow}\textbf{98.7} & \cellcolor{oursrow}\textbf{98.0} & \cellcolor{oursrow}\textbf{55.5} & \cellcolor{oursrow}96.4\\
\texttt{pipe\_fryum} & 52.1 & 96.1 & 97.1 & 99.2 & 45.7 & 96.9 & 99.4 & 56.4 & \cellcolor{oursrow}\textbf{99.3} & \cellcolor{oursrow}\textbf{99.6} & \cellcolor{oursrow}\textbf{72.4} & \cellcolor{oursrow}98.5\\
\rowcolor{ourslight}\textbf{Core-6 Mean} & 62.71 & 78.63 & 96.51 & 98.08 & 46.87 & 97.00 & 98.62 & 55.68 & \textbf{98.45} & \textbf{99.26} & \textbf{70.91} & \textbf{97.41}\\\midrule
\multicolumn{13}{l}{\itshape Remaining 6 VisA Categories (4-shot, 3-seed mean)}\\
\texttt{macaroni1} & 69.1 & 89.0 & 87.7 & 99.4 & 23.3 & 89.0 & 99.6 & 27.3 & \cellcolor{oursrow}\textbf{96.4} & \cellcolor{oursrow}\textbf{99.8} & \cellcolor{oursrow}\textbf{42.9} & \cellcolor{oursrow}98.6\\
\texttt{macaroni2} & 50.2 & 87.8 & 78.8 & 98.7 & 12.9 & 77.3 & \textbf{99.4} & 20.1 & \cellcolor{oursrow}\textbf{88.8} & \cellcolor{oursrow}\textbf{99.4} & \cellcolor{oursrow}\textbf{34.4} & \cellcolor{oursrow}93.8\\
\texttt{pcb1} & 72.9 & 89.6 & 88.1 & 99.2 & 79.2 & \textbf{94.4} & 99.3 & 89.6 & \cellcolor{oursrow}94.1 & \cellcolor{oursrow}\textbf{99.6} & \cellcolor{oursrow}\textbf{93.6} & \cellcolor{oursrow}96.4\\
\texttt{pcb2} & 52.3 & 89.8 & 87.5 & 95.8 & 24.2 & 91.8 & 96.7 & 36.1 & \cellcolor{oursrow}\textbf{93.8} & \cellcolor{oursrow}\textbf{98.5} & \cellcolor{oursrow}\textbf{53.1} & \cellcolor{oursrow}94.5\\
\texttt{pcb3} & 58.4 & 93.7 & 89.8 & 96.7 & 37.6 & 92.8 & 96.6 & 45.6 & \cellcolor{oursrow}\textbf{97.1} & \cellcolor{oursrow}\textbf{98.5} & \cellcolor{oursrow}\textbf{61.5} & \cellcolor{oursrow}95.2\\
\texttt{pcb4} & 69.6 & 83.5 & 96.5 & 96.9 & 21.9 & 98.3 & \textbf{97.8} & 32.6 & \cellcolor{oursrow}\textbf{98.7} & \cellcolor{oursrow}97.4 & \cellcolor{oursrow}\textbf{39.7} & \cellcolor{oursrow}91.8\\
\rowcolor{oursrow}\textbf{All-12 Mean} & 62.39 & 83.77 & 92.28 & 97.93 & 40.02 & 93.80 & 98.42 & 48.78 & \textbf{96.64} & \textbf{99.06} & \textbf{62.56} & \textbf{96.23}\\\bottomrule
\end{tabularx}

\vspace{-7pt}
\end{table*}

Table~\ref{tab:main} compares LoupeAD with published detectors. Across four shot budgets, LoupeAD reaches 61.02\% pixel AP on VisA-12 and 71.04\% on MVTec AD-15, with 95.95\% and 97.65\% image AUROC. On VisA it exceeds SubspaceAD, FoundAD, and GATE-AD by 20.83, 16.29, and 22.91 pixel AP points. Part of the SubspaceAD margin comes from the encoder: uncropped DINOv3-B/16 retrieval at $512^2$ already reaches 54.00\% (Table~\ref{tab:app:same_enc}), and Table~\ref{tab:matched} isolates the window gain. At four shots, the mask-free DINOv3 pipeline lifts MVTec texture pixel AUROC from 62.92\% for AnomalyDINO to 98.44\% (Table~\ref{tab:app:mvcat}); with the foreground mask kept, matched windows alone leave MVTec pixel AUROC near 82\%.

With the DINOv2 encoder and mask held fixed (AnomalyDINO + windows), four windows improve both AUROCs at every Core-6 shot budget, reaching 96.74\% and 98.52\% on average (Table~\ref{tab:main}, Fig.~\ref{fig:app:scaling}). The same change gains 8.45 pixel AP points on VisA-12 and 5.64 on MVTec AD. LoupeAD reaches 98.30\% image AUROC, 98.87\% image AP, 99.19\% pixel AUROC, and 69.58\% pixel AP on Core-6 (Tables~\ref{tab:app:c6}--\ref{tab:app:mv15} give all budgets).

VisA groups its categories into multiple instances, single instances, and complex PCB structures~\cite{visa}. At four shots, AnomalyDINO + windows raises mean pixel AP over AnomalyDINO from 26.9\% to 33.6\%, 52.5\% to 61.8\%, and 40.7\% to 51.0\% on these groups, and LoupeAD reaches 51.6\%, 74.1\%, and 62.0\% (Table~\ref{tab:percat}). The relative gain is largest for multiple instances, where each object occupies a small fraction of the frame.

\subsection{Ablation Study}\label{sec:ablation}
\begin{figure*}[t]
\centering
\includegraphics[width=\textwidth]{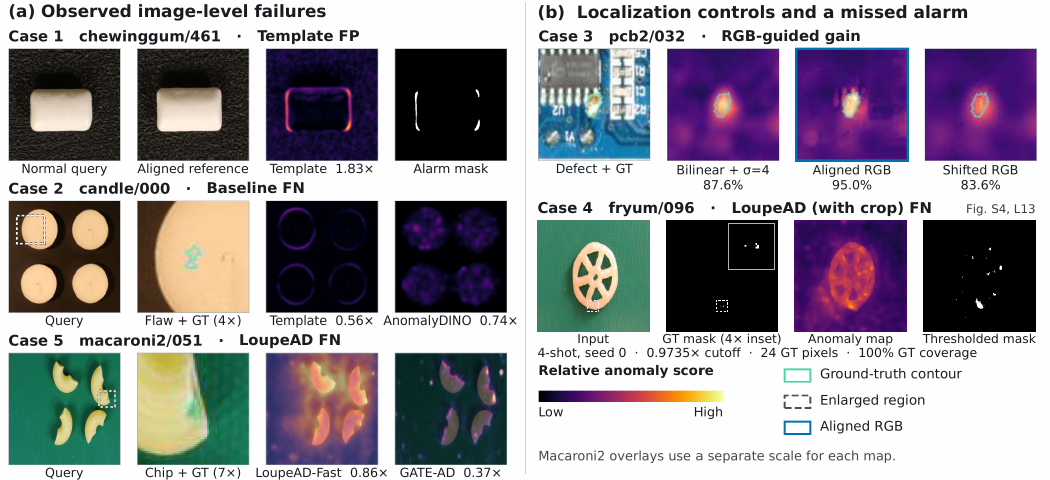}\vspace{-3pt}
\caption{\textbf{Local responses and image alarms can disagree on difficult VisA images.} (a) A normal outline triggers a false alarm and two defects fall below the image cutoff. (b) Aligned RGB improves PCB pixel AP. LoupeAD covers all 24 annotated fryum pixels but misses the image at $0.9735\times q_{95}$ (case~4; Fig.~\ref{fig:app:loupe_errors}, L13). Case~3 reports full-image pixel AP. Ratios above one trigger NG.}
\label{fig:qualitative}
\vspace{-6pt}
\end{figure*}
\begin{table}[t]
\centering\scriptsize\setlength{\tabcolsep}{2.4pt}\renewcommand{\arraystretch}{0.88}
\caption{\textbf{Controlled component ablations.} Means over 1 and 4 shots and three seeds (\%). V and M denote VisA-12 and MVTec-15. AUC is image AUROC and AP is pixel AP. Upper rows use BF16 ($512^2$ input, $448^2$ pixel grid). Lower rows give FP32 gains over the four-window score in points.}\label{tab:ablation}
\begin{tabularx}{\columnwidth}{l>{\raggedright\arraybackslash}Xrrrr}\toprule
Variant & Role & V-AUC & V-AP & M-AUC & M-AP\\\midrule
Full-Image $512^2$ ($8K$) & Uncropped & 93.82 & 49.22 & 97.61 & 68.26\\\midrule
4-Win.\ Bilin.+$\sigma{=}4$ & Four windows & 94.61 & 55.28 & 97.26 & 69.53\\
\quad\textit{Box Smooth ($r{=}8$)} & \textit{No-RGB blur} & --- & \textit{54.90} & --- & \textit{69.32}\\
\quad\textit{Shifted RGB} & \textit{Shifted guide} & --- & \textit{54.35} & --- & \textit{69.02}\\
\rowcolor{ourslight}+ RGB guidance & Aligned guide & --- & \textbf{59.88} & --- & \textbf{70.62}\\\midrule
\quad\textit{CIELAB Border} & \textit{Border prior} & $+0.44$ & --- & $-0.12$ & ---\\
\quad\textit{Crop only} & $b_{10}^{1-g/2}f^{g/2}$ & $+1.00$ & --- & $-0.05$ & ---\\
\rowcolor{oursrow}\textbf{+ Crop (LoupeAD)}$^\ddagger$ & \textbf{Eq.~\eqref{eq:foveated} ($104K$)} & $\mathbf{+0.84}$ & --- & $\mathbf{+0.19}$ & ---\\\bottomrule
\end{tabularx}
\par\vspace{2pt}
{\raggedright\scriptsize Dashes denote the same four-window image scores (upper rows) or the same RGB-guided map (lower rows). $^\ddagger$Without-crop to LoupeAD AUROC (FP32) is $94.78{\to}95.62$ on V, $97.23{\to}98.11$ on Core-6, and $97.26{\to}97.45$ on M.\par}
\vspace{-4pt}
\end{table}

Table~\ref{tab:ablation} decomposes the gain over uncropped $512^2$ retrieval with the same encoder and rotations, averaged over one and four shots. Matched windows add 6.05 VisA and 1.27 MVTec AD pixel AP points, and aligned RGB guidance adds 4.60 and 1.09 more. Box smoothing and a shifted guide both fall below Gaussian blur, so the gain comes from aligned image edges rather than extra smoothing. We use uniform spatial weights across datasets (Table~\ref{tab:app:border}).

\paragraph{Frozen selection under a matched budget.}
We rank a 26-setting one-factor grid (window layout, ratio, and input size; encoder blocks; tail pooling; filter radius and $\epsilon$) on one labeled dataset and apply the choice unchanged to the other, maximizing the mean of four-shot image AUROC and pixel AP. Restricting candidates to the Whole-$896^2$ encoder budget (901 GFLOPs) excludes only $3\times3$ windows (1,935 GFLOPs) and $640^2$ inputs (1,478 GFLOPs). Both transfers then keep the $2\times2$ layout. VisA selects 0.5\% tail pooling, which leaves MVTec AD pixel AP at 72.40\% and changes image AUROC by $-0.15$ points. MVTec AD selects a $2/3$ window ratio, which changes VisA image AUROC and pixel AP by $+0.36$ and $-0.21$ points. Without the budget, both labeled transfers and MVTec training-only CutPaste select $3\times3$ windows, while VisA CutPaste selects $448^2$ windows. Block pairs 10+12 and 9+12 localize better than single blocks, and window ratios $4/7$--$2/3$, 0.5--1\% pooling, and radii 8--12 are competitive (Tables~\ref{tab:app:sens} and~\ref{tab:app:selection}).

\paragraph{Crop-refined image score.}
At four shots the crop raises image AUROC from 95.69\% to 96.35\% on VisA and from 98.15\% to 98.40\% on MVTec AD, whereas random anchors average 95.42\% and 97.80\%. A fixed center crop performs similarly overall (96.40\% and 98.52\%): peak anchoring gains 1.58 and 0.43 points for defects wholly outside the center crop, and the center crop leads by 1.44 and 0.54 points for defects wholly inside it (Table~\ref{tab:app:fov_spatial}). Part of the benefit therefore comes from adding the central view that the corner windows lack. Gate constants and view counts change AUROC by at most 0.10 and 0.17 points, and keeping nine unrotated fine views per reference shrinks the bank from 816 to 438\,MiB with 96.52\% and 98.44\% AUROC (Table~\ref{tab:app:foveation}).

\balance
\subsection{Efficiency and Calibrated Alarms}\label{sec:efficiency}

\paragraph{Setup and query cost.}
Standalone four-shot runs (Table~\ref{tab:app:eff}B) report mean latency and peak GPU allocation: native Template, 58.8\,ms/image on CPU (0\,MiB GPU); native AnomalyDINO, 142.2\,ms / 262.5\,MiB; AnomalyDINO + windows (FP32), 124.5\,ms / 442.1\,MiB. These runs use separate timing protocols. On the same 120 Core-6 queries on a shared A6000, LoupeAD takes 226.1\,ms / 1.38\,GiB, versus 211.7\,ms / 0.96\,GiB without the crop, including decoding, encoding and the map. Their banks build in 10.04 and 3.32\,s/class, respectively (Table~\ref{tab:eff}).

\paragraph{Calibrated alarms.}
At the 20-normal $q_{95}$ cutoff, LoupeAD lowers Core-6 FPR from 15.3\% for AnomalyDINO to 10.5\% at 90.8\% recall. On VisA-12 it gives 8.5\% FPR at 80.1\% recall (Table~\ref{tab:app:q95}). Split-conformal ranks 20 and 19 bound the marginal FPR at 4.76\% and 9.52\% under exchangeability with strict thresholding. Without the crop, the observed four-shot FPR/recall is 6.19/69.83 and 9.46/77.61 on VisA, and 10.58/92.32 and 14.68/94.45 on MVTec (\%, Table~\ref{tab:app:conformal}). The inference CLI (\texttt{scripts/predict\_loupead.py}) returns the score, OK/NG decision, and $448^2$ overlay (Fig.~\ref{fig:app:demo}).

\subsection{Failure Modes}\label{sec:qualitative}

\paragraph{Alignment and defect boundaries.}
After ECC alignment, a shift on normal \texttt{chewinggum 461} leaves contour residuals and a Template Difference score of $1.83\times\tau_{95}$ (Fig.~\ref{fig:qualitative}). The pinhole on \texttt{candle 000} occupies 0.094\% of the image and scores $0.56\times$ and $0.74\times$ the Template Difference and AnomalyDINO cutoffs. Across \texttt{candle}, matched windows raise 4-shot pixel AP from 30.3\% to 39.6\% on the same encoder, and LoupeAD reaches 61.5\%. On the broken trace in \texttt{pcb2 032}, pixel AP is 87.6\% with bilinear upsampling and blur, 95.0\% with aligned RGB, and 83.6\% with shifted RGB. The crop raises its alarm ratio from $1.14\times$ to $1.23\times$.

\paragraph{Specular glare and missed alarms.}
The normal glint on \texttt{macaroni2 0208} scores $0.93/0.94/0.49\times$ the cutoffs for LoupeAD without and with the crop and GATE-AD (Fig.~\ref{fig:app:demo}). The 56-pixel rim chip on \texttt{macaroni2 051} is localized but missed by all three at one shot ($0.86/0.87/0.37\times$, seed~0). The atlas groups 40 errors into seven causes (Table~\ref{tab:app:error_taxonomy}, Figs.~\ref{fig:app:baseline_errors}--\ref{fig:app:loupe_errors}). Five of ten LoupeAD misses cover at least 65\% of defect pixels. Among those five, two scores lie within 0.3\% of the cutoff. For Core-6 \texttt{fryum 096}, all 24 defect pixels are covered but the score is only $0.9735\times$ the cutoff (L13, Table~\ref{tab:app:error_cases}).

\paragraph{Corner windows split centered parts.}
On the six Real-IAD categories, fixed corner windows can divide centered silhouettes such as \texttt{audiojack} and \texttt{bottle\_cap}. Without the crop, mean image AUROC is 87.17\% and 88.69\% at one and four shots, below uncropped retrieval at 89.02\% and 90.92\%. The crop restores 2.43 and 3.14 points, reaching 89.60\% and 91.83\% and leading in four of six categories; on \texttt{audiojack} it adds 4.30 and 7.76 points (Table~\ref{tab:app:realiad}). Object-adaptive windows would address this failure directly.

\section{Conclusion}\label{sec:conclusion}
Frozen-feature retrieval misses small industrial defects largely because whole-image inputs sample them coarsely and encode them in a context that normal references do not share. Encoding queries and references with the same local windows addresses both: at comparable encoder FLOPs, four matched windows localize defects under 200 pixels better than an upscaled whole image, and aligned RGB guidance sharpens the map. Without training, LoupeAD reaches 61.02\% and 71.04\% pixel AP on VisA-12 and MVTec AD-15, and a 20-normal cutoff lowers false alarms relative to AnomalyDINO.

\paragraph{Limitations and future work.}
VisA and MVTec AD test results informed the historical default; budget-matched cross-dataset selection keeps its layout but does not replace a held-out validation protocol. Fixed corner windows split centered parts, which the crop only partly repairs, and the window pass is about 25\% slower than $896^2$ whole-image inference. An unconstrained search prefers nine windows at $2.25\times$ the encoder FLOPs. Object-adaptive windows, evaluation on MVTec AD~2 and the full Real-IAD benchmark, and SubspaceAD with the same DINOv3-B encoder are natural next steps.

\paragraph{LLM Usage Statement.}
AI coding agents assisted with literature review, code development, experiment checks, and LaTeX drafting. The authors checked the reported metrics, figures, and failure cases against the archived outputs.

\clearpage
\nobalance
{\small\bibliographystyle{ieeenat_fullname}\bibliography{references}}
\clearpage
\appendix
\makeatletter
\let\paperNatLinkStart\hyper@natlinkstart
\renewcommand{\hyper@natlinkstart}[1]{\paperNatLinkStart{supp.#1}}
\makeatother
\setcounter{table}{0}\renewcommand{\thetable}{S\arabic{table}}\renewcommand{\theHtable}{S\arabic{table}}
\setcounter{figure}{0}\renewcommand{\thefigure}{S\arabic{figure}}\renewcommand{\theHfigure}{S\arabic{figure}}
\newcounter{alg}\renewcommand{\thealg}{S\arabic{alg}}\renewcommand{\theHalg}{S\arabic{alg}}
\setcounter{dbltopnumber}{4}\setcounter{topnumber}{4}\setcounter{totalnumber}{6}
\setlength{\dblfloatsep}{16pt plus 2pt minus 2pt}
\setlength{\dbltextfloatsep}{14pt plus 2pt minus 2pt}
\renewcommand{\dblfloatpagefraction}{0.80}
\newif\ifappendixtableeff
\newif\ifappendixtableqninefive

\makeatletter
\newcommand{\enterappflow}{%
  \clearpage
  \onecolumn
  \global\@colht\textheight
  \global\@colroom\textheight
  \global\vsize\textheight
  \setlength{\columnsep}{0.3125in}%
  \setlength{\multicolsep}{4pt plus 1pt minus 1pt}%
}
\makeatother

\captionsetup[table]{position=top,skip=5pt}
\captionsetup[figure]{position=bottom,skip=5pt}
\maketitlesupplementary

\section{Algorithm, Protocol, and Baselines}\label{app:p1p2}

\paragraph{LoupeAD algorithm.}
Algorithm~\ref{alg:loupead} and Table~\ref{tab:app:hyper} describe \texttt{loupead/detector.py}. Unprefixed section, equation, figure and table labels refer to the main paper. For $K\in\{1,2,4,8\}$ normal references, eight $45^\circ$ rotations per $4/7$ window give $32K$ views at blocks 10 and 12. Rotating the $3\times 3$ grid of 40\% anchors likewise gives $72K$ block-10 views. Single-pass LoupeAD w/o crop uses the peripheral bank ($b_{10}=\operatorname{TopMean}_{31}(M^{(10)})$). \textbf{LoupeAD} scores the 40\% anchor crop nearest the block-10 peak using Eq.~\eqref{eq:foveated} without tuned fusion weights. Both return the same $448^2$ RGB-guided pixel map. The frozen DINOv3-B/16 variants use float32 (FP32) computation with reflected rotation borders for VisA accuracy runs. MVTec localization and A6000 timings use bfloat16 (BF16) computation, float16 (FP16) banks, and black rotation borders.

\par\vspace{5pt}
\refstepcounter{alg}\label{alg:loupead}
\noindent\begin{minipage}{\columnwidth}
\centering
\scriptsize\setlength{\tabcolsep}{2.5pt}
\begin{tabular*}{\columnwidth}{@{\extracolsep{\fill}}l@{}}\toprule
\textbf{Algorithm~\thealg:} Training-Free LoupeAD Inference \& $q_{95}$ Calibration\\\midrule
\textbf{Input:} $K$ normal refs $\{R_i\}$, 20 cal.\ normals $\{C_j\}$, query $I$, frozen ViT $\phi$\\
\textbf{1. FitBank($\{R_i\}_{i=1}^K$):} Encode $4/7$ corner windows $\times 8$ rotations ($32K$ views)\\
\quad at layers $\{10,12\}$ ($\mathcal{B}^{(10)},\mathcal{B}^{(12)}$), plus $3{\times}3$ 40\% anchors $\times 8$ rotations\\
\quad at layer 10 ($\mathcal{F}^{(10)}$, $72K$ views, plus mean unit view vectors).\\
\textbf{2. ScoreMap($I$):} Stack four $4/7$ corner windows of $I$ as $(4,512^2)$ batch;\\
\quad compute 1-NN distances onto $56{\times}56$ canvases $M^{(10)},M^{(12)}$.\\
\quad Peripheral: $b_{10}{=}\operatorname{Top}_{1\%}(M^{(10)}),\;b_{12}{=}\operatorname{Top}_{1\%}(M^{(12)}),\;\bar{b}{=}\sqrt{b_{10}b_{12}}$.\\
\quad Compute $g$ (Eq.~\eqref{eq:conc}). Encode the 40\% anchor nearest $\arg\max M^{(10)}$.\\
\quad Match the top four views per reference at block 10. Set $f{=}\operatorname{Top}_{1\%}(F^{(10)})$.\\
\quad Score: $s(I){=}\sqrt{b_{10}(f^g\,\bar{b}^{1-g})}$ (LoupeAD w/o crop: $s{=}b_{10}$).\\
\quad Map: upsample $\frac{1}{2}(M^{(10)}{+}M^{(12)})$ to $448^2$, RGB Guided ($r{=}8,\epsilon{=}0.04^2$).\\
\textbf{3. CalibrateQ95($\{C_j\}_{j=1}^{20}$):} $\tau_{95}=\operatorname{Quantile}_{0.95}(\{s(C_j)\}_{j=1}^{20})$ (linear).\\
\textbf{4. PredictOKNG($I,\tau_{95}$):} Return $\mathrm{NG}$ if $s(I)>\tau_{95}$ else $\mathrm{OK}$, plus map $M_{\mathrm{pix}}$.\\\bottomrule
\end{tabular*}
\end{minipage}
\vspace{6pt}

\begin{table}[!ht]
\centering\scriptsize\setlength{\tabcolsep}{2.5pt}\renewcommand{\arraystretch}{0.94}
\caption{\textbf{LoupeAD geometry and scoring settings.} The DINOv3-B/16 accuracy runs share these settings.}
\label{tab:app:hyper}
\begin{tabular*}{\columnwidth}{@{\extracolsep{\fill}}ll@{}}\toprule
Component & Fixed Setting\\\midrule
Frozen encoder & \texttt{dinov3\_vitb16} (86M, LVD-1689M)\\
Window / crop boxes & 4 corners ($4/7$); $3{\times}3$ anchors ($40\%$)\\
Rotated reference bank & $8{\times}45^\circ$ ($32K$ windows + $72K$ crop, $1{,}024$ tok/view)\\
Backbone input / layers & $512^2$ ($32{\times}32$ grid); layers $\{10,12\}$\\
Canvas \& spatial weight & $56{\times}56$, 8-cell overlap per axis, unit weights\\
Tail / crop fusion & Uniform $\operatorname{Top}_{1\%}$; Eq.~\eqref{eq:foveated} + 20-norm.\ $q_{95}$\\
Pixel map \& edge transfer & $\frac{1}{2}(M^{(10)}{+}M^{(12)})$ at $448^2$; Guided $r{=}8,\epsilon{=}0.04^2$\\
Shared few-shot draws & $K{\in}\{1,2,4,8\}$, seeds 0/1/2 (20 cal.\ excl.)\\\bottomrule
\end{tabular*}
\end{table}

\paragraph{Baseline implementations.}
We ran AnomalyDINO and HiAD + PatchCore with their authors' code and adapted the upstream SubspaceAD implementation. We used Anomalib with OpenCLIP for WinCLIP+ and adapted Anomalib's tiled PatchCore ensemble for D\&C. For DictAS, we used the authors' MVTec-trained checkpoint and their transductive scoring rule, which min--max normalizes the text and map scores across each category's test images before fusion. We trained FoundAD on seed~0 at every budget and evaluated three seeds at four shots. For GATE-AD, we trained a separate graph network per category on frozen DINOv3-B/16 features.

\paragraph{ECC registration and normal-only Conv-AE.}
In the square-$448^2$ VisA Core-6 comparison, Euclidean ECC alignment lifts Template Difference I-AUROC from $64.64\%$ to $69.53\%$ and Pixel AP from $10.16\%$ to $17.01\%$. CPU latency rises from $43.5$ to $92.2$\,ms, and glare and multi-instance pose still cause errors. The 348k-parameter convolutional autoencoder uses 736, 378, 286, 289, 286, and 286 normal fitting images for \texttt{candle}, \texttt{capsules}, \texttt{cashew}, \texttt{chewinggum}, \texttt{fryum}, and \texttt{pipe\_fryum}, respectively. Checkpoint selection uses 64 separate normal validation images per class over 150 epochs. Conv-AE runs in $57.6$\,ms ($9.8$\,MiB peak GPU allocation) and achieves $84.86\%$ Image AUROC and $9.68\%$ Pixel AP (Table~\ref{tab:app:p1}).

\subsection{Vision-only few-shot retrieval and text-guided zero-shot}\label{app:clip}
AnomalyDINO retrieves from four target normal images per category using a frozen DINOv2-S/14 encoder. We ran AnomalyCLIP on VisA with the authors' released MVTec-trained prompts, OpenAI CLIP ViT-L/14~\cite{clip}, and zero target references~\cite{anomalyclip}. This VisA-12 baseline comparison uses 100 held-out normal images per category for alarm calibration. Template rows use four references from seed~17. The AnomalyDINO rows average seeds 17, 29, and 43. Conv-AE uses its normal-only training sets. This reference selection and calibration protocol differs from the 20-normal, seed-0/1/2 few-shot protocol in Sec.~\ref{sec:experiments}.

\paragraph{Development history.}
A two-class four-shot pilot (seed~17, commit \texttt{5d7391ca}) used $4/7$ windows. The later crop-fusion protocol (\texttt{b63138ee}) added a whole-image branch. Neither froze the full LoupeAD recipe before VisA exposure. The all-shot study (\texttt{3ae28756}) treated its intervals as conditional on development queries. Changing the reference seed still reuses the same test images.

At a common square $448^2$ input, the four-shot retrieval model reaches 91.62\% Image AUROC and 41.58\% Pixel AP, versus 82.10\% and 21.31\% for the text-guided model. The native-input runs preserve that ordering. AnomalyCLIP provides a ranking before target references are available, and its operating point still uses target normal images to calibrate the alarms.

\begin{table*}[!t]
\centering\scriptsize\setlength{\tabcolsep}{4.0pt}\renewcommand{\arraystretch}{0.94}
\caption{\textbf{Classical, retrieval, and text-prompted baselines.} (a) Classical baselines on VisA Core-6 at square $448^2$. (b) VisA-12 comparison under 100-normal calibration (equal category means, \%). Native input is $518^2$ for AnomalyCLIP and 448 short edge for AnomalyDINO. Conv-AE differs between panels because (a) covers Core-6 and (b) covers VisA-12; Table~\ref{tab:baselines} reports panel (b).}
\label{tab:app:p1}
\noindent\textbf{(a) Classical baselines on VisA Core-6}\par\vspace{2pt}
\begin{tabular*}{\textwidth}{@{\extracolsep{\fill}}lrrrrl@{}}\toprule
Method & I-AUC$\uparrow$ & P-AUC$\uparrow$ & P-AP$\uparrow$ & PRO@.30$\uparrow$ & Latency$\downarrow$\\\midrule
Template (no align.) & 64.64 & 78.33 & 10.16 & 47.72 & 43.5\,ms (CPU)\\
Template + ECC align. & 69.53 & \textbf{78.50} & \textbf{17.01} & 46.12 & 92.2\,ms (CPU)\\
Conv-AE (348k params) & \textbf{84.86} & 74.31 & 9.68 & \textbf{63.00} & 57.6\,ms (GPU)\\\bottomrule
\end{tabular*}
\par\vspace{6pt}
\noindent\textbf{(b) Vision-only few-shot retrieval and text-guided zero-shot on VisA-12}\par\vspace{2pt}
\begin{tabular*}{\textwidth}{@{\extracolsep{\fill}}lrrrrrrr@{}}\toprule
Method & I-AUC$\uparrow$ & I-AP$\uparrow$ & Recall$\uparrow$ & FPR$\downarrow$ & P-AUC$\uparrow$ & P-AP$\uparrow$ & PRO@.30$\uparrow$\\\midrule
Template, unregistered & 64.72 & 69.30 & 13.42 & 5.16 & 83.65 & 6.30 & 51.44\\
Template + ECC & 70.78 & 75.76 & 24.17 & 5.08 & 85.20 & 12.75 & 53.87\\
Convolutional autoencoder & 78.22 & 80.38 & 35.50 & \textbf{4.69} & 81.97 & 8.01 & 68.77\\
AnomalyCLIP, square 448 & 82.10 & 84.59 & 50.92 & 6.00 & 95.47 & 21.31 & 85.33\\
AnomalyCLIP, native 518 & 81.97 & 85.34 & 52.42 & 6.96 & 95.47 & 21.27 & 86.37\\
AnomalyDINO, square 448 & 91.62 & 92.55 & 70.92 & 7.68 & \textbf{98.26} & \textbf{41.58} & 92.54\\
AnomalyDINO, native 448 short edge & \textbf{92.61} & \textbf{93.34} & \textbf{73.00} & 6.33 & 97.96 & 40.05 & \textbf{92.78}\\
\bottomrule\end{tabular*}

\par\vspace{3pt}{\raggedright\scriptsize Panel~(b) follows the 100-normal VisA-12 calibration protocol in Sec.~\ref{app:clip}.\par}
\end{table*}

\begin{figure*}[!t]
\centering
\includegraphics[width=0.90\textwidth]{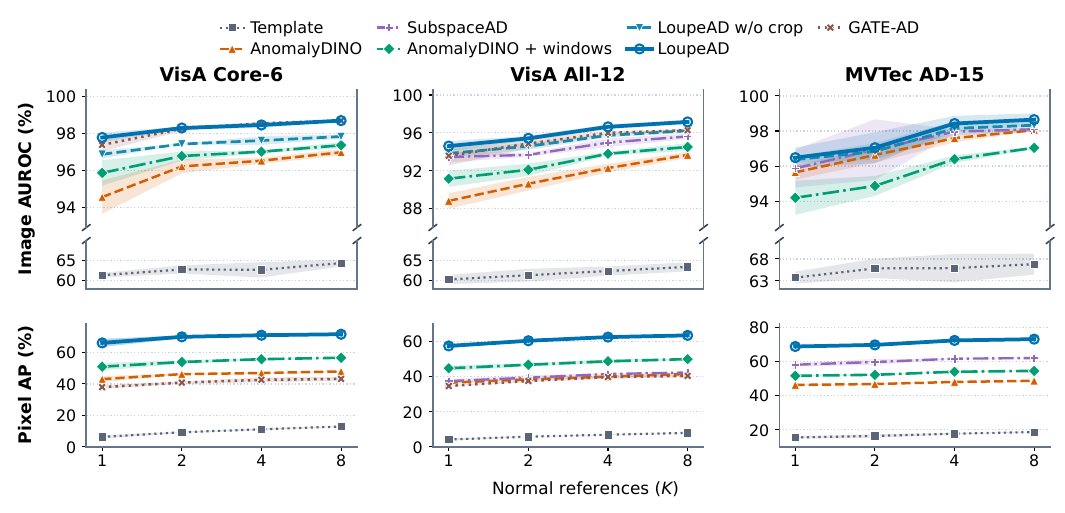}
\caption{\textbf{Shot scaling on VisA and MVTec AD.} Shading shows sample SD. The Image AUROC panels use broken axes to place Template Difference on the lower strip. LoupeAD with and without the crop shares one pixel map, so their Pixel AP curves coincide.}
\label{fig:app:scaling}
\end{figure*}

\newpage
\section{All-Shot Stability and MVTec Breakdown}\label{app:allshots}

Figure~\ref{fig:app:scaling} and Tables~\ref{tab:app:c6}--\ref{tab:app:mv15} report performance across $K\in\{1,2,4,8\}$ (mean $\pm$ sample SD across seeds 0, 1, and 2). Image AP uses image scores before thresholding. The all-shot column averages the four budgets within each seed before computing sample SD across seeds. LoupeAD reaches 4-shot Image AP of 98.95\% on Core-6, 96.45\% on VisA-12, and 99.03\% on MVTec AD-15.

\begin{table*}[p]
\centering\footnotesize\setlength{\tabcolsep}{8.5pt}\renewcommand{\arraystretch}{1.08}
\caption{\textbf{All-shot stability on VisA Core-6} (\%, 3-seed mean $\pm$ sample SD over seeds 0/1/2 under identical reference draws).}
\label{tab:app:c6}
\begin{tabularx}{\textwidth}{l>{\raggedright\arraybackslash}Xrrrr}\toprule
Metric & Method & 1-shot & 2-shot & 4-shot & 8-shot\\\midrule
Image AUROC & Template Difference & 61.36$\pm$0.58 & 62.78$\pm$1.01 & 62.71$\pm$1.91 & 64.38$\pm$0.84\\
 & AnomalyDINO (v2-S, agnostic) & 94.55$\pm$0.90 & 96.20$\pm$0.37 & 96.51$\pm$0.16 & 96.97$\pm$0.18\\
 & \emph{GATE-AD (trained GNN, DINOv3-B/16)} & \emph{97.37$\pm$0.34} & \emph{98.24$\pm$0.12} & \emph{\textbf{98.54$\pm$0.02}} & \emph{\textbf{98.68$\pm$0.03}}\\
\rowcolor{ourslight} & AnomalyDINO + windows & 95.85$\pm$0.68 & 96.77$\pm$0.24 & 97.00$\pm$0.08 & 97.35$\pm$0.17\\
\rowcolor{ourslight} & LoupeAD w/o crop (v3-B, 32K)$^\dagger$ & 96.86$\pm$0.22 & 97.42$\pm$0.02 & 97.60$\pm$0.24 & 97.82$\pm$0.11\\
\rowcolor{oursrow} & \textbf{LoupeAD (v3-B, 104K, Ours)} & \textbf{97.77$\pm$0.26} & \textbf{98.28$\pm$0.07} & 98.45$\pm$0.17 & \textbf{98.68$\pm$0.01}\\
\midrule
Pixel AUROC & Template Difference & 77.74$\pm$0.90 & 78.45$\pm$0.89 & 78.63$\pm$0.57 & 78.84$\pm$0.39\\
 & AnomalyDINO (v2-S, agnostic) & 97.67$\pm$0.14 & 97.95$\pm$0.04 & 98.08$\pm$0.04 & 98.20$\pm$0.01\\
 & \emph{GATE-AD (trained GNN, DINOv3-B/16)} & \emph{97.71$\pm$0.08} & \emph{98.15$\pm$0.03} & \emph{98.49$\pm$0.05} & \emph{98.55$\pm$0.04}\\
\rowcolor{ourslight} & AnomalyDINO + windows & 98.25$\pm$0.13 & 98.49$\pm$0.03 & 98.62$\pm$0.04 & 98.70$\pm$0.02\\
\rowcolor{ourslight} & LoupeAD (v3-B, Bilin.+$\sigma{=}4$) & 98.89$\pm$0.11 & 99.09$\pm$0.02 & 99.18$\pm$0.03 & 99.23$\pm$0.01\\
\rowcolor{oursrow} & \textbf{LoupeAD (v3-B + RGB-Guided, Ours)} & \textbf{99.00$\pm$0.10} & \textbf{99.18$\pm$0.02} & \textbf{99.26$\pm$0.03} & \textbf{99.31$\pm$0.01}\\
\midrule
Pixel AP & Template Difference & 6.30$\pm$0.95 & 9.26$\pm$0.35 & 11.12$\pm$0.58 & 12.90$\pm$0.27\\
 & AnomalyDINO (v2-S, agnostic) & 43.02$\pm$1.84 & 46.19$\pm$0.48 & 46.87$\pm$0.60 & 47.91$\pm$0.25\\
 & \emph{GATE-AD (trained GNN, DINOv3-B/16)} & \emph{37.91$\pm$1.12} & \emph{40.80$\pm$0.75} & \emph{42.56$\pm$1.58} & \emph{43.17$\pm$1.18}\\
\rowcolor{ourslight} & AnomalyDINO + windows & 50.92$\pm$2.39 & 53.88$\pm$1.07 & 55.68$\pm$0.81 & 56.59$\pm$0.19\\
\rowcolor{ourslight} & LoupeAD (v3-B, Bilin.+$\sigma{=}4$) & 62.22$\pm$2.57 & 65.96$\pm$0.97 & 67.04$\pm$0.47 & 67.73$\pm$0.46\\
\rowcolor{oursrow} & \textbf{LoupeAD (v3-B + RGB-Guided, Ours)} & \textbf{66.02$\pm$2.59} & \textbf{69.87$\pm$0.91} & \textbf{70.91$\pm$0.43} & \textbf{71.54$\pm$0.41}\\
\midrule
AUPRO@0.30 & Template Difference & 48.01$\pm$1.78 & 49.09$\pm$0.81 & 48.77$\pm$1.01 & 47.52$\pm$0.59\\
 & AnomalyDINO (v2-S, agnostic) & 95.07$\pm$0.17 & 95.41$\pm$0.12 & 95.54$\pm$0.04 & 95.70$\pm$0.09\\
 & \emph{GATE-AD (trained GNN, DINOv3-B/16)} & \emph{96.56$\pm$0.14} & \emph{96.92$\pm$0.06} & \emph{97.12$\pm$0.06} & \emph{97.16$\pm$0.04}\\
\rowcolor{ourslight} & AnomalyDINO + windows & 96.33$\pm$0.54 & 96.69$\pm$0.20 & 96.87$\pm$0.18 & 96.98$\pm$0.07\\
\rowcolor{ourslight} & LoupeAD (v3-B, Bilin.+$\sigma{=}4$) & 96.89$\pm$0.11 & 97.10$\pm$0.11 & 97.34$\pm$0.10 & 97.41$\pm$0.01\\
\rowcolor{oursrow} & \textbf{LoupeAD (v3-B + RGB-Guided, Ours)} & \textbf{96.90$\pm$0.09} & \textbf{97.18$\pm$0.10} & \textbf{97.41$\pm$0.09} & \textbf{97.48$\pm$0.03}\\
\bottomrule\end{tabularx}
\par\vspace{6pt}\setlength{\tabcolsep}{7.5pt}
\begin{tabularx}{\textwidth}{>{\raggedright\arraybackslash}Xrrrrr}\toprule
\textbf{Image AP (\%)} & 1-shot & 2-shot & 4-shot & 8-shot & All-shot\\\midrule
Template Difference & 74.42$\pm$1.26 & 75.08$\pm$0.96 & 75.03$\pm$1.76 & 76.25$\pm$0.43 & 75.19$\pm$0.74\\
HiAD + PatchCore & 79.02$\pm$2.97 & 82.70$\pm$0.58 & 85.35$\pm$1.70 & 88.09$\pm$0.95 & 83.79$\pm$1.51\\
D\&C + PatchCore & 87.21$\pm$2.02 & 88.95$\pm$0.94 & 89.89$\pm$1.23 & 90.96$\pm$0.35 & 89.25$\pm$0.35\\
WinCLIP+ (CLIP-L) & 95.38$\pm$0.08 & 95.94$\pm$0.28 & 96.30$\pm$0.22 & 96.58$\pm$0.16 & 96.05$\pm$0.17\\
AnomalyDINO (v2-S, agnostic) & 96.64$\pm$0.81 & 97.68$\pm$0.34 & 97.89$\pm$0.29 & 98.15$\pm$0.23 & 97.59$\pm$0.31\\
SubspaceAD (DINOv2-G 1.1B, 99\%-PCA) & 97.92$\pm$0.19 & 97.90$\pm$0.28 & 98.11$\pm$0.11 & 98.22$\pm$0.09 & 98.04$\pm$0.11\\
\emph{FoundAD (seed 0)} & \emph{97.47} & \emph{97.38} & \emph{97.86} & \emph{97.97} & \emph{97.67}\\
\emph{GATE-AD (trained GNN, DINOv3-B/16)} & \emph{98.47$\pm$0.18} & \emph{\textbf{98.93$\pm$0.13}} & \emph{\textbf{99.09$\pm$0.02}} & \emph{\textbf{99.18$\pm$0.06}} & \emph{\textbf{98.92$\pm$0.07}}\\
\rowcolor{ourslight}AnomalyDINO + windows & 97.69$\pm$0.41 & 98.15$\pm$0.24 & 98.29$\pm$0.08 & 98.43$\pm$0.16 & 98.14$\pm$0.15\\
\rowcolor{ourslight}LoupeAD w/o crop (v3-B, 32K)$^\dagger$ & 98.13$\pm$0.10 & 98.36$\pm$0.10 & 98.46$\pm$0.07 & 98.55$\pm$0.06 & 98.38$\pm$0.04\\
\rowcolor{oursrow}\textbf{LoupeAD (v3-B, 104K, Ours)} & \textbf{98.62$\pm$0.12} & 98.84$\pm$0.14 & 98.95$\pm$0.03 & 99.09$\pm$0.05 & 98.87$\pm$0.03\\
\bottomrule\end{tabularx}
\par\vspace{4pt}{\raggedright\scriptsize $^\dagger$LoupeAD with and without the crop shares the RGB-guided pixel map. FoundAD uses seed~0.\par}
\end{table*}

\begin{table*}[p]
\centering\footnotesize\setlength{\tabcolsep}{7.5pt}\renewcommand{\arraystretch}{1.04}
\caption{\textbf{All-shot stability on VisA-12} (\%, 3-seed mean $\pm$ sample SD over seeds 0/1/2 under identical reference draws).}
\label{tab:app:v12}
\begin{tabularx}{\textwidth}{l>{\raggedright\arraybackslash}Xrrrr}\toprule
Metric & Method & 1-shot & 2-shot & 4-shot & 8-shot\\\midrule
Image AUROC & Template Difference & 60.30$\pm$1.14 & 61.36$\pm$1.57 & 62.39$\pm$1.14 & 63.43$\pm$1.12\\
 & AnomalyDINO (v2-S, agnostic) & 88.81$\pm$0.81 & 90.63$\pm$0.72 & 92.28$\pm$0.46 & 93.67$\pm$0.33\\
 & SubspaceAD (DINOv2-G 1.1B, 99\%-PCA) & 93.45$\pm$0.57 & 93.67$\pm$0.20 & 94.97$\pm$0.47 & 95.63$\pm$0.26\\
 & \emph{GATE-AD (trained GNN, DINOv3-B/16)} & \emph{93.58$\pm$1.02} & \emph{94.87$\pm$0.53} & \emph{96.00$\pm$0.20} & \emph{96.28$\pm$0.08}\\
\rowcolor{ourslight} & AnomalyDINO + windows & 91.15$\pm$0.85 & 92.10$\pm$0.64 & 93.80$\pm$0.21 & 94.51$\pm$0.41\\
\rowcolor{ourslight} & LoupeAD w/o crop (v3-B, 32K)$^\dagger$ & 93.83$\pm$0.42 & 94.59$\pm$0.39 & 95.73$\pm$0.20 & 96.22$\pm$0.24\\
\rowcolor{oursrow} & \textbf{LoupeAD (v3-B, 104K, Ours)} & \textbf{94.60$\pm$0.53} & \textbf{95.42$\pm$0.25} & \textbf{96.64$\pm$0.25} & \textbf{97.15$\pm$0.20}\\
\midrule
Pixel AUROC & Template Difference & 82.63$\pm$0.56 & 83.27$\pm$0.37 & 83.77$\pm$0.35 & 84.16$\pm$0.31\\
 & AnomalyDINO (v2-S, agnostic) & 97.39$\pm$0.16 & 97.67$\pm$0.11 & 97.93$\pm$0.03 & 98.09$\pm$0.02\\
 & SubspaceAD (DINOv2-G 1.1B, 99\%-PCA) & 98.17$\pm$0.10 & 98.34$\pm$0.04 & 98.45$\pm$0.02 & 98.48$\pm$0.01\\
 & \emph{GATE-AD (trained GNN, DINOv3-B/16)} & \emph{97.35$\pm$0.10} & \emph{97.75$\pm$0.08} & \emph{98.12$\pm$0.08} & \emph{98.18$\pm$0.08}\\
\rowcolor{ourslight} & AnomalyDINO + windows & 98.02$\pm$0.10 & 98.24$\pm$0.02 & 98.42$\pm$0.05 & 98.52$\pm$0.04\\
\rowcolor{ourslight} & LoupeAD (v3-B, Bilin.+$\sigma{=}4$) & 98.56$\pm$0.05 & 98.80$\pm$0.02 & 98.98$\pm$0.02 & 99.10$\pm$0.02\\
\rowcolor{oursrow} & \textbf{LoupeAD (v3-B + RGB-Guided, Ours)} & \textbf{98.67$\pm$0.04} & \textbf{98.89$\pm$0.02} & \textbf{99.06$\pm$0.02} & \textbf{99.17$\pm$0.02}\\
\midrule
Pixel AP & Template Difference & 4.16$\pm$0.62 & 5.78$\pm$0.13 & 6.91$\pm$0.26 & 7.92$\pm$0.14\\
 & AnomalyDINO (v2-S, agnostic) & 36.55$\pm$0.78 & 38.45$\pm$0.09 & 40.02$\pm$0.89 & 41.54$\pm$0.58\\
 & SubspaceAD (DINOv2-G 1.1B, 99\%-PCA) & 37.49$\pm$1.07 & 39.39$\pm$1.47 & 41.53$\pm$0.33 & 42.36$\pm$0.23\\
 & \emph{GATE-AD (trained GNN, DINOv3-B/16)} & \emph{34.70$\pm$0.24} & \emph{37.54$\pm$0.69} & \emph{39.81$\pm$1.06} & \emph{40.41$\pm$0.74}\\
\rowcolor{ourslight} & AnomalyDINO + windows & 44.79$\pm$1.52 & 46.78$\pm$0.97 & 48.78$\pm$1.09 & 50.00$\pm$0.46\\
\rowcolor{ourslight} & LoupeAD (v3-B, Bilin.+$\sigma{=}4$) & 53.21$\pm$1.16 & 55.89$\pm$0.41 & 57.66$\pm$0.37 & 58.53$\pm$0.21\\
\rowcolor{oursrow} & \textbf{LoupeAD (v3-B + RGB-Guided, Ours)} & \textbf{57.52$\pm$1.13} & \textbf{60.48$\pm$0.59} & \textbf{62.56$\pm$0.30} & \textbf{63.54$\pm$0.09}\\
\midrule
AUPRO@0.30 & Template Difference & 50.11$\pm$0.67 & 51.37$\pm$0.29 & 51.77$\pm$0.23 & 51.81$\pm$0.42\\
 & AnomalyDINO (v2-S, agnostic) & 91.21$\pm$0.38 & 91.97$\pm$0.62 & 92.87$\pm$0.16 & 93.49$\pm$0.08\\
 & SubspaceAD (DINOv2-G 1.1B, 99\%-PCA) & \textbf{95.45$\pm$0.32} & \textbf{95.74$\pm$0.25} & 96.13$\pm$0.09 & 96.21$\pm$0.08\\
 & \emph{GATE-AD (trained GNN, DINOv3-B/16)} & \emph{92.94$\pm$0.42} & \emph{93.96$\pm$0.28} & \emph{94.81$\pm$0.11} & \emph{94.96$\pm$0.08}\\
\rowcolor{ourslight} & AnomalyDINO + windows & 94.03$\pm$0.37 & 94.64$\pm$0.10 & 95.32$\pm$0.07 & 95.66$\pm$0.14\\
\rowcolor{ourslight} & LoupeAD (v3-B, Bilin.+$\sigma{=}4$) & 94.50$\pm$0.27 & 95.13$\pm$0.19 & 95.87$\pm$0.03 & 96.26$\pm$0.06\\
\rowcolor{oursrow} & \textbf{LoupeAD (v3-B + RGB-Guided, Ours)} & 94.98$\pm$0.20 & 95.58$\pm$0.16 & \textbf{96.23$\pm$0.01} & \textbf{96.57$\pm$0.07}\\
\bottomrule\end{tabularx}
\par\vspace{5pt}\setlength{\tabcolsep}{7.0pt}
\begin{tabularx}{\textwidth}{>{\raggedright\arraybackslash}Xrrrrr}\toprule
\textbf{Image AP (\%)} & 1-shot & 2-shot & 4-shot & 8-shot & All-shot\\\midrule
Template Difference & 66.42$\pm$1.00 & 67.38$\pm$1.31 & 68.50$\pm$0.92 & 69.28$\pm$1.15 & 67.90$\pm$0.62\\
HiAD + PatchCore & 71.99$\pm$1.66 & 76.60$\pm$1.41 & 80.95$\pm$1.86 & 84.07$\pm$0.50 & 78.40$\pm$1.13\\
D\&C + PatchCore & 78.97$\pm$0.68 & 81.73$\pm$0.33 & 84.79$\pm$0.58 & 86.02$\pm$0.23 & 82.88$\pm$0.25\\
WinCLIP+ (CLIP-L) & 83.04$\pm$0.90 & 85.35$\pm$1.77 & 88.01$\pm$0.40 & 88.97$\pm$1.41 & 86.34$\pm$0.91\\
AnomalyDINO (v2-S, agnostic) & 90.12$\pm$0.92 & 91.46$\pm$0.62 & 93.15$\pm$0.47 & 94.47$\pm$0.47 & 92.30$\pm$0.30\\
SubspaceAD (DINOv2-G 1.1B, 99\%-PCA) & 93.24$\pm$0.52 & 93.35$\pm$0.22 & 94.68$\pm$0.47 & 95.40$\pm$0.32 & 94.16$\pm$0.34\\
\emph{DictAS (aux. supervised)} & \emph{---} & \emph{---} & \emph{---} & \emph{---} & \emph{---}\\
\emph{FoundAD (seed 0)} & \emph{93.85} & \emph{93.34} & \emph{94.20} & \emph{94.21} & \emph{93.90}\\
\emph{GATE-AD (trained GNN, DINOv3-B/16)} & \emph{94.70$\pm$0.75} & \emph{\textbf{95.58$\pm$0.35}} & \emph{\textbf{96.53$\pm$0.15}} & \emph{96.76$\pm$0.10} & \emph{\textbf{95.89$\pm$0.33}}\\
\rowcolor{ourslight}AnomalyDINO + windows & 92.20$\pm$0.91 & 92.89$\pm$0.51 & 94.46$\pm$0.21 & 95.00$\pm$0.50 & 93.64$\pm$0.15\\
\rowcolor{ourslight}LoupeAD w/o crop (v3-B, 32K)$^\dagger$ & 94.27$\pm$0.30 & 94.75$\pm$0.17 & 95.81$\pm$0.36 & 96.25$\pm$0.42 & 95.27$\pm$0.17\\
\rowcolor{oursrow}\textbf{LoupeAD (v3-B, 104K, Ours)} & \textbf{94.77$\pm$0.45} & 95.29$\pm$0.09 & 96.45$\pm$0.30 & \textbf{96.97$\pm$0.30} & 95.87$\pm$0.06\\
\bottomrule\end{tabularx}
\par\vspace{3pt}{\raggedright\scriptsize $^\dagger$LoupeAD with and without the crop shares the RGB-guided pixel map. A dash indicates unavailable Image AP for DictAS, which reported image AUROC and pixel metrics. FoundAD uses seed~0.\par}
\end{table*}

\begin{table*}[!t]
\centering\scriptsize\setlength{\tabcolsep}{8.5pt}\renewcommand{\arraystretch}{0.92}
\caption{\textbf{All-shot stability on MVTec AD (15 categories)} (\%, 3-seed mean $\pm$ sample SD over seeds 0/1/2 under identical reference draws).}
\label{tab:app:mv15}
\begin{tabularx}{\textwidth}{l>{\raggedright\arraybackslash}Xrrrr}\toprule
Metric & Method & 1-shot & 2-shot & 4-shot & 8-shot\\\midrule
Image AUROC & Template Difference & 63.72$\pm$1.36 & 65.84$\pm$2.21 & 65.89$\pm$3.24 & 66.80$\pm$2.39\\
 & WinCLIP+ (VLM / CLIP-L, training-free) & 93.67$\pm$0.40 & 94.11$\pm$0.72 & 95.36$\pm$0.36 & 95.73$\pm$0.19\\
 & AnomalyDINO (v2-S, agnostic) & 95.64$\pm$0.42 & 96.63$\pm$0.44 & 97.59$\pm$0.23 & 98.05$\pm$0.05\\
 & SubspaceAD (DINOv2-G 1.1B, 99\%-PCA) & 95.87$\pm$1.08 & 96.94$\pm$1.73 & 97.96$\pm$0.12 & 98.10$\pm$0.09\\
\rowcolor{ourslight} & AnomalyDINO + windows & 94.19$\pm$0.97 & 94.87$\pm$0.57 & 96.40$\pm$0.22 & 97.04$\pm$0.07\\
\rowcolor{ourslight} & LoupeAD w/o crop (v3-B, 32K)$^\dagger$ & 96.37$\pm$0.18 & 96.83$\pm$0.47 & 98.15$\pm$0.40 & 98.33$\pm$0.37\\
\rowcolor{oursrow} & \textbf{LoupeAD (v3-B, 104K, Ours)} & \textbf{96.48$\pm$0.57} & \textbf{97.05$\pm$0.88} & \textbf{98.43$\pm$0.44} & \textbf{98.65$\pm$0.36}\\
\midrule
Pixel AUROC & Template Difference & 76.46$\pm$0.85 & 77.15$\pm$0.70 & 78.98$\pm$0.18 & 79.62$\pm$0.35\\
 & WinCLIP+ (VLM / CLIP-L, training-free) & 93.88$\pm$0.08 & 94.10$\pm$0.15 & 94.56$\pm$0.09 & 94.81$\pm$0.02\\
 & AnomalyDINO (v2-S, agnostic) & 80.77$\pm$0.08 & 80.96$\pm$0.04 & 81.21$\pm$0.02 & 81.36$\pm$0.01\\
 & SubspaceAD (DINOv2-G 1.1B, 99\%-PCA) & 97.51$\pm$0.17 & 97.72$\pm$0.01 & 97.91$\pm$0.01 & 97.96$\pm$0.02\\
\rowcolor{ourslight} & AnomalyDINO + windows & 81.81$\pm$0.13 & 81.94$\pm$0.05 & 82.19$\pm$0.03 & 82.31$\pm$0.04\\
\rowcolor{ourslight} & LoupeAD (v3-B, mask-free Bilin.+$\sigma{=}4$) & 97.62$\pm$0.12 & 97.76$\pm$0.08 & 98.07$\pm$0.04 & 98.20$\pm$0.06\\
\rowcolor{oursrow} & \textbf{LoupeAD (v3-B, mask-free + RGB-Guided, Ours)} & \textbf{97.70$\pm$0.12} & \textbf{97.83$\pm$0.09} & \textbf{98.15$\pm$0.04} & \textbf{98.27$\pm$0.07}\\
\midrule
Pixel AP & Template Difference & 15.48$\pm$0.60 & 16.37$\pm$1.04 & 17.70$\pm$0.34 & 18.66$\pm$0.24\\
 & WinCLIP+ (VLM / CLIP-L, training-free) & 39.90$\pm$0.48 & 40.50$\pm$1.25 & 42.21$\pm$0.18 & 43.11$\pm$0.11\\
 & AnomalyDINO (v2-S, agnostic) & 46.30$\pm$0.30 & 46.82$\pm$0.37 & 48.04$\pm$0.20 & 48.71$\pm$0.18\\
 & SubspaceAD (DINOv2-G 1.1B, 99\%-PCA) & 58.15$\pm$1.09 & 59.75$\pm$1.71 & 61.68$\pm$0.16 & 62.07$\pm$0.16\\
\rowcolor{ourslight} & AnomalyDINO + windows & 51.67$\pm$0.57 & 52.24$\pm$0.35 & 54.03$\pm$0.21 & 54.53$\pm$0.43\\
\rowcolor{ourslight} & LoupeAD (v3-B, mask-free Bilin.+$\sigma{=}4$) & 67.81$\pm$0.13 & 68.72$\pm$0.97 & 71.25$\pm$0.10 & 71.98$\pm$0.41\\
\rowcolor{oursrow} & \textbf{LoupeAD (v3-B, mask-free + RGB-Guided, Ours)} & \textbf{68.83$\pm$0.11} & \textbf{69.77$\pm$1.01} & \textbf{72.40$\pm$0.11} & \textbf{73.14$\pm$0.44}\\
\midrule
AUPRO@0.30 & Template Difference & 48.48$\pm$0.69 & 50.18$\pm$1.44 & 53.20$\pm$0.62 & 55.04$\pm$0.39\\
 & WinCLIP+ (VLM / CLIP-L, training-free) & 84.76$\pm$0.11 & 85.14$\pm$0.31 & 85.79$\pm$0.05 & 86.19$\pm$0.10\\
 & AnomalyDINO (v2-S, agnostic) & 71.02$\pm$0.13 & 71.40$\pm$0.09 & 71.88$\pm$0.07 & 72.13$\pm$0.02\\
 & SubspaceAD (DINOv2-G 1.1B, 99\%-PCA) & 94.50$\pm$0.33 & 94.82$\pm$0.09 & 95.12$\pm$0.05 & 95.24$\pm$0.01\\
\rowcolor{ourslight} & AnomalyDINO + windows & 72.05$\pm$0.35 & 72.29$\pm$0.14 & 72.81$\pm$0.04 & 73.02$\pm$0.04\\
\rowcolor{ourslight} & LoupeAD (v3-B, mask-free Bilin.+$\sigma{=}4$) & 94.86$\pm$0.48 & 95.20$\pm$0.29 & 95.97$\pm$0.04 & 96.31$\pm$0.12\\
\rowcolor{oursrow} & \textbf{LoupeAD (v3-B, mask-free + RGB-Guided, Ours)} & \textbf{95.05$\pm$0.46} & \textbf{95.37$\pm$0.30} & \textbf{96.13$\pm$0.04} & \textbf{96.45$\pm$0.12}\\
\bottomrule\end{tabularx}
\par\vspace{3.5pt}\setlength{\tabcolsep}{10.0pt}
\begin{tabularx}{\textwidth}{>{\raggedright\arraybackslash}Xrrrrr}\toprule
\textbf{Image AP (\%)} & 1-shot & 2-shot & 4-shot & 8-shot & All-shot\\\midrule
Template Difference & 82.96$\pm$0.73 & 83.77$\pm$0.91 & 83.70$\pm$1.74 & 83.49$\pm$1.27 & 83.48$\pm$0.88\\
WinCLIP+ (VLM / CLIP-L, training-free) & 96.94$\pm$0.32 & 97.10$\pm$0.28 & 97.62$\pm$0.16 & 97.81$\pm$0.09 & 97.37$\pm$0.16\\
AnomalyDINO (v2-S, agnostic) & \textbf{98.23$\pm$0.23} & \textbf{98.57$\pm$0.35} & 98.98$\pm$0.15 & 99.12$\pm$0.09 & \textbf{98.72$\pm$0.19}\\
SubspaceAD (DINOv2-G 1.1B, 99\%-PCA) & 97.92$\pm$0.28 & 98.48$\pm$0.73 & 98.90$\pm$0.18 & 98.96$\pm$0.09 & 98.57$\pm$0.27\\
\rowcolor{ourslight}AnomalyDINO + windows & 97.48$\pm$0.83 & 97.86$\pm$0.39 & 98.46$\pm$0.12 & 98.78$\pm$0.05 & 98.15$\pm$0.33\\
\rowcolor{ourslight}LoupeAD w/o crop (v3-B, 32K)$^\dagger$ & 97.97$\pm$0.52 & 98.30$\pm$0.15 & 98.88$\pm$0.25 & 98.92$\pm$0.30 & 98.52$\pm$0.31\\
\rowcolor{oursrow}\textbf{LoupeAD (v3-B, 104K, Ours)} & 98.03$\pm$0.36 & 98.39$\pm$0.13 & \textbf{99.03$\pm$0.27} & \textbf{99.14$\pm$0.31} & 98.65$\pm$0.22\\
\bottomrule\end{tabularx}
\par\vspace{2pt}{\raggedright\scriptsize $^\dagger$LoupeAD with and without the crop shares the RGB-guided pixel map. Image AP without the crop uses the FP32 scores paired to LoupeAD.\par}
\end{table*}

\begin{table*}[!t]
\centering\scriptsize
\caption{\textbf{Per-category MVTec AD 4-shot comparison} (\%, 3-seed mean over seeds 0, 1, and 2 across 10 object and 5 full-frame texture classes). Across the five textures, switching from AnomalyDINO to the complete mask-free DINOv3/RGB pipeline raises Pixel AUROC from $62.92\%$ to \textbf{98.44\%} ($+35.52$ pts) and Pixel AP from $33.05\%$ to \textbf{71.06\%}.}
\label{tab:app:mvcat}
\setlength{\tabcolsep}{3.6pt}\renewcommand{\arraystretch}{0.91}
\begin{tabularx}{\textwidth}{>{\raggedright\arraybackslash}Xrrrrrrrrrrrr}\toprule
& \multicolumn{2}{c}{Template Difference} & \multicolumn{3}{c}{AnomalyDINO} & \multicolumn{3}{c}{AnomalyDINO + windows} & \multicolumn{4}{c}{\cellcolor{oursrow}\textbf{LoupeAD (Mask-Free)}}\\
\cmidrule(lr){2-3}\cmidrule(lr){4-6}\cmidrule(lr){7-9}\cmidrule(l){10-13}
Category & I-AUC & P-AUC & I-AUC & P-AUC & P-AP & I-AUC & P-AUC & P-AP & \cellcolor{oursrow}I-AUC & \cellcolor{oursrow}P-AUC & \cellcolor{oursrow}P-AP & \cellcolor{oursrow}PRO@.30\\\midrule
\multicolumn{13}{l}{\itshape Object Categories (10 classes, 4-shot, 3-seed mean)}\\ 
\texttt{bottle} & 84.9 & 84.3 & \textbf{100.0} & 84.1 & 64.8 & 99.8 & 83.3 & 65.8 & \cellcolor{oursrow}99.6 & \cellcolor{oursrow}\textbf{98.2} & \cellcolor{oursrow}\textbf{84.9} & \cellcolor{oursrow}96.1\\
\texttt{cable} & 63.2 & 76.4 & 93.8 & 93.0 & 58.3 & 94.9 & 93.0 & 60.7 & \cellcolor{oursrow}\textbf{95.4} & \cellcolor{oursrow}\textbf{96.8} & \cellcolor{oursrow}\textbf{73.3} & \cellcolor{oursrow}92.5\\
\texttt{capsule} & 61.7 & 86.9 & 95.0 & 98.8 & 51.5 & 94.8 & 98.8 & 56.8 & \cellcolor{oursrow}\textbf{96.0} & \cellcolor{oursrow}\textbf{99.0} & \cellcolor{oursrow}\textbf{61.7} & \cellcolor{oursrow}97.8\\
\texttt{hazelnut} & 77.7 & 93.2 & 99.9 & 99.6 & 82.6 & 99.8 & 99.6 & 87.2 & \cellcolor{oursrow}\textbf{100.0} & \cellcolor{oursrow}\textbf{99.7} & \cellcolor{oursrow}\textbf{92.4} & \cellcolor{oursrow}95.1\\
\texttt{metal\_nut} & 40.9 & 81.2 & 99.7 & 96.9 & 79.3 & 98.9 & 96.7 & \textbf{80.0} & \cellcolor{oursrow}\textbf{99.9} & \cellcolor{oursrow}\textbf{97.3} & \cellcolor{oursrow}\textbf{80.0} & \cellcolor{oursrow}95.3\\
\texttt{pill} & 64.4 & 90.0 & 97.0 & 97.8 & 71.1 & 97.3 & \textbf{98.4} & \textbf{76.6} & \cellcolor{oursrow}\textbf{98.6} & \cellcolor{oursrow}96.1 & \cellcolor{oursrow}62.1 & \cellcolor{oursrow}98.0\\
\texttt{screw} & 56.0 & 85.1 & 91.8 & 98.7 & 40.8 & 91.3 & \textbf{98.9} & 53.6 & \cellcolor{oursrow}\textbf{96.1} & \cellcolor{oursrow}98.6 & \cellcolor{oursrow}\textbf{63.6} & \cellcolor{oursrow}94.4\\
\texttt{toothbrush} & 73.9 & 93.7 & \textbf{99.6} & 99.2 & 60.0 & 96.7 & 99.3 & 69.2 & \cellcolor{oursrow}\textbf{99.6} & \cellcolor{oursrow}\textbf{99.5} & \cellcolor{oursrow}\textbf{76.6} & \cellcolor{oursrow}97.5\\
\texttt{transistor} & 66.3 & 78.4 & \textbf{97.2} & 80.3 & 36.4 & 95.9 & 80.6 & 38.4 & \cellcolor{oursrow}94.2 & \cellcolor{oursrow}\textbf{95.5} & \cellcolor{oursrow}\textbf{59.2} & \cellcolor{oursrow}90.4\\
\texttt{zipper} & 59.9 & 83.9 & 95.9 & 55.3 & 10.5 & 97.3 & 62.7 & 25.8 & \cellcolor{oursrow}\textbf{99.0} & \cellcolor{oursrow}\textbf{99.3} & \cellcolor{oursrow}\textbf{76.9} & \cellcolor{oursrow}97.9\\
\rowcolor{ourslight}\textbf{10-Object Mean} & 64.87 & 85.30 & 96.99 & 90.36 & 55.53 & 96.67 & 91.14 & 61.41 & \textbf{97.85} & \textbf{98.00} & \textbf{73.07} & \textbf{95.50}\\\midrule
\multicolumn{13}{l}{\itshape Full-Frame Texture Categories (5 classes, 4-shot, 3-seed mean)}\\ 
\texttt{carpet} & 43.0 & 55.7 & \textbf{99.8} & 78.0 & 44.2 & 97.0 & 82.1 & 52.9 & \cellcolor{oursrow}98.5 & \cellcolor{oursrow}\textbf{99.5} & \cellcolor{oursrow}\textbf{76.8} & \cellcolor{oursrow}98.8\\
\texttt{grid} & 64.4 & 55.0 & 99.7 & 71.1 & 27.5 & 95.8 & 73.3 & 38.7 & \cellcolor{oursrow}\textbf{100.0} & \cellcolor{oursrow}\textbf{99.5} & \cellcolor{oursrow}\textbf{64.9} & \cellcolor{oursrow}97.9\\
\texttt{leather} & 79.5 & 91.1 & 99.7 & 44.0 & 11.7 & 98.3 & 45.6 & 19.8 & \cellcolor{oursrow}\textbf{100.0} & \cellcolor{oursrow}\textbf{99.5} & \cellcolor{oursrow}\textbf{58.3} & \cellcolor{oursrow}99.2\\
\texttt{tile} & 65.8 & 56.0 & 99.7 & 56.6 & 39.3 & 99.0 & 55.8 & 38.2 & \cellcolor{oursrow}\textbf{100.0} & \cellcolor{oursrow}\textbf{97.7} & \cellcolor{oursrow}\textbf{82.0} & \cellcolor{oursrow}94.7\\
\texttt{wood} & 86.9 & 73.9 & 95.1 & 64.9 & 42.6 & 89.2 & 64.8 & 46.7 & \cellcolor{oursrow}\textbf{99.4} & \cellcolor{oursrow}\textbf{95.9} & \cellcolor{oursrow}\textbf{73.3} & \cellcolor{oursrow}96.3\\
\rowcolor{ourslight}\textbf{5-Texture Mean} & 67.94 & 66.34 & 98.80 & 62.92 & 33.05 & 95.84 & 64.31 & 39.26 & \textbf{99.58} & \textbf{98.44} & \textbf{71.06} & \textbf{97.37}\\\midrule
\rowcolor{oursrow}\textbf{All-15 Mean} & 65.89 & 78.98 & 97.59 & 81.21 & 48.04 & 96.40 & 82.19 & 54.03 & \textbf{98.43} & \textbf{98.15} & \textbf{72.40} & \textbf{96.13}\\\bottomrule
\end{tabularx}

\end{table*}

\paragraph{Object and texture localization on MVTec AD (Table~\ref{tab:app:mvcat}).}
AnomalyDINO's \texttt{agnostic} preprocessing fits a first-component PCA foreground mask that works well on isolated objects on clean backgrounds ($90.36\%$ 10-object Pixel AUROC), yet discards large normal regions on full-frame industrial textures ($44.0\%$ on \texttt{leather}, $56.6\%$ on \texttt{tile}, $62.92\%$ 5-texture mean). Under AnomalyDINO + windows (\texttt{agnostic} DINOv2-S/14), four-window cropping still raises Pixel AP on 14/15 classes ($48.04\%\to 54.03\%$), but remains bounded by the foreground mask. The full pipeline combines four windows, mask-free \texttt{DINOv3-B/16} features, and RGB-guided localization. Relative to AnomalyDINO, it lifts the 5 texture categories from $62.92\%$ to \textbf{98.44\%} Pixel AUROC ($+55.5$ on \texttt{leather}, $+41.1$ on \texttt{tile}) and from $33.05\%$ to \textbf{71.06\%} Pixel AP, while simultaneously improving the 10 object categories from $90.36\%$ to \textbf{98.00\%} Pixel AUROC ($55.53\%\to \textbf{73.07\%}$ P-AP).

\enterappflow
\begin{multicols}{2}[\section{Efficiency, Calibration, and Demo Replay}\label{app:calib_demo}]
Table~\ref{tab:app:eff} expands the efficiency comparison in Table~\ref{tab:eff}. Panel~A reports latency percentiles, peak GPU allocation during setup and inference, and persistent state. Panel~B gives standalone timings, including the fixed-center crop proxy. Panel~C breaks down encoding, matching, scoring, and registration for the baselines. At the 20-normal $q_{95}$ cutoff, LoupeAD raises VisA-12 recall by $9.5$ percentage points and lowers normal FPR by $3.4$ points relative to AnomalyDINO (Table~\ref{tab:app:q95}). Figure~\ref{fig:app:demo} shows four representative LoupeAD w/o crop outputs from the offline demo replay. The public inference entry point is \href{https://github.com/kaigeliang/LoupeAD/blob/main/scripts/predict_loupead.py}{\texttt{scripts/predict\_loupead.py}}.

\end{multicols}
\vspace{10pt}
\noindent\begin{minipage}{\textwidth}
\centering\scriptsize\setlength{\tabcolsep}{3pt}\renewcommand{\arraystretch}{0.98}
\captionsetup{type=table}
\caption{\textbf{Setup and inference costs at four shots.} Mean query latency includes image decoding, feature extraction, and $448^2$ map rendering on the same 120 VisA Core-6 images and RTX~A6000. LoupeAD encodes $512^2$ windows in mixed precision. GPU is peak query allocation. Accuracy uses VisA-12. Table~\ref{tab:app:res_cost} uses a separate shared-GPU session.}\label{tab:eff}
\begin{tabularx}{\textwidth}{>{\raggedright\arraybackslash}Xrrrrr}\toprule
 & & \multicolumn{2}{c}{Core-6 inference} & \multicolumn{2}{c}{VisA-12 (\%)}\\
\cmidrule(lr){3-4}\cmidrule(l){5-6}
Method & Setup & Query (ms) & GPU (GiB) & I-AUC & P-AP\\\midrule
FoundAD & 8.18\,h$^*$ & \textbf{72.2} & 0.48 & 94.59 & 46.47\\
GATE-AD & 169.5\,s & 128.0 & \textbf{0.41} & 96.00 & 39.81\\
SubspaceAD & 329.6\,s & 1,361.9 & 24.37 & 94.97 & 41.53\\
\rowcolor{ourslight}LoupeAD w/o crop & \textbf{3.32\,s} & 211.7 & 0.96 & 95.73 & \textbf{62.56}\\
\rowcolor{oursrow}\textbf{LoupeAD} & 10.04\,s & 226.1 & 1.38 & \textbf{96.64} & \textbf{62.56}\\\bottomrule
\end{tabularx}
\par\vspace{2pt}
{\raggedright\scriptsize Setup is per class except $^*$FoundAD, which trains jointly on all 12. FoundAD and GATE-AD use recorded training times. Accuracy averages three seeds except for FoundAD (seed~0).\par}
\end{minipage}
\vspace{14pt}
\noindent\begin{minipage}{\textwidth}
\centering
\captionsetup{type=figure}
\includegraphics[width=0.96\textwidth]{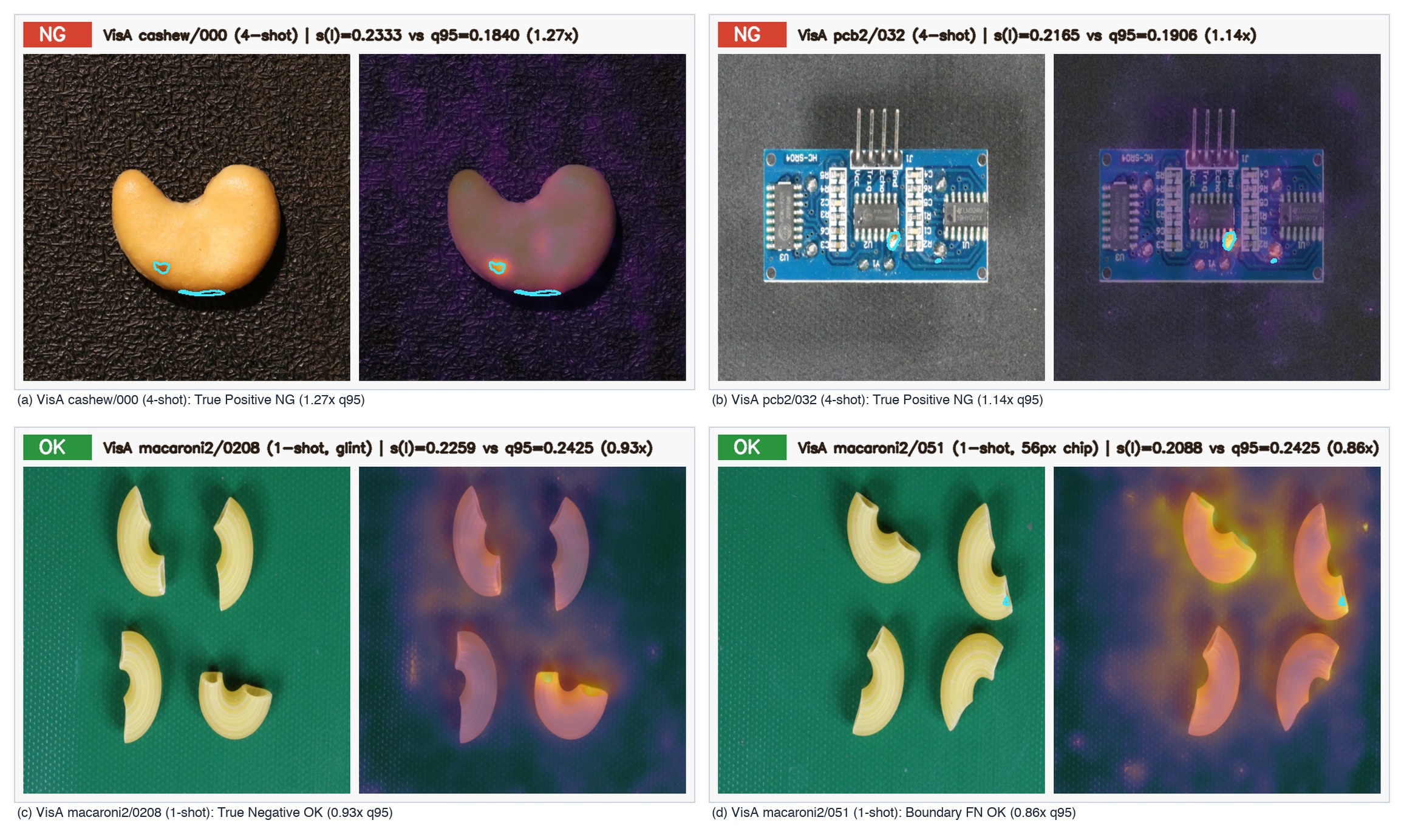}
\caption{\textbf{Four LoupeAD w/o crop outputs from the offline demo replay.} Each panel shows the input with cyan ground-truth outlines where present, the $448^2$ RGB-guided anomaly overlay, raw score $s(I)$, 20-normal $q_{95}$ threshold, and OK/NG verdict. \textbf{(a)} \texttt{cashew/000} and \textbf{(b)} \texttt{pcb2/032} trigger NG alarms with localized defects. \textbf{(c)} \texttt{macaroni2/0208} stays below $q_{95}$ despite specular glint (TN). \textbf{(d)} \texttt{macaroni2/051} contains a localized 56-px corner chip but is classified OK at $0.86\times q_{95}$ (1-shot false negative) (Case~5 in Fig.~\ref{fig:qualitative}). In \texttt{anomaly\_demo.zip}, the cards and \texttt{demo\_predictions.json} give ratios of 1.2681, 1.1354, 0.9313 and 0.8607 in panel order. This four-window mode is LoupeAD-Fast (CLI aliases \texttt{fast}, \texttt{direct}). The two four-shot Fast replays use mixed precision and black rotation borders. Each comparison mode uses its own calibrated cutoff.}
\label{fig:app:demo}
\end{minipage}\par
\vspace{10pt}
\noindent{\appendixtableefftrue\appendixtableqninefivefalse\ifappendixtableeff
\noindent\begin{minipage}{\textwidth}
\centering\scriptsize\setlength{\tabcolsep}{6.0pt}\renewcommand{\arraystretch}{1.02}
\captionsetup{type=table}
\caption{\textbf{Setup and inference on the RTX A6000.} Panel A times the same 120 VisA Core-6 queries for all five methods ($K=4$). Panels B and C report standalone timings and a per-stage breakdown under their respective measurement protocols.}
\label{tab:app:eff}
\begin{tabularx}{\textwidth}{>{\raggedright\arraybackslash}Xrrrrrrl}\toprule
\multicolumn{8}{l}{\textbf{A. Matched queries on VisA Core-6}}\\
 & & \multicolumn{1}{c}{Alarm (ms)} & \multicolumn{3}{c}{Score and map (ms)} & \multicolumn{1}{c}{Peak GPU (GiB)} & Persistent state\\
\cmidrule(lr){3-3}\cmidrule(lr){4-6}\cmidrule(lr){7-7}
Method & Setup & Mean & Mean & P50 & P95 & Build / query & (MiB)\\\midrule
FoundAD & 8.18 h/12 classes & --- & 72.2 & 72.1 & 77.3 & --- / 0.48 & 42.9 shared checkpoint\\
GATE-AD & 169.5 s/class & --- & 128.0 & 124.7 & 148.1 & --- / 0.41 & 3.8 class head\\
SubspaceAD & 329.6 s/class & --- & 1,361.9 & 1,404.1 & 1,432.1 & 24.44 / 24.37 & 18.0--20.5 CPU PCA\\
\rowcolor{ourslight}LoupeAD w/o crop & 3.32 s/class & 166.9 & 211.7 & 212.6 & 225.2 & 1.34 / 0.96 & 384 GPU bank\\
\rowcolor{oursrow}LoupeAD & 10.04 s/class & 186.0 & 226.1 & 226.7 & 239.9 & 1.75 / 1.38 & 816 GPU bank\\
\bottomrule\end{tabularx}
\par\vspace{5pt}
\begin{tabularx}{\textwidth}{>{\raggedright\arraybackslash}Xrrrrrrr}\toprule
\multicolumn{8}{l}{\textbf{B. Standalone timings on VisA}}\\
Method & Build (s) & Mean (ms / \%) & P50 (ms) & P95 (ms) & With RGB (ms) & Peak GPU (MiB) & Bank (MiB)\\\midrule
Template (native, CPU) & --- & 58.8 & 62.6 & 70.5 & --- & 0 & 4 imgs\\
Template (square, unregistered) & 0.12 & 43.5 & 43.5 & 44.0 & --- & 0.0 & 9.2\\
Template + ECC (square) & 0.14 & 92.2 & 89.3 & 117.2 & --- & 0.0 & 9.2\\
Conv-AE (square) & --- & 57.6 & 55.9 & 64.7 & --- & 9.8 & 0.0\\
AnomalyCLIP (square 448) & --- & 136.5 & 132.1 & 155.9 & --- & 1,887.9 & 0.0\\
AnomalyCLIP (native 518) & --- & 196.1 & 193.0 & 213.7 & --- & 2,051.6 & 0.0\\
AnomalyDINO (square 448) & 1.46 & 66.1 & 66.1 & 67.1 & --- & 205.8 & 48.0\\
AnomalyDINO (native)$^{a}$ & 2.29 & 142.2 & 141.9 & 144.7 & --- & 262.5 & 59.8\\
\rowcolor{ourslight}AnomalyDINO + windows (FP32+PCA)$^{b}$ & 1.52 & 124.5 & 122.8 & 127.3 & --- & 442.1 & 192\\
\rowcolor{ourslight}LoupeAD w/o crop (FP16 bank)$^{c}$ & 3.45 & 134.2 & 126.1 & 193.2 & 190.2 & 1,753.8 & 384\\
\rowcolor{oursrow}LoupeAD (fixed-center proxy)$^{d}$ & 7.73 & +14.9\% & 125.2 & 135.2 & --- & 3,277.2 & 816\\
\bottomrule\end{tabularx}
\par\vspace{5pt}
\begin{tabularx}{\textwidth}{l>{\raggedright\arraybackslash}Xrrrr}\toprule
\multicolumn{6}{l}{\textbf{C. Per-stage timing breakdown}}\\
Benchmark & Method & Encode / recon. (ms) & Match kernel (ms) & Scoring + map (ms) & Registration (ms)\\\midrule
VisA Core-6 & Template (square, unregistered) & --- & --- & 16.2 & 0.0\\
 & Template + ECC (square) & --- & --- & 16.3 & 49.6\\
 & Conv-AE (square) & 6.6 & --- & 11.7 & 0.0\\
 & AnomalyCLIP (square 448) & 94.5 & 1.60 & 15.6 & 0.0\\
 & AnomalyCLIP (native 518) & 142.9 & 1.71 & 17.5 & 0.0\\
 & AnomalyDINO (square 448) & 12.5 & 1.66 & 25.5 & 0.0\\
 & AnomalyDINO (native) & 14.1 & 2.51 & 87.1 & 0.0\\
\midrule
MVTec AD-15 & AnomalyDINO (native) & 12.6 & 1.90 & 71.1 & ---\\
 & AnomalyCLIP (native 518) & 143.6 & 1.80 & 15.8 & ---\\
\bottomrule\end{tabularx}
\par\vspace{4pt}
{\raggedright\scriptsize\setlength{\parskip}{2.2pt}
\textit{Panel A.} Each class uses four references, three disjoint warmups, and the first 20 test images (seed~0, batch size one). Timings run from file open to a host-visible score and $448^2$ map, with GPU synchronization. Alarm-only omits map rendering. GPU memory is peak per-process PyTorch allocation. Other processes held about 20\,GiB at the measurement snapshots.\par
FoundAD and GATE-AD use FP32 and recorded training times (2,000 joint epochs and 158.8--177.4\,s/class, respectively). With a warmed encoder, SubspaceAD fits FP64 PCA to FP32 features in two passes over 124 reference views (328.1--332.2\,s/class). LoupeAD without and with the crop builds in 3.24--3.50 and 9.87--10.17\,s/class, respectively (BF16 encoding, FP16 banks, black-padded Pillow rotations). VisA-12 image AUROC uses FP32 scores with reflected rotation borders. Pixel AP uses the shared RGB-guided map. LoupeAD stores 0.84\,MiB of CPU descriptors. Alarm-only P50/P95 are 167.8/183.2\,ms without the crop and 188.1/195.6\,ms with it.\par
For each trained baseline, all 120 scores and six sampled maps match evaluation outputs within $1.1\times 10^{-6}$ absolute error. Within each LoupeAD mode, all 120 scores match with and without rendering. The six sampled maps match across modes. SubspaceAD passed live output checks, and the six archived evaluation outputs were unavailable for direct comparison.\par
\textit{Panels B and C.} $^{a}$Native AnomalyDINO uses a 448-pixel short edge. P50/P95 for Template, Conv-AE, AnomalyCLIP, and AnomalyDINO average category percentiles (AnomalyDINO seed~17). Stage timers exclude decoding and preprocessing. Scoring includes the match kernel. $^{b}$FP32 four-window retrieval uses a whole-query PCA mask (192\,MiB across 24 builds). Build and query timings include decoding.\par
$^{c}$Timing without the crop spans decoding through 1-NN. With single-thread CPU RGB filtering, mean/P50/P95 are 190.2/187.8/201.7\,ms. Filtering a loaded input takes 40.4\,ms at the median. Peak allocation includes 326.9\,MiB of weights.\par
$^{d}$The 14.9\% mean overhead is from a separate paired CPU test. The A6000 proxy uses a fixed crop center on 35 predecoded \texttt{candle} images and omits stitching and RGB filtering. Median crop latency is 19.0\,ms. Coarse-only P50/P95 are 107.7/113.3\,ms. Build peaks at 1,835.3\,MiB, and the bank with pooled descriptors occupies 816.4\,MiB.\par}
\end{minipage}
\fi

\ifappendixtableqninefive
\noindent\begin{minipage}{\textwidth}
\centering\scriptsize\setlength{\tabcolsep}{7.8pt}\renewcommand{\arraystretch}{1.06}
\captionsetup{type=table}
\caption{\textbf{Per-shot 20-normal $q_{95}$ OK/NG calibration operating points (Normal FPR\% / Anomaly Recall\%)} across identical reference draws (seeds 0/1/2). Every category reserves its first 20 sorted normal training images solely to compute the linear 95th-percentile alarm threshold, never entering any memory bank.}
\label{tab:app:q95}
\begin{tabularx}{\textwidth}{l>{\raggedright\arraybackslash}Xrrrrr}\toprule
Benchmark & Method & 1-shot (FPR/Rec) & 2-shot (FPR/Rec) & 4-shot (FPR/Rec) & 8-shot (FPR/Rec) & All-Shot Mean\\\midrule
VisA Core-6 & Template Difference & 2.4 / 9.6 & 3.6 / 13.2 & 9.0 / 17.4 & 12.9 / 22.9 & 7.0 / 15.8\\
 & AnomalyDINO (v2-S) & 13.4 / 84.7 & 15.4 / 90.0 & 14.9 / 91.4 & 17.6 / 92.7 & 15.3 / 89.7\\
\rowcolor{ourslight} & AnomalyDINO + windows & 7.8 / 83.2 & 11.1 / 86.4 & 11.6 / 87.3 & 13.6 / 88.1 & 11.0 / 86.2\\
\rowcolor{ourslight} & LoupeAD w/o crop & 9.6 / 89.1 & 10.6 / 88.9 & 10.6 / 90.0 & 12.3 / 91.9 & 10.8 / 90.0\\
\rowcolor{oursrow} & \textbf{LoupeAD (Ours)} & 8.8 / 88.7 & 10.3 / 90.0 & 11.0 / 91.2 & 11.9 / 93.6 & 10.5 / 90.8\\
\midrule
VisA-12 & Template Difference & 8.4 / 15.6 & 8.3 / 18.1 & 12.7 / 23.8 & 14.1 / 25.6 & 10.9 / 20.8\\
 & AnomalyDINO (v2-S) & 11.3 / 65.1 & 13.0 / 71.5 & 11.5 / 71.4 & 11.8 / 74.4 & 11.9 / 70.6\\
 & SubspaceAD (1.1B, 99\%-PCA) & 8.6 / 70.8 & 8.6 / 70.0 & 9.2 / 72.8 & 8.6 / 74.7 & 8.7 / 72.1\\
\rowcolor{ourslight} & AnomalyDINO + windows & 7.5 / 67.2 & 9.3 / 68.9 & 8.8 / 70.6 & 9.8 / 73.2 & 8.9 / 70.0\\
\rowcolor{ourslight} & LoupeAD w/o crop & 8.5 / 73.9 & 9.4 / 74.5 & 8.9 / 77.0 & 9.4 / 79.0 & 9.0 / 76.1\\
\rowcolor{oursrow} & \textbf{LoupeAD (Ours)} & 7.4 / 76.1 & 8.8 / 78.9 & 8.7 / 81.8 & 9.2 / 83.7 & 8.5 / 80.1\\
\midrule
MVTec AD-15 & Template Difference & 13.7 / 29.5 & 13.0 / 29.5 & 13.0 / 28.1 & 14.2 / 28.6 & 13.4 / 28.9\\
 & WinCLIP+ (CLIP-L) & 13.0 / 78.6 & 14.8 / 79.7 & 13.5 / 82.3 & 14.8 / 84.0 & 14.0 / 81.2\\
\rowcolor{ourslight} & LoupeAD w/o crop (BF16) & 14.4 / 89.8 & 13.3 / 91.0 & 14.4 / 94.3 & 14.9 / 95.0 & 14.2 / 92.5\\
\rowcolor{oursrow} & \textbf{LoupeAD (Ours)} & 14.4 / 90.8 & 13.6 / 91.1 & 14.8 / 94.5 & 15.1 / 95.5 & 14.5 / 93.0\\
\bottomrule\end{tabularx}
\par\vspace{4pt}{\raggedright\scriptsize On VisA Core-6, \textbf{LoupeAD} reduces normal FPR by $4.8$ points relative to AnomalyDINO ($10.5\%$ vs.\ $15.3\%$) while increasing recall ($90.8\%$ vs.\ $89.7\%$). On VisA-12, it gains $9.5$ points of recall ($80.1\%$ vs.\ $70.6\%$) and lowers FPR ($8.5\%$ vs.\ $11.9\%$).\par}
\end{minipage}
\fi
}\par

\vspace{14pt}
\noindent{\appendixtableefffalse\appendixtableqninefivetrue}\par

\vspace{18pt}
\begin{multicols}{2}[\section{Mechanistic Controls and Coverage}\label{app:single}]
\paragraph{View-compatibility and defect-size coverage.}
Tables~\ref{tab:app:three}--\ref{tab:app:coverage} report the controlled DINOv2-S/14 and WideResNet-50-2 diagnostics in Secs.~\ref{sec:density}--\ref{sec:controlled}. Downsampling before cropping (\emph{Down-4W}) retains $94.3\%$ (VisA) and $94.0\%$ (MVTec AD) of the source-resolution window gain. At equal bank capacity, matching query and reference views gives a $+12.76$-point interaction on VisA and $+4.56$ points on MVTec AD. Coverage gains over Whole-448 peak at up to 200 pixels on VisA and at 201--1,003 pixels on MVTec AD.
\end{multicols}
\vspace{8pt}
\noindent\begin{minipage}[t]{.486\textwidth}
\centering\scriptsize\setlength{\tabcolsep}{2.2pt}\renewcommand{\arraystretch}{1.44}
\captionsetup{type=table}
\caption{\textbf{Downsampling before cropping retains 94.0--94.3\% of DINOv2 gain.} 4-shot 3-seed Pixel AP (\%); $\mathrm{Ret.}=(\mathrm{Down}-W)/(\mathrm{Src}-W)$.}
\label{tab:app:three}
\begin{tabular*}{\columnwidth}{@{\extracolsep{\fill}}lrrrrr@{}}\toprule
Dataset / backbone & Whole & Down-4W & Src-4W & Src$-$Down & Ret.\\\midrule
VisA, DINOv2-S & 41.78 & 47.48 & 47.83 & $+0.35$ & \textbf{94.3\%}\\
MVTec, DINOv2-S & 49.22 & 53.22 & 53.48 & $+0.25$ & \textbf{94.0\%}\\
MVTec, WRN-50-2 & 54.81 & 56.14 & 56.66 & $+0.52$ & 71.7\%\\\bottomrule
\end{tabular*}
\end{minipage}\hfill
\begin{minipage}[t]{.486\textwidth}
\centering\scriptsize\setlength{\tabcolsep}{2.2pt}\renewcommand{\arraystretch}{0.96}
\captionsetup{type=table}
\caption{\textbf{Query--reference view compatibility.} Single-branch 4-shot Pixel AP (\%) at equal bank capacity ($8{,}192K$ tokens, frozen DINOv2-S/14).}
\label{tab:app:cross}
\begin{tabular*}{\columnwidth}{@{\extracolsep{\fill}}lrrrr@{}}\toprule
&\multicolumn{2}{c}{VisA references}&\multicolumn{2}{c}{MVTec references}\\
\cmidrule(lr){2-3}\cmidrule(l){4-5}
Query view & Whole & Crop & Whole & Crop\\\midrule
Whole query & \textbf{41.78} & 36.28 & \textbf{49.21} & 47.52\\
Crop query & 39.84 & \textbf{47.10} & 50.41 & \textbf{53.27}\\\midrule
Framing interaction $I_{\mathrm{view}}$ & \multicolumn{2}{c}{$+12.76\;[+8.24,+18.11]$} & \multicolumn{2}{c}{$+4.56\;[+2.41,+7.31]$}\\\bottomrule
\end{tabular*}
\end{minipage}

\par\vspace{14pt}
\noindent\begin{minipage}{\textwidth}
\centering\scriptsize\setlength{\tabcolsep}{4.2pt}\renewcommand{\arraystretch}{0.98}
\captionsetup{type=table}
\caption{\textbf{Mean defect-component coverage (\%) at 1\% pixel FPR across defect-area bins} (4-shot DINOv2-S/14, 95\% bootstrap CIs for AnomalyDINO + windows minus Whole-448).}
\label{tab:app:coverage}
\begin{tabular*}{\textwidth}{@{\extracolsep{\fill}}llrrrrr@{}}\toprule
Dataset & Area bin ($448^2$ grid) & Components & Whole-448 & AnomalyDINO + windows & Whole-840 & AnomalyDINO + windows $-$ Whole-448\\\midrule
VisA & Tiny ($\le 200$ px) & 3,480 & 65.79 & \textbf{75.65} & 74.24 & $+9.86\;[+6.75,+13.38]$\\
 & Small (201--1,003 px) & 697 & 76.60 & 82.01 & \textbf{82.57} & $+5.41\;[+2.81,+7.87]$\\
 & Medium (1,004--4,014 px) & 177 & 82.71 & \textbf{85.58} & 85.32 & $+2.88\;[+0.41,+5.27]$\\
 & Large ($\ge 4{,}015$ px) & 79 & 63.49 & 68.67 & \textbf{70.08} & $+5.18\;[+0.85,+9.12]$\\\midrule
MVTec AD & Tiny ($\le 200$ px) & 261 & 65.33 & 70.35 & \textbf{72.23} & $+5.02\;[+1.68,+10.42]$\\
 & Small (201--1,003 px) & 549 & 57.83 & \textbf{63.92} & 63.34 & $+6.09\;[+2.73,+9.21]$\\
 & Medium (1,004--4,014 px) & 565 & 53.59 & \textbf{57.66} & 57.55 & $+4.06\;[+2.21,+5.38]$\\
 & Large ($\ge 4{,}015$ px) & 510 & 50.94 & \textbf{55.50} & 54.98 & $+4.57\;[+1.85,+8.85]$\\\bottomrule
\end{tabular*}
\end{minipage}

\par\vspace{18pt}
\begin{multicols}{2}[\subsection{Spectral Expansion and Fixed-Rank PCA}\label{app:spectral}]
Tables~\ref{tab:scoreeffect}, \ref{tab:app:spectral}, and~\ref{tab:app:fixed_rank} report how the reference covariance spectrum changes across variance thresholds ($d_{90}, d_{95}, d_{99}$) and how fixing the PCA rank affects query residuals on 4-shot VisA (2,162 test images, seed 0, unmasked). Clamping cropped PCA to Whole-840's exact rank recovers $+0.27$ of the $-3.14$ AP drop. Spectral expansion and non-nested distribution shifts jointly penalize linear subspaces under cropping.
\end{multicols}
\vspace{8pt}
\noindent\begin{minipage}{\textwidth}
\centering\footnotesize\setlength{\tabcolsep}{3pt}
\captionsetup{type=table}
\caption{\textbf{Windowing favors cosine 1-NN at every budget.} The interaction $I=\Delta_{\mathrm{PCA}}-\Delta_{\mathrm{NN}}$ compares Four-Window minus Whole-840 pixel AP (percentage points, 95\% paired bootstrap intervals over categories, frozen DINOv2-S/14).}\label{tab:scoreeffect}
\begin{tabular*}{\linewidth}{@{\extracolsep{\fill}}lrr@{}}\toprule
Shot budget $K$ & VisA (12 categories) & MVTec AD (15 categories)\\\midrule
1-shot & $-2.29\;[-3.84,-0.77]$ & $-2.54\;[-3.88,-1.31]$\\
2-shot & $-3.00\;[-4.48,-1.67]$ & $-2.53\;[-4.08,-1.15]$\\
4-shot & $-3.12\;[-4.69,-1.58]$ & $-2.82\;[-4.15,-1.64]$\\
8-shot & $-3.21\;[-4.76,-1.81]$ & $-2.96\;[-4.05,-1.86]$\\\bottomrule
\end{tabular*}
\end{minipage}
\vspace{10pt}
\noindent\begin{minipage}{\textwidth}
\centering\scriptsize\setlength{\tabcolsep}{0pt}\renewcommand{\arraystretch}{1.04}
\captionsetup{type=table}
\caption{\textbf{4-shot DINOv2-S/14 reference covariance spectrum shifts} ($K{=}4$, seed 0, 27 categories) and unmodeled normal tail at fixed rank $r=d_{99}(\mathrm{W840})$. PR denotes participation ratio. ``Up'' counts categories with an increase. The label n.s.\ denotes a nonsignificant correlation ($p>0.05$).}
\label{tab:app:spectral}
\begin{tabular*}{\textwidth}{@{\extracolsep{\fill}}lrrrrrrr@{}}\toprule
Dataset & $\operatorname{erank}$ (Up) & $\mathrm{PR}$ (Up) & $d_{90}$ (Up) & $d_{95}$ (Up) & $d_{99}$ (Up) & Tail@$d_{99}$ & $\rho(\Delta\operatorname{erank}, I_c)$\\\midrule
VisA (12) & $32.2{\to}37.7$ (12/12) & $14.6{\to}14.8$ (6/12) & $38.1{\to}53.8$ (12/12) & $70.5{\to}99.8$ (12/12) & $188.5{\to}231.9$ (12/12) & $1.72\%$ & $-0.741\;(p{=}.006)$\\
MVTec (15) & $30.1{\to}35.4$ (13/15) & $13.6{\to}13.9$ (8/15) & $35.0{\to}49.9$ (14/15) & $65.5{\to}91.3$ (14/15) & $178.6{\to}217.5$ (15/15) & $1.64\%$ & $+0.054\;\text{(n.s.)}$\\\bottomrule
\end{tabular*}
\end{minipage}

\par\vspace{14pt}
\noindent\begin{minipage}{\textwidth}
\centering\scriptsize\setlength{\tabcolsep}{4pt}\renewcommand{\arraystretch}{1.00}
\captionsetup{type=table}
\caption{\textbf{Fixed-rank and variance-threshold PCA query-residual intervention} on 4-shot VisA-12 (DINOv2-S/14, seed 0, unmasked, $112^2$ exact AP). Ratios compare mean anomaly-pixel and normal-pixel residuals.}
\label{tab:app:fixed_rank}
\begin{tabular*}{\textwidth}{@{\extracolsep{\fill}}lrrrrr@{}}\toprule
Scoring rule / rank $r$ & W840 & 4-Win. & $\Delta$ & Whole ratio & Crop ratio\\\midrule
Cosine 1-NN (nonpar.) & 41.05 & \textbf{43.00} & $+1.94$ & 4.75 & 3.48\\\midrule
PCA 90\% var.\ ($d_{90}$) & 36.61 & 40.09 & $+3.47$ & 1.87 & 1.78\\
PCA 95\% var.\ ($d_{95}$) & 41.84 & 41.97 & $+0.13$ & 2.07 & 1.90\\
PCA 99\% var.\ ($d_{99}$) & \textbf{43.89} & 40.75 & $-3.14$ & 2.35 & 2.01\\\midrule
Fixed $r{=}d_{99}(\mathrm{W840})$ & 43.89 & 41.02 & $-2.87$ & 2.35 & 1.98\\
Fixed $r{=}d_{99}(\mathrm{Crop})$ & 43.66 & 40.75 & $-2.91$ & 2.41 & 2.01\\\bottomrule
\end{tabular*}
\end{minipage}

\vspace{18pt}
\begin{multicols}{2}[\section{Unit Weights and Real-IAD Transfer}\label{app:extensions}]
Tables~\ref{tab:app:border}--\ref{tab:app:realiad} document the unit-weight ablation and zero-tuning transfer to six centered single-view Real-IAD categories (4,050 test images, seed 0). CIELAB border attenuation lowers mean MVTec AD Image AUROC from $97.26\%$ to $97.14\%$ across 1 and 4 shots. On Real-IAD, the crop (Eq.~\eqref{eq:foveated}) lifts Image AUROC from $87.17\% / 88.69\%$ (LoupeAD w/o crop) to \textbf{89.60\% / 91.83\%} at 1 and 4 shots.

\paragraph{Scope and reproducibility.}
VisA and MVTec AD results informed development. We kept the window geometry, spatial weights, and scoring rule fixed for the six-category Real-IAD transfer experiment (Table~\ref{tab:app:realiad}). All split manifests (\texttt{benchmarks/splits/*.json}), metric evaluators (\texttt{loupead/metrics.py}), evaluation scripts (\texttt{scripts/}), and inference tests are released at \href{https://github.com/kaigeliang/LoupeAD}{\texttt{github.com/kaigeliang/LoupeAD}}.
\end{multicols}
\vspace{10pt}
\noindent\begin{minipage}{\textwidth}
\centering\scriptsize\setlength{\tabcolsep}{4.0pt}\renewcommand{\arraystretch}{1.02}
\captionsetup{type=table}
\caption{\textbf{Cross-dataset ablation of CIELAB border-color weighting} on frozen 4-window DINOv3-B/16 (\%, 3-seed mean). $R_{\rm match}$ is image recall at 4.66\% VisA / 3.58\% MVTec normal FPR. The border prior raises mean AUROC on VisA and lowers it on MVTec AD.}
\label{tab:app:border}
\begin{tabular*}{\textwidth}{@{\extracolsep{\fill}}llrrrrrr@{}}\toprule
 & & \multicolumn{2}{c}{1-shot} & \multicolumn{2}{c}{4-shot} & \multicolumn{2}{c}{1- and 4-shot mean}\\
\cmidrule(lr){3-4}\cmidrule(lr){5-6}\cmidrule(l){7-8}
Dataset & Coarse early-grid weighting & I-AUROC & $R_{\rm match}$ & I-AUROC & $R_{\rm match}$ & I-AUROC & $R_{\rm match}$\\\midrule
VisA (12 object cls) & \textbf{Unit weights (LoupeAD w/o crop)} & 93.83 & 75.44 & 95.73 & 82.08 & 94.78 & 78.76\\
 & CIELAB border-connected weight & \textbf{94.23} & \textbf{76.86} & \textbf{96.21} & \textbf{83.75} & \textbf{95.22} & \textbf{80.31}\\
 & Half-frame shifted border control & 88.48 & 60.50 & 91.58 & 68.44 & 90.03 & 64.47\\\midrule
MVTec AD (10 obj + 5 tex) & \textbf{Unit weights (LoupeAD w/o crop)} & \textbf{96.36} & 87.59 & \textbf{98.16} & \textbf{93.30} & \textbf{97.26} & \textbf{90.45}\\
 & CIELAB border-connected weight & 96.27 & \textbf{87.69} & 98.01 & 92.35 & 97.14 & 90.02\\\bottomrule
\end{tabular*}
\end{minipage}

\par\vspace{14pt}
\noindent\begin{minipage}{\textwidth}
\centering\scriptsize\setlength{\tabcolsep}{5.2pt}\renewcommand{\arraystretch}{1.04}
\captionsetup{type=table}
\caption{\textbf{Per-category Real-IAD zero-tuning transfer} (\%, 1-shot / 4-shot Image AUROC, unit-weight DINOv3-B/16, seed 0). Fixed $4/7$ corner cropping can split centered silhouettes, as on \texttt{audiojack} and \texttt{bottle\_cap}. \textbf{LoupeAD} exceeds full-image $512^2$ retrieval on the six-category mean at both budgets.}
\label{tab:app:realiad}
\begin{tabularx}{\textwidth}{>{\raggedright\arraybackslash}Xrrrrrrr}\toprule
Method & \texttt{pcb} & \texttt{audiojack} & \texttt{button\_bat.} & \texttt{bottle\_cap} & \texttt{mounts} & \texttt{zipper} & 6-cat Mean\\\midrule
Full-Image $512^2$ (uncropped) & 87.69 / 90.83 & \textbf{84.67} / \textbf{80.88} & 82.14 / 87.32 & 95.00 / 94.45 & 86.79 / 94.22 & \textbf{97.80} / 97.84 & 89.02 / 90.92\\
LoupeAD w/o crop (4-Win.\ 1-NN) & 85.29 / 91.77 & 76.94 / 68.76 & 81.09 / 85.96 & 93.50 / 92.70 & 88.69 / 94.05 & 97.52 / \textbf{98.91} & 87.17 / 88.69\\
\rowcolor{oursrow}\textbf{LoupeAD ($104K$)} & \textbf{88.01} / \textbf{93.99} & 81.24 / 76.52 & \textbf{84.32} / \textbf{89.94} & \textbf{97.01} / \textbf{96.80} & \textbf{89.80} / \textbf{95.04} & 97.22 / 98.67 & \textbf{89.60} / \textbf{91.83}\\\bottomrule
\end{tabularx}
\end{minipage}

\vspace{18pt}
\begin{multicols}{2}[\section{Same-Encoder Controls, Sensitivity, and Crop Diagnostics}\label{app:tai_controls}]
The BF16 follow-up uses the frozen DINOv3-B/16 checkpoint and the same VisA and MVTec splits. Tables~\ref{tab:app:same_enc} and~\ref{tab:app:coverage_v3} compare scoring and resolution under that encoder. Tables~\ref{tab:app:res_cost}--\ref{tab:app:conformal} report timing, parameter selection, crop scores by defect location, and calibrated alarms.
\end{multicols}
\noindent\begin{minipage}{\textwidth}
\centering\scriptsize
\setlength{\tabcolsep}{1.7pt}\renewcommand{\arraystretch}{0.92}
\captionsetup{type=table}
\caption{\textbf{DINOv3-B/16 encoder and resolution controls.} Category macro means $\pm$ sample SD over seeds 0--2 (\%). All averages the four budgets within each seed. Whole-image retrieval uses blocks 10 and 12 and eight reference rotations with reflected VisA and black MVTec borders. All encodes use BF16 autocast and the indexed patch banks use FP16. Pixel histograms use 65,536 bins on a $448^2$ grid with upper bound 2.0001.}
\label{tab:app:same_enc}
\begin{tabularx}{\textwidth}{>{\raggedright\arraybackslash}Xrrrrrrrrrrr}\toprule
 &  & \multicolumn{5}{c}{VisA-12} & \multicolumn{5}{c}{MVTec AD-15}\\
\cmidrule(lr){3-7}\cmidrule(l){8-12}
Method & $K$ & I-AUC & I-AP & P-AUC & P-AP & PRO@.30 & I-AUC & I-AP & P-AUC & P-AP & PRO@.30\\
\midrule
Whole-512 + blur & 1 & $93.01{\pm}0.50$ & $93.45{\pm}0.61$ & $98.18{\pm}0.10$ & $47.45{\pm}0.57$ & $91.76{\pm}0.07$ & $96.88{\pm}0.75$ & $98.43{\pm}0.28$ & $97.80{\pm}0.05$ & $67.18{\pm}0.71$ & $94.74{\pm}0.21$\\
 & 2 & $93.94{\pm}0.18$ & $94.20{\pm}0.14$ & $98.50{\pm}0.07$ & $49.44{\pm}0.44$ & $92.78{\pm}0.15$ & $97.42{\pm}1.09$ & $98.74{\pm}0.43$ & $97.91{\pm}0.06$ & $67.66{\pm}1.45$ & $95.15{\pm}0.17$\\
 & 4 & $94.77{\pm}0.26$ & $95.06{\pm}0.28$ & $98.80{\pm}0.05$ & $51.27{\pm}0.56$ & $94.13{\pm}0.14$ & $98.33{\pm}0.13$ & $99.19{\pm}0.05$ & $98.11{\pm}0.04$ & $69.35{\pm}0.20$ & $95.61{\pm}0.10$\\
 & 8 & $95.40{\pm}0.17$ & $95.60{\pm}0.22$ & $98.96{\pm}0.03$ & $52.24{\pm}0.30$ & $94.70{\pm}0.28$ & $98.47{\pm}0.39$ & $99.26{\pm}0.25$ & $98.17{\pm}0.05$ & $69.75{\pm}0.27$ & $95.84{\pm}0.02$\\
 & All & $94.28{\pm}0.23$ & $94.58{\pm}0.19$ & $98.61{\pm}0.06$ & $50.10{\pm}0.35$ & $93.34{\pm}0.11$ & $97.78{\pm}0.40$ & $98.91{\pm}0.14$ & $98.00{\pm}0.03$ & $68.48{\pm}0.52$ & $95.33{\pm}0.05$\\
Whole-512 + RGB & 1 & $93.01{\pm}0.50$ & $93.45{\pm}0.61$ & $98.30{\pm}0.09$ & $51.00{\pm}0.63$ & $92.42{\pm}0.07$ & $96.88{\pm}0.75$ & $98.43{\pm}0.28$ & $97.84{\pm}0.05$ & $68.34{\pm}0.70$ & $94.91{\pm}0.20$\\
 & 2 & $93.94{\pm}0.18$ & $94.20{\pm}0.14$ & $98.61{\pm}0.07$ & $53.19{\pm}0.50$ & $93.40{\pm}0.15$ & $97.42{\pm}1.09$ & $98.74{\pm}0.43$ & $97.95{\pm}0.06$ & $68.85{\pm}1.49$ & $95.32{\pm}0.16$\\
 & 4 & $94.77{\pm}0.26$ & $95.06{\pm}0.28$ & $98.88{\pm}0.04$ & $55.37{\pm}0.63$ & $94.64{\pm}0.10$ & $98.33{\pm}0.13$ & $99.19{\pm}0.05$ & $98.14{\pm}0.04$ & $70.60{\pm}0.20$ & $95.77{\pm}0.09$\\
 & 8 & $95.40{\pm}0.17$ & $95.60{\pm}0.22$ & $99.03{\pm}0.03$ & $56.44{\pm}0.18$ & $95.17{\pm}0.22$ & $98.47{\pm}0.39$ & $99.26{\pm}0.25$ & $98.21{\pm}0.05$ & $71.01{\pm}0.28$ & $95.99{\pm}0.02$\\
 & All & $94.28{\pm}0.23$ & $94.58{\pm}0.19$ & $98.71{\pm}0.05$ & $54.00{\pm}0.40$ & $93.91{\pm}0.08$ & $97.78{\pm}0.40$ & $98.91{\pm}0.14$ & $98.04{\pm}0.03$ & $69.70{\pm}0.53$ & $95.50{\pm}0.04$\\
PCA-512 & 1 & $87.28{\pm}0.64$ & $86.83{\pm}0.58$ & $98.02{\pm}0.19$ & $42.52{\pm}1.38$ & $90.06{\pm}0.52$ & $93.62{\pm}0.32$ & $96.46{\pm}0.25$ & $96.80{\pm}0.18$ & $61.42{\pm}0.27$ & $89.62{\pm}0.27$\\
 & 2 & $87.83{\pm}0.28$ & $87.12{\pm}0.30$ & $98.34{\pm}0.10$ & $44.73{\pm}0.73$ & $90.92{\pm}0.20$ & $94.51{\pm}0.78$ & $96.83{\pm}0.31$ & $96.90{\pm}0.05$ & $61.62{\pm}1.02$ & $90.21{\pm}0.03$\\
 & 4 & $89.21{\pm}0.10$ & $88.33{\pm}0.04$ & $98.66{\pm}0.05$ & $45.98{\pm}0.60$ & $92.49{\pm}0.21$ & $95.56{\pm}0.23$ & $97.37{\pm}0.14$ & $97.17{\pm}0.09$ & $63.36{\pm}0.03$ & $90.98{\pm}0.14$\\
 & 8 & $89.72{\pm}0.13$ & $88.99{\pm}0.20$ & $98.73{\pm}0.02$ & $46.16{\pm}0.44$ & $93.04{\pm}0.10$ & $95.78{\pm}0.31$ & $97.51{\pm}0.21$ & $97.15{\pm}0.06$ & $63.23{\pm}0.27$ & $91.29{\pm}0.12$\\
 & All & $88.51{\pm}0.14$ & $87.82{\pm}0.15$ & $98.44{\pm}0.08$ & $44.85{\pm}0.37$ & $91.63{\pm}0.19$ & $94.87{\pm}0.15$ & $97.04{\pm}0.02$ & $97.01{\pm}0.04$ & $62.41{\pm}0.25$ & $90.52{\pm}0.12$\\
PatchCore-style 512 & 1 & $79.78{\pm}1.44$ & $83.12{\pm}0.88$ & $93.11{\pm}0.23$ & $32.34{\pm}1.28$ & $70.13{\pm}1.08$ & $91.40{\pm}0.34$ & $95.95{\pm}0.17$ & $95.76{\pm}0.06$ & $61.29{\pm}0.71$ & $86.45{\pm}0.26$\\
 & 2 & $83.05{\pm}1.26$ & $85.69{\pm}0.32$ & $94.60{\pm}0.20$ & $37.02{\pm}3.19$ & $75.84{\pm}0.80$ & $92.84{\pm}0.72$ & $96.81{\pm}0.38$ & $96.52{\pm}0.31$ & $63.10{\pm}1.04$ & $88.66{\pm}0.37$\\
 & 4 & $86.07{\pm}0.61$ & $87.86{\pm}0.37$ & $96.12{\pm}0.11$ & $42.55{\pm}0.33$ & $80.49{\pm}0.67$ & $94.87{\pm}0.40$ & $97.60{\pm}0.31$ & $97.32{\pm}0.12$ & $64.92{\pm}0.54$ & $90.32{\pm}0.23$\\
 & 8 & $87.62{\pm}0.81$ & $88.67{\pm}0.72$ & $96.87{\pm}0.26$ & $43.35{\pm}0.09$ & $83.12{\pm}0.41$ & $96.47{\pm}0.38$ & $98.38{\pm}0.21$ & $97.62{\pm}0.15$ & $66.05{\pm}0.31$ & $91.40{\pm}0.17$\\
 & All & $84.13{\pm}0.53$ & $86.34{\pm}0.10$ & $95.17{\pm}0.16$ & $38.81{\pm}0.54$ & $77.40{\pm}0.39$ & $93.90{\pm}0.27$ & $97.19{\pm}0.16$ & $96.81{\pm}0.13$ & $63.84{\pm}0.54$ & $89.21{\pm}0.10$\\
Whole-896 + blur & 1 & $92.94{\pm}0.56$ & $93.54{\pm}0.44$ & $98.28{\pm}0.08$ & $51.54{\pm}0.24$ & $92.95{\pm}0.15$ & $97.03{\pm}0.42$ & $98.49{\pm}0.17$ & $97.79{\pm}0.09$ & $69.01{\pm}0.50$ & $95.15{\pm}0.31$\\
 & 4 & $94.85{\pm}0.51$ & $94.84{\pm}0.30$ & $98.86{\pm}0.02$ & $55.41{\pm}0.95$ & $95.19{\pm}0.11$ & $98.48{\pm}0.17$ & $99.16{\pm}0.05$ & $98.10{\pm}0.06$ & $71.52{\pm}0.16$ & $95.90{\pm}0.07$\\
Whole-896 + RGB & 1 & $92.94{\pm}0.56$ & $93.54{\pm}0.44$ & $98.40{\pm}0.09$ & $55.26{\pm}0.48$ & $93.48{\pm}0.14$ & $97.03{\pm}0.42$ & $98.49{\pm}0.17$ & $97.84{\pm}0.09$ & $69.68{\pm}0.54$ & $95.25{\pm}0.30$\\
 & 4 & $94.85{\pm}0.51$ & $94.84{\pm}0.30$ & $98.96{\pm}0.02$ & $59.77{\pm}1.01$ & $95.58{\pm}0.07$ & $98.48{\pm}0.17$ & $99.16{\pm}0.05$ & $98.15{\pm}0.06$ & $72.32{\pm}0.13$ & $95.97{\pm}0.07$\\
Whole-1024 + blur & 4 & $94.65{\pm}0.43$ & $94.55{\pm}0.27$ & $98.80{\pm}0.06$ & $55.86{\pm}0.82$ & $94.86{\pm}0.23$ & $98.46{\pm}0.16$ & $99.26{\pm}0.07$ & $98.01{\pm}0.06$ & $71.22{\pm}0.07$ & $95.64{\pm}0.04$\\
Whole-1024 + RGB & 4 & $94.65{\pm}0.43$ & $94.55{\pm}0.27$ & $98.91{\pm}0.06$ & $60.02{\pm}0.88$ & $95.27{\pm}0.21$ & $98.46{\pm}0.16$ & $99.26{\pm}0.07$ & $98.05{\pm}0.06$ & $71.84{\pm}0.05$ & $95.71{\pm}0.04$\\
PCA-672 & 4 & $89.46{\pm}0.04$ & $89.08{\pm}0.31$ & $98.72{\pm}0.03$ & $48.92{\pm}0.65$ & $93.21{\pm}0.04$ & $95.58{\pm}0.14$ & $97.47{\pm}0.10$ & $97.24{\pm}0.03$ & $64.04{\pm}0.22$ & $91.30{\pm}0.08$\\
LoupeAD w/o crop & 4 & $95.69{\pm}0.19$ & $95.79{\pm}0.35$ & $99.06{\pm}0.02$ & $62.55{\pm}0.30$ & $96.22{\pm}0.01$ & $98.15{\pm}0.40$ & $98.86{\pm}0.26$ & $98.15{\pm}0.04$ & $72.40{\pm}0.11$ & $96.13{\pm}0.04$\\
\bottomrule\end{tabularx}

{\raggedright\scriptsize PCA fits each block separately at 99\% variance and divides squared residual by centered token energy. PatchCore-style scoring uses $3\times3$ average neighborhoods, unrotated references, a 10\% farthest-first coreset via a 128-D projection (seed 20261210), and nine support neighbors.\par}
\end{minipage}\par

\vspace{9pt}
\noindent\begin{minipage}{\textwidth}
\centering\scriptsize
\setlength{\tabcolsep}{2.5pt}\renewcommand{\arraystretch}{0.92}
\captionsetup{type=table}
\caption{\textbf{DINOv3 defect-component coverage near 1\% pixel FPR.} At four shots, we pool component overlap over regions and seeds using a separate strict histogram cutoff for each category and seed. Columns group components by size on the $448^2$ grid. The upper bin boundaries differ from Table~\ref{tab:app:coverage}.}
\label{tab:app:coverage_v3}
\begin{tabularx}{\textwidth}{>{\raggedright\arraybackslash}Xrrrrr}\toprule
Method & Pixel FPR (\%) & $\le200$ & 201--1,003 & 1,004--5,317 & $>5{,}317$\\
\midrule
\multicolumn{6}{l}{\textit{VisA-12 (3,480 / 697 / 195 / 61 components per seed)}}\\
LoupeAD w/o crop & 0.999 & \textbf{75.91} & \textbf{88.16} & 84.91 & \textbf{78.79}\\
Whole-512 + blur & 0.999 & 65.76 & 85.32 & 85.57 & 73.25\\
Whole-512 + RGB & 0.999 & 68.85 & 85.88 & 85.91 & 74.48\\
PCA-512 & 0.998 & 58.77 & 74.32 & \textbf{85.98} & 72.92\\
PatchCore-style 512 & 1.000 & 32.95 & 55.75 & 83.47 & 74.74\\
Whole-896 + blur & 0.999 & 70.58 & 87.39 & 84.83 & 75.88\\
Whole-896 + RGB & 0.999 & 73.07 & 86.91 & 85.32 & 77.47\\
Whole-1024 + blur & 0.999 & 69.82 & 87.12 & 84.97 & 76.24\\
Whole-1024 + RGB & 0.999 & 71.95 & 86.63 & 85.46 & 77.74\\
\multicolumn{6}{l}{\textit{MVTec AD-15 (261 / 549 / 672 / 403 components per seed)}}\\
LoupeAD w/o crop & 1.000 & \textbf{74.61} & \textbf{88.86} & \textbf{85.13} & 69.32\\
Whole-512 + blur & 1.000 & 60.37 & 83.71 & 81.79 & 69.33\\
Whole-512 + RGB & 1.000 & 65.54 & 84.13 & 82.48 & 70.28\\
PCA-512 & 0.999 & 51.30 & 68.42 & 68.52 & 64.32\\
PatchCore-style 512 & 1.000 & 33.61 & 47.24 & 65.63 & 68.11\\
Whole-896 + blur & 0.999 & 68.44 & 85.75 & 83.30 & 71.40\\
Whole-896 + RGB & 0.999 & 70.07 & 84.31 & 83.11 & \textbf{72.11}\\
Whole-1024 + blur & 0.999 & 67.81 & 84.33 & 81.41 & 70.87\\
Whole-1024 + RGB & 0.999 & 69.76 & 82.30 & 80.93 & 71.46\\
\bottomrule\end{tabularx}

\end{minipage}\par

\vspace{9pt}

\noindent\begin{minipage}{\textwidth}
\centering\scriptsize
\setlength{\tabcolsep}{1.6pt}\renewcommand{\arraystretch}{0.95}
\captionsetup{type=table}
\caption{\textbf{Single-card RTX A6000 inference at four shots.} Each method uses the same 120 VisA Core-6 queries from seed 0, warmed batch-one inference, and batches of up to four coarse windows per query. Setup is per category. Peak query allocation is for score and map inference, and bank sizes count indexed FP16 patches.}
\label{tab:app:res_cost}
\begin{tabularx}{\textwidth}{>{\raggedright\arraybackslash}Xrrrrrrrrrrrr}\toprule
 &  &  & \multicolumn{3}{c}{Alarm (ms)} & \multicolumn{3}{c}{Score + map (ms)} & \multicolumn{2}{c}{Peak (MiB)} &  & \\
\cmidrule(lr){4-6}\cmidrule(lr){7-9}\cmidrule(lr){10-11}
Method & Setup (s) & Bank (MiB) & Mean & P50 & P95 & Mean & P50 & P95 & Build & Query & Patches $\times$ views & GFLOPs\\
\midrule
Whole-512 + RGB & 0.48 & 96 & 40.3 & 41.2 & 44.4 & 81.7 & 81.7 & 86.0 & 618 & 503 & $1,024\times1$ & 215.0\\
Whole-896 + RGB & 1.50 & 294 & 119.1 & 121.2 & 123.4 & 159.9 & 160.6 & 163.7 & 1,202 & 850 & $3,136\times1$ & 901.0\\
Whole-1024 + RGB & 1.97 & 384 & 166.4 & 169.7 & 172.2 & 207.9 & 208.7 & 212.8 & 1,466 & 1,005 & $4,096\times1$ & 1,321.5\\
LoupeAD w/o crop & 2.74 & 384 & 159.0 & 161.8 & 167.7 & 200.2 & 203.8 & 208.2 & 1,370 & 981 & $1,024\times4$ & 860.1\\
Nine windows ($3\times3$) & 4.20 & 864 & 465.7 & 469.9 & 484.2 & 503.4 & 508.1 & 520.6 & 2,279 & 1,843 & $1,024\times9$ & 1,935.3\\
LoupeAD & 8.24 & 816 & 189.1 & 191.5 & 197.8 & 232.7 & 235.3 & 241.4 & 1,982 & 1,413 & $1,024\times5$ & 1,075.2\\
LoupeAD, 9 fine views/ref. & 3.58 & 438 & 196.6 & 193.7 & 229.0 & 244.5 & 239.0 & 293.6 & 1,370 & 1,035 & $1,024\times5$ & 1,075.2\\
\bottomrule\end{tabularx}
\par\vspace{5pt}
\begin{tabularx}{\textwidth}{>{\raggedright\arraybackslash}Xrrrrrr}\toprule
Method & Decode/crop & Coarse encode & Coarse search/stitch & Crop stage & RGB map & Stage sum\\
\midrule
Whole-512 + RGB & 12.9 & 25.3 & 6.2 & 0.0 & 38.9 & 83.3\\
Whole-896 + RGB & 15.9 & 68.7 & 34.7 & 0.0 & 39.8 & 159.1\\
Whole-1024 + RGB & 17.2 & 92.5 & 59.7 & 0.0 & 40.0 & 209.4\\
LoupeAD w/o crop & 20.3 & 81.6 & 59.1 & 0.0 & 38.6 & 199.7\\
Nine windows ($3\times3$) & 37.5 & 148.7 & 283.1 & 0.0 & 38.6 & 507.9\\
LoupeAD & 20.1 & 75.4 & 59.8 & 35.4 & 37.8 & 228.5\\
LoupeAD, 9 fine views/ref. & 26.0 & 78.1 & 60.4 & 36.7 & 45.8 & 247.0\\
\bottomrule\end{tabularx}

{\raggedright\scriptsize The card was shared. Before/after samples give 100\% utilization, 38187 MiB free, and 202.51--297.79 W. Encoder counts include five prefix tokens and two FLOPs per multiply-accumulate. They exclude normalization, softmax, RoPE, retrieval, and rendering. Table~\ref{tab:app:eff} uses an earlier timing session. Separate synchronized stage means are in ms. The CPU fine-view descriptors occupy 864 and 108 KiB for the two crop banks. The previous five-method resolution run used the same queries in a separate session.\par}
\end{minipage}\par

\vspace{9pt}
\noindent\begin{minipage}{\textwidth}
\centering\scriptsize
\setlength{\tabcolsep}{2.5pt}\renewcommand{\arraystretch}{0.91}
\captionsetup{type=table}
\caption{\textbf{One-factor sensitivity at four shots} (mean $\pm$ seed SD, \%). The default filter uses $r=8$ and $\epsilon=0.04^2$. Tail pooling changes only the image score.}
\label{tab:app:sens}
\begin{tabularx}{\textwidth}{l>{\raggedright\arraybackslash}Xrrrr}\toprule
 &  & \multicolumn{2}{c}{VisA-12} & \multicolumn{2}{c}{MVTec AD-15}\\
\cmidrule(lr){3-4}\cmidrule(l){5-6}
Factor & Setting & I-AUC & P-AP & I-AUC & P-AP\\
\midrule
Default & $2\times2$, $4/7$, $512^2$, L10+L12, top 1\% & $95.69\pm0.19$ & $62.55\pm0.30$ & $98.15\pm0.40$ & $72.40\pm0.11$\\
Encoder blocks & L8 & $94.99\pm0.20$ & $53.98\pm0.88$ & $97.54\pm0.34$ & $65.25\pm0.36$\\
 & L9 & $95.48\pm0.10$ & $57.65\pm0.75$ & $98.04\pm0.47$ & $68.29\pm0.18$\\
 & L10 & $95.69\pm0.19$ & $59.71\pm0.44$ & $98.15\pm0.40$ & $69.36\pm0.20$\\
 & L11 & $95.54\pm0.26$ & $60.72\pm0.27$ & $98.06\pm0.39$ & $67.51\pm0.22$\\
 & L12 & $90.25\pm0.56$ & $53.70\pm0.35$ & $96.58\pm0.36$ & $66.77\pm0.23$\\
 & L8+L10 & $94.99\pm0.20$ & $58.94\pm0.58$ & $97.54\pm0.34$ & $68.63\pm0.27$\\
 & L9+L11 & $95.48\pm0.10$ & $60.73\pm0.47$ & $98.04\pm0.47$ & $69.01\pm0.19$\\
 & L9+L12 & $95.48\pm0.10$ & $62.62\pm0.44$ & $98.04\pm0.47$ & $72.66\pm0.13$\\
 & L11+L12 & $95.54\pm0.26$ & $62.04\pm0.12$ & $98.06\pm0.39$ & $70.05\pm0.16$\\
 & L8+L10+L12 & $94.99\pm0.20$ & $62.50\pm0.46$ & $97.54\pm0.34$ & $72.11\pm0.17$\\
Tail pooling & 0.5\% & $96.26\pm0.29$ & $62.55\pm0.30$ & $98.00\pm0.45$ & $72.40\pm0.11$\\
 & 2\% & $94.64\pm0.09$ & $62.55\pm0.30$ & $97.98\pm0.43$ & $72.40\pm0.11$\\
 & 5\% & $92.62\pm0.40$ & $62.55\pm0.30$ & $96.82\pm0.57$ & $72.40\pm0.11$\\
Filter radius & 4 & $95.69\pm0.19$ & $59.23\pm0.44$ & $98.15\pm0.40$ & $71.56\pm0.12$\\
 & 12 & $95.69\pm0.19$ & $62.81\pm0.24$ & $98.15\pm0.40$ & $71.75\pm0.10$\\
 & 16 & $95.69\pm0.19$ & $61.83\pm0.19$ & $98.15\pm0.40$ & $70.51\pm0.09$\\
Filter $\epsilon$ & $0.01^2$ & $95.69\pm0.19$ & $62.37\pm0.35$ & $98.15\pm0.40$ & $72.40\pm0.12$\\
 & $0.02^2$ & $95.69\pm0.19$ & $62.62\pm0.33$ & $98.15\pm0.40$ & $72.42\pm0.11$\\
 & $0.08^2$ & $95.69\pm0.19$ & $61.87\pm0.29$ & $98.15\pm0.40$ & $72.31\pm0.10$\\
Window ratio & $1/2$ & $94.04\pm0.23$ & $59.13\pm0.09$ & $97.21\pm0.48$ & $70.02\pm0.61$\\
 & $2/3$ & $96.05\pm0.48$ & $62.34\pm0.34$ & $98.29\pm0.31$ & $73.20\pm0.18$\\
 & $3/4$ & $96.01\pm0.27$ & $59.95\pm0.55$ & $98.43\pm0.32$ & $72.76\pm0.08$\\
Layout & $3\times3$ windows & $96.53\pm0.34$ & $63.03\pm0.56$ & $98.26\pm0.41$ & $73.30\pm0.08$\\
Window input & $448^2$ input & $95.48\pm0.16$ & $61.28\pm0.37$ & $98.27\pm0.41$ & $72.07\pm0.26$\\
 & $640^2$ input & $95.50\pm0.05$ & $63.35\pm0.39$ & $98.19\pm0.41$ & $72.08\pm0.14$\\
\bottomrule\end{tabularx}

\end{minipage}\par

\vspace{9pt}
\noindent\begin{minipage}{\textwidth}
\centering\scriptsize
\setlength{\tabcolsep}{1.7pt}\renewcommand{\arraystretch}{0.95}
\captionsetup{type=table}
\caption{\textbf{Frozen choices on a 26-setting grid.} Selection maximizes the equal-weight category/seed macro image AUROC and pixel AP objective. CutPaste uses 12 normal training images per class disjoint from references, calibration, and tests. Each pair gives image AUROC and pixel AP (\%). Deltas are in points. Under the Whole-$896^2$ encoder budget (901 GFLOPs), VisA labels select 0.5\% pooling (MVTec 98.00/72.40) and MVTec labels select a $2/3$ ratio (VisA 96.05/62.34); see Sec.~\ref{sec:ablation}.}
\label{tab:app:selection}
\begin{tabularx}{\textwidth}{>{\raggedright\arraybackslash}Xlrrrrlrrrr}\toprule
Source and target & Selected & \multicolumn{2}{c}{Target} & \multicolumn{2}{c}{$\Delta$ vs. default} & Target-test best & \multicolumn{2}{c}{Best metrics} & \multicolumn{2}{c}{$\Delta$ vs. best}\\
\midrule
VisA labels $\to$ MVTec AD-15 & $3\times3$ windows & 98.26 & 73.30 & +0.11 & +0.90 & $3\times3$ windows & 98.26 & 73.30 & +0.00 & +0.00\\
VisA CutPaste $\to$ VisA-12 & $448^2$ input & 95.48 & 61.28 & -0.21 & -1.27 & $3\times3$ windows & 96.53 & 63.03 & -1.05 & -1.74\\
MVTec labels $\to$ VisA-12 & $3\times3$ windows & 96.53 & 63.03 & +0.83 & +0.47 & $3\times3$ windows & 96.53 & 63.03 & +0.00 & +0.00\\
MVTec CutPaste $\to$ MVTec AD-15 & $3\times3$ windows & 98.26 & 73.30 & +0.11 & +0.90 & $3\times3$ windows & 98.26 & 73.30 & +0.00 & +0.00\\
\bottomrule\end{tabularx}

\end{minipage}\par

\vspace{9pt}

\noindent\begin{minipage}{\textwidth}
\centering\scriptsize
\setlength{\tabcolsep}{2.5pt}\renewcommand{\arraystretch}{0.91}
\captionsetup{type=table}
\caption{\textbf{Crop score ablations} (four shots, mean $\pm$ seed SD, \%). This matched BF16 sweep uses FP16 banks. Standard nested fusion combines coarse L10/L12 with one L10 fine bank. The two-layer variant also indexes fine L12 tokens. Fine-bank pruning retains the same coarse bank and query crop. Random metrics average five anchor draws within seed.}
\label{tab:app:foveation}
\begin{tabularx}{\textwidth}{>{\raggedright\arraybackslash}Xrrrrr}\toprule
 &  & \multicolumn{2}{c}{VisA-12} & \multicolumn{2}{c}{MVTec AD-15}\\
\cmidrule(lr){3-4}\cmidrule(l){5-6}
Variant & Bank (MiB) & I-AUC & I-AP & I-AUC & I-AP\\
\midrule
w/o crop & 384 & $95.69\pm0.19$ & $95.79\pm0.35$ & $98.15\pm0.40$ & $98.86\pm0.26$\\
Peak, 40\% (LoupeAD) & 816 & $96.35\pm0.26$ & $96.06\pm0.29$ & $98.40\pm0.41$ & $99.01\pm0.24$\\
Peak, 30\% & 816 & $95.90\pm0.33$ & $95.59\pm0.35$ & $98.30\pm0.40$ & $99.03\pm0.27$\\
Peak, 50\% & 816 & $96.43\pm0.28$ & $96.15\pm0.32$ & $98.34\pm0.39$ & $99.00\pm0.26$\\
Fixed center, 40\% & 816 & $96.40\pm0.28$ & $96.61\pm0.36$ & $98.52\pm0.41$ & $99.28\pm0.21$\\
Random anchor, run 1 & 816 & $95.65\pm0.14$ & $95.81\pm0.26$ & $97.93\pm0.38$ & $98.86\pm0.21$\\
Random anchor, run 2 & 816 & $95.38\pm0.35$ & $95.51\pm0.48$ & $97.65\pm0.30$ & $98.78\pm0.23$\\
Random anchor, run 3 & 816 & $95.42\pm0.23$ & $95.70\pm0.25$ & $97.79\pm0.51$ & $98.74\pm0.26$\\
Random anchor, run 4 & 816 & $95.51\pm0.24$ & $95.76\pm0.29$ & $97.78\pm0.40$ & $98.72\pm0.25$\\
Random anchor, run 5 & 816 & $95.14\pm0.25$ & $95.45\pm0.34$ & $97.86\pm0.37$ & $98.91\pm0.26$\\
Random, five-run mean & 816 & $95.42\pm0.24$ & $95.65\pm0.32$ & $97.80\pm0.39$ & $98.81\pm0.24$\\
Two query crops & 816 & $96.34\pm0.28$ & $96.05\pm0.30$ & $98.38\pm0.38$ & $99.00\pm0.24$\\
Fixed fusion weight 0.25 & 816 & $96.28\pm0.18$ & $96.11\pm0.28$ & $98.13\pm0.48$ & $98.80\pm0.29$\\
Fine score alone & 816 & $93.55\pm0.05$ & $93.20\pm0.30$ & $96.37\pm0.71$ & $97.78\pm0.52$\\
Two-layer fine bank & 1248 & $96.08\pm0.25$ & $95.78\pm0.34$ & $98.43\pm0.39$ & $99.08\pm0.24$\\
Gate $T_{125}/T_{1}$ & 816 & $96.38\pm0.23$ & $96.10\pm0.27$ & $98.40\pm0.38$ & $99.00\pm0.23$\\
Gate $T_{125}/T_{9}$ & 816 & $96.28\pm0.25$ & $95.98\pm0.31$ & $98.42\pm0.40$ & $99.04\pm0.24$\\
Gate $T_{64}/T_{4}$ & 816 & $96.35\pm0.25$ & $96.08\pm0.30$ & $98.44\pm0.40$ & $99.07\pm0.24$\\
Gate $T_{250}/T_{4}$ & 816 & $96.35\pm0.23$ & $96.05\pm0.27$ & $98.36\pm0.43$ & $98.97\pm0.26$\\
Match top 1 views per reference & 816 & $96.25\pm0.27$ & $95.98\pm0.30$ & $98.39\pm0.37$ & $98.99\pm0.21$\\
Match top 2 views per reference & 816 & $96.28\pm0.28$ & $96.01\pm0.30$ & $98.41\pm0.40$ & $98.99\pm0.24$\\
Match top 8 views per reference & 816 & $96.41\pm0.26$ & $96.12\pm0.29$ & $98.44\pm0.38$ & $99.05\pm0.24$\\
Index 36 fine views per reference & 600 & $96.37\pm0.27$ & $96.09\pm0.30$ & $98.39\pm0.41$ & $99.01\pm0.24$\\
Index 18 fine views per reference & 492 & $96.39\pm0.28$ & $96.11\pm0.31$ & $98.39\pm0.39$ & $99.01\pm0.24$\\
Index 9 fine views per reference & 438 & $96.52\pm0.30$ & $96.22\pm0.34$ & $98.44\pm0.39$ & $99.00\pm0.23$\\
\bottomrule\end{tabularx}

\end{minipage}\par

\vspace{9pt}
\noindent\begin{minipage}{\textwidth}
\centering\scriptsize
\setlength{\tabcolsep}{1.7pt}\renewcommand{\arraystretch}{0.95}
\captionsetup{type=table}
\caption{\textbf{Peak and center crop scores by defect location.} We stratify four-shot anomalies by mask overlap with the fixed center 40\% crop. Each category uses all its normals and the anomalies in that stratum. Image AUROC gives the category macro mean $\pm$ seed SD (\%). $\Delta$ is the paired Peak minus Center difference in points. W/T/L counts category wins, ties, and losses. Recall uses each variant\textquotesingle s own 20-normal $q_{95}$.}
\label{tab:app:fov_spatial}
\begin{tabularx}{\textwidth}{>{\raggedright\arraybackslash}Xrrrrrrrrrr}\toprule
Mask overlap & Images / cats. & w/o crop & Peak & Center & Random & 9 fine views & Two crops & $\Delta$ & W/T/L & Recall P / C\\
\midrule
\multicolumn{11}{l}{\textit{VisA-12}}\\
Outside (0\%) & 319 / 12 & $93.59\pm0.69$ & $95.00\pm0.75$ & $93.42\pm0.86$ & $93.66\pm0.81$ & $95.26\pm0.89$ & $94.84\pm0.85$ & +1.58 & 10/0/2 & 76.03 / 66.25\\
Partial & 477 / 12 & $96.63\pm0.35$ & $96.94\pm0.44$ & $97.27\pm0.32$ & $96.65\pm0.41$ & $97.09\pm0.43$ & $97.00\pm0.39$ & -0.33 & 3/1/8 & 84.53 / 82.87\\
Inside (100\%) & 404 / 12 & $95.03\pm0.26$ & $95.72\pm0.23$ & $97.16\pm0.37$ & $94.89\pm0.22$ & $95.82\pm0.27$ & $95.61\pm0.23$ & -1.44 & 1/0/11 & 77.78 / 83.47\\
All & 1,200 / 12 & $95.69\pm0.19$ & $96.35\pm0.26$ & $96.40\pm0.28$ & $95.42\pm0.24$ & $96.52\pm0.30$ & $96.34\pm0.28$ & -0.05 & 4/0/8 & 80.94 / 78.72\\
\multicolumn{11}{l}{\textit{MVTec AD-15}}\\
Outside (0\%) & 327 / 14 & $98.11\pm0.49$ & $98.18\pm0.55$ & $97.75\pm0.77$ & $97.31\pm0.59$ & $98.21\pm0.48$ & $98.16\pm0.52$ & +0.43 & 6/5/3 & 94.53 / 91.00\\
Partial & 788 / 15 & $98.30\pm0.48$ & $98.57\pm0.41$ & $98.80\pm0.38$ & $98.19\pm0.39$ & $98.60\pm0.41$ & $98.54\pm0.39$ & -0.23 & 2/4/9 & 94.72 / 95.50\\
Inside (100\%) & 143 / 13 & $98.74\pm0.23$ & $98.97\pm0.21$ & $99.51\pm0.14$ & $97.99\pm0.18$ & $99.04\pm0.29$ & $99.02\pm0.22$ & -0.54 & 0/6/7 & 95.81 / 97.80\\
All & 1,258 / 15 & $98.15\pm0.40$ & $98.40\pm0.41$ & $98.52\pm0.41$ & $97.80\pm0.39$ & $98.44\pm0.39$ & $98.38\pm0.38$ & -0.12 & 3/3/9 & 94.69 / 94.30\\
\bottomrule\end{tabularx}

\end{minipage}\par

\vspace{9pt}
\noindent\begin{minipage}{\textwidth}
\centering\scriptsize
\setlength{\tabcolsep}{2.5pt}\renewcommand{\arraystretch}{0.95}
\captionsetup{type=table}
\caption{\textbf{Split-conformal alarms at four shots.} The table gives observed category/seed macro normal FPR and defect recall (\%) at levels $0.05$ and $0.10$. The category/seed binomial intervals are in the experiment summary.}
\label{tab:app:conformal}
\begin{tabularx}{\textwidth}{>{\raggedright\arraybackslash}Xrrrrrrrr}\toprule
 & \multicolumn{4}{c}{VisA-12} & \multicolumn{4}{c}{MVTec AD-15}\\
\cmidrule(lr){2-5}\cmidrule(l){6-9}
Method & FPR$_{.05}$ & Recall$_{.05}$ & FPR$_{.10}$ & Recall$_{.10}$ & FPR$_{.05}$ & Recall$_{.05}$ & FPR$_{.10}$ & Recall$_{.10}$\\
\midrule
LoupeAD w/o crop & 6.19 & 69.83 & 9.46 & 77.61 & 10.58 & 92.32 & 14.68 & 94.45\\
Whole-512 + blur & 6.43 & 67.25 & 9.27 & 76.81 & 9.51 & 93.96 & 15.23 & 94.94\\
Whole-896 + blur & 5.91 & 70.25 & 9.35 & 77.72 & 10.04 & 92.65 & 16.34 & 95.29\\
Whole-1024 + blur & 5.68 & 66.94 & 8.42 & 75.78 & 12.03 & 92.63 & 15.06 & 94.24\\
PCA-512 & 8.67 & 54.89 & 12.72 & 68.56 & 10.57 & 87.50 & 18.01 & 91.48\\
PatchCore-style 512 & 6.71 & 55.92 & 11.93 & 63.75 & 12.20 & 81.40 & 19.88 & 85.50\\
\bottomrule\end{tabularx}

{\raggedright\scriptsize For strict $s>\tau$, ranks 20 and 19 of 20 normals bound marginal FPR at 4.76\% and 9.52\% under exchangeability. With continuous iid scores the conditional FPR across calibration draws is $\operatorname{Beta}(21-r,r)$, with central 95\% ranges 0.13--16.84\% and 1.23--24.87\%. The observed rates condition on the fixed calibration sets.\par}
\end{minipage}\par

\vspace{18pt}
\begin{multicols}{2}[\section{Error Taxonomy and Prediction Atlases}\label{app:error_atlas}]
Table~\ref{tab:app:error_taxonomy} groups 40 distinct false positives and false negatives into seven categories. The cases include 20 baseline errors (\texttt{N01--N20}) and 20 errors from 4-shot LoupeAD (\texttt{L01--L20}, seed~0, Table~\ref{tab:app:error_cases}). Figure~\ref{fig:qualitative} traces five individual cases. Table~\ref{tab:app:q95} reports the 3-seed, multi-shot $q_{95}$ false-positive and recall rates across benchmarks.
\end{multicols}
\vspace{10pt}
\noindent\begin{minipage}{\textwidth}
\centering\footnotesize\setlength{\tabcolsep}{4pt}\renewcommand{\arraystretch}{1.02}
\captionsetup{type=table}
\caption{\textbf{Error taxonomy on VisA.} The 40 cases include 20 baseline errors (\texttt{N01--N20}) and 20 errors from 4-shot LoupeAD (\texttt{L01--L20}). FP and FN denote false positives and false negatives.}
\label{tab:app:error_taxonomy}
\begin{tabular*}{\textwidth}{@{\extracolsep{\fill}}lllrlr@{}}\toprule
Visual mechanism & Error & Baseline IDs & Count & LoupeAD IDs & Count\\\midrule
Benign contour, pose or alignment residual & FP & N03, N13, N17, N19 & 4 & L01, L02, L03, L04 & 4\\
Benign texture, glare or background & FP & N01, N09, N15 & 3 & L05, L06, L07 & 3\\
Response on an intact component & FP & N05, N07, N11 & 3 & L08, L09, L10 & 3\\
Tiny surface or component defect & FN & N02, N10, N16 & 3 & L11, L12, L13 & 3\\
Thin rim defect or fine foreign material & FN & N04, N18 & 2 & L14, L15 & 2\\
Deformed or missing component & FN & N06, N12, N14 & 3 & L16, L17 & 2\\
Partial or diffuse localization below image cutoff & FN & N08, N20 & 2 & L18, L19, L20 & 3\\
\midrule
Total & & & 20 & & 20\\\bottomrule
\end{tabular*}

\end{minipage}

\par\vspace{16pt}
\noindent\begin{minipage}{\textwidth}
\centering\footnotesize\setlength{\tabcolsep}{4pt}\renewcommand{\arraystretch}{1.12}
\captionsetup{type=table}
\caption{\textbf{Twenty LoupeAD errors on VisA} (4-shot, seed~0, 20-normal $q_{95}$ calibration). The pixel masks of five image-level misses (\texttt{L11, L13, L18--L20}) cover at least 65\% of the defect. Scores for \texttt{L18} and \texttt{L19} reach $0.9971\times$ and $0.9991\times$ the image cutoff.}
\label{tab:app:error_cases}
\begin{tabular*}{\textwidth}{@{\extracolsep{\fill}}llrrl@{}}\toprule
ID & VisA category / image & $s(I)/\tau_{95}$ & GT overlap$^\ast$ & Visual observation\\\midrule
L01 (FP) & \texttt{candle/0892.JPG} & 1.0556 & --- & Hotspot on the upper rim\\
L02 (FP) & \texttt{chewinggum/467.JPG} & 1.1411 & --- & Intact lower-left corner\\
L03 (FP) & \texttt{fryum/337.JPG} & 1.0416 & --- & Hotspot on the intact wheel edge\\
L04 (FP) & \texttt{pipe\_fryum/143.JPG} & 1.0289 & --- & Bright response at an intact tube end\\
L05 (FP) & \texttt{candle/0107.JPG} & 1.2708 & --- & Background hotspot next to a candle\\
L06 (FP) & \texttt{chewinggum/342.JPG} & 1.0447 & --- & Response in the textured substrate\\
L07 (FP) & \texttt{pcb1/0306.JPG} & 1.8055 & --- & Bright spot beside the board\\
L08 (FP) & \texttt{capsules/187.JPG} & 1.0101 & --- & Response on normal capsule surfaces\\
L09 (FP) & \texttt{pcb1/0619.JPG} & 1.0544 & --- & Response around the intact transducer\\
L10 (FP) & \texttt{pcb3/0804.JPG} & 1.0987 & --- & Strong response at the intact end components\\
\midrule
L11 (FN) & \texttt{candle/048.JPG} & 0.9363 & 100\% & Eight-pixel surface mark\\
L12 (FN) & \texttt{cashew/055.JPG} & 0.8238 & 53\% & Seventeen labeled pixels on the evaluation grid\\
L13 (FN) & \texttt{fryum/096.JPG} & 0.9735 & 100\% & Twenty-four labeled pixels on the evaluation grid\\
L14 (FN) & \texttt{chewinggum/031.JPG} & 0.8817 & 6\% & Corner defect with weak mask overlap\\
L15 (FN) & \texttt{macaroni2/077.JPG} & 0.9992 & 9\% & Thin rim mark with weak mask overlap\\
L16 (FN) & \texttt{pcb1/057.JPG} & 0.9494 & 0\% & Response centered on the board, away from the pins\\
L17 (FN) & \texttt{pcb3/043.JPG} & 0.9340 & 15\% & Response covers a fraction of the marked components\\
L18 (FN) & \texttt{candle/010.JPG} & 0.9971 & 95\% & Pixel mask covers the rim defect, with score below cutoff\\
L19 (FN) & \texttt{pcb2/077.JPG} & 0.9991 & 65\% & Localized component response below the image cutoff\\
L20 (FN) & \texttt{pcb4/045.JPG} & 0.9656 & 69\% & Partial component mask below the image cutoff\\
\bottomrule\end{tabular*}
\par\vspace{3pt}{\raggedright\scriptsize $^\ast$Fraction of GT defect pixels above the separate pixel cutoff at $448^2$.\par}

\end{minipage}
\par
\begin{figure}[p]
\centering
\includegraphics[width=.468\textwidth]{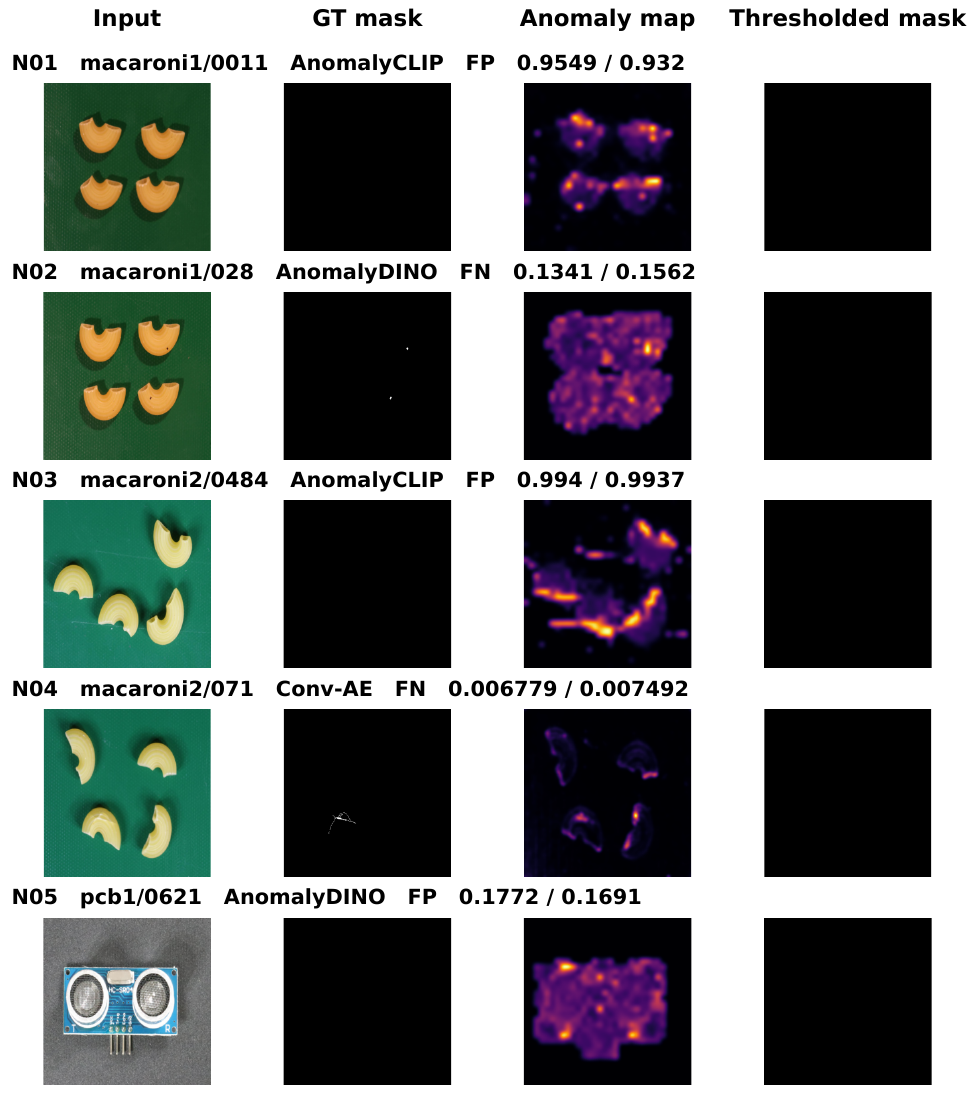}\hfill
\includegraphics[width=.468\textwidth]{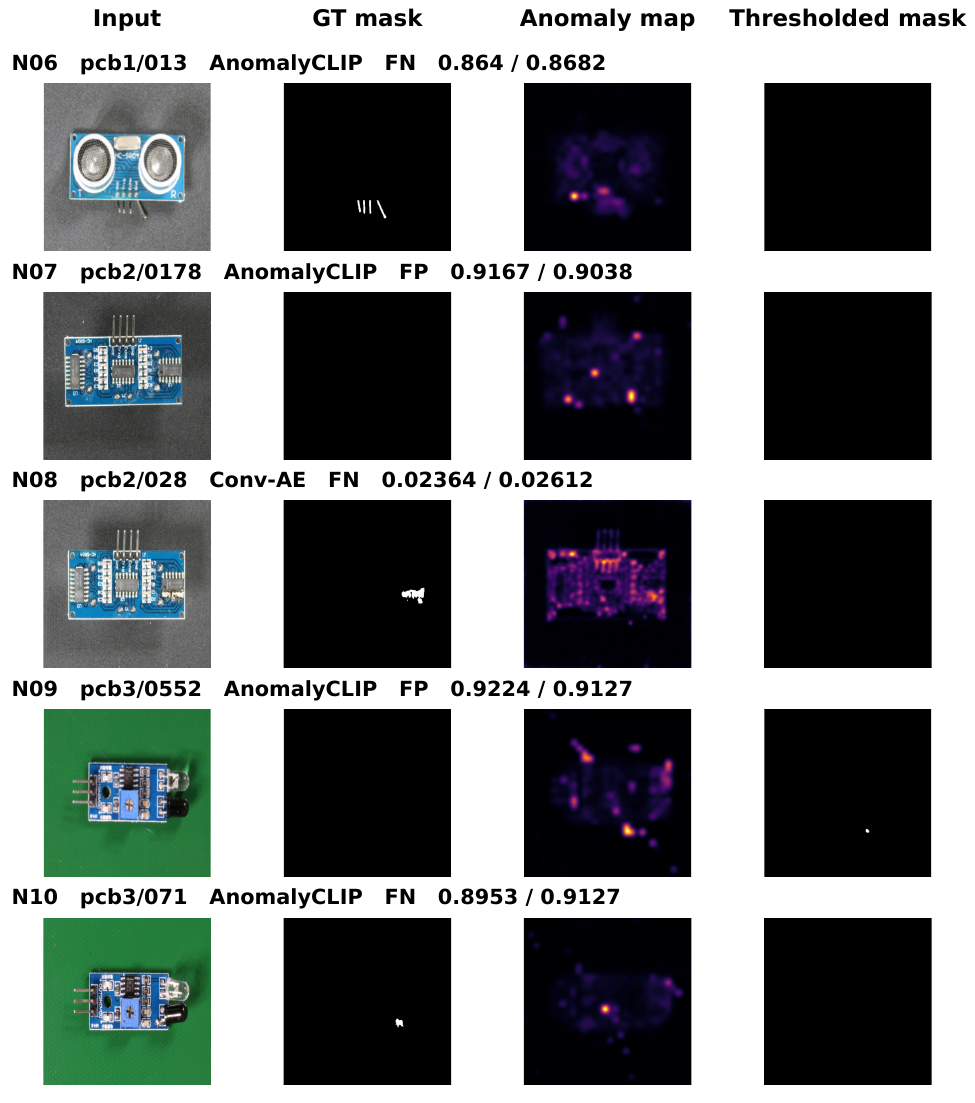}\par\vspace{5pt}
\includegraphics[width=.468\textwidth]{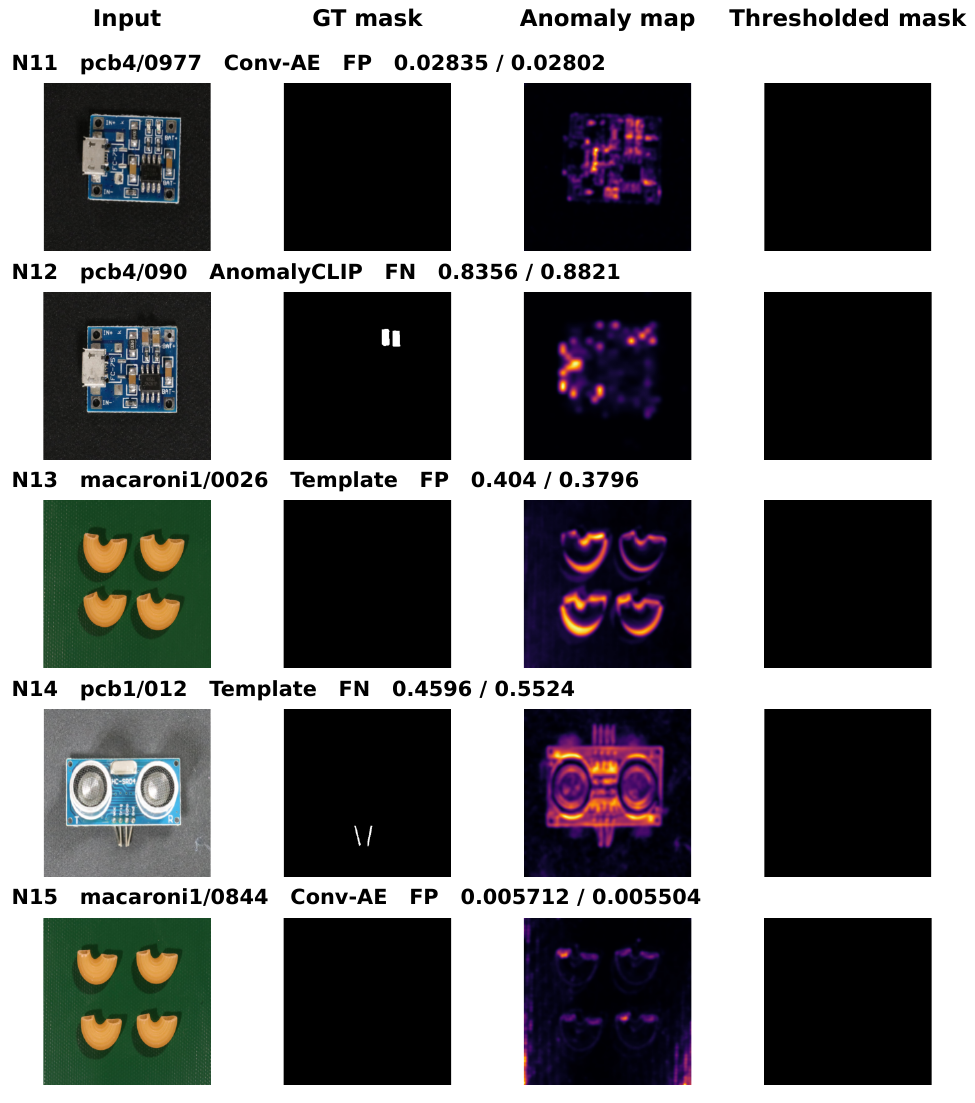}\hfill
\includegraphics[width=.468\textwidth]{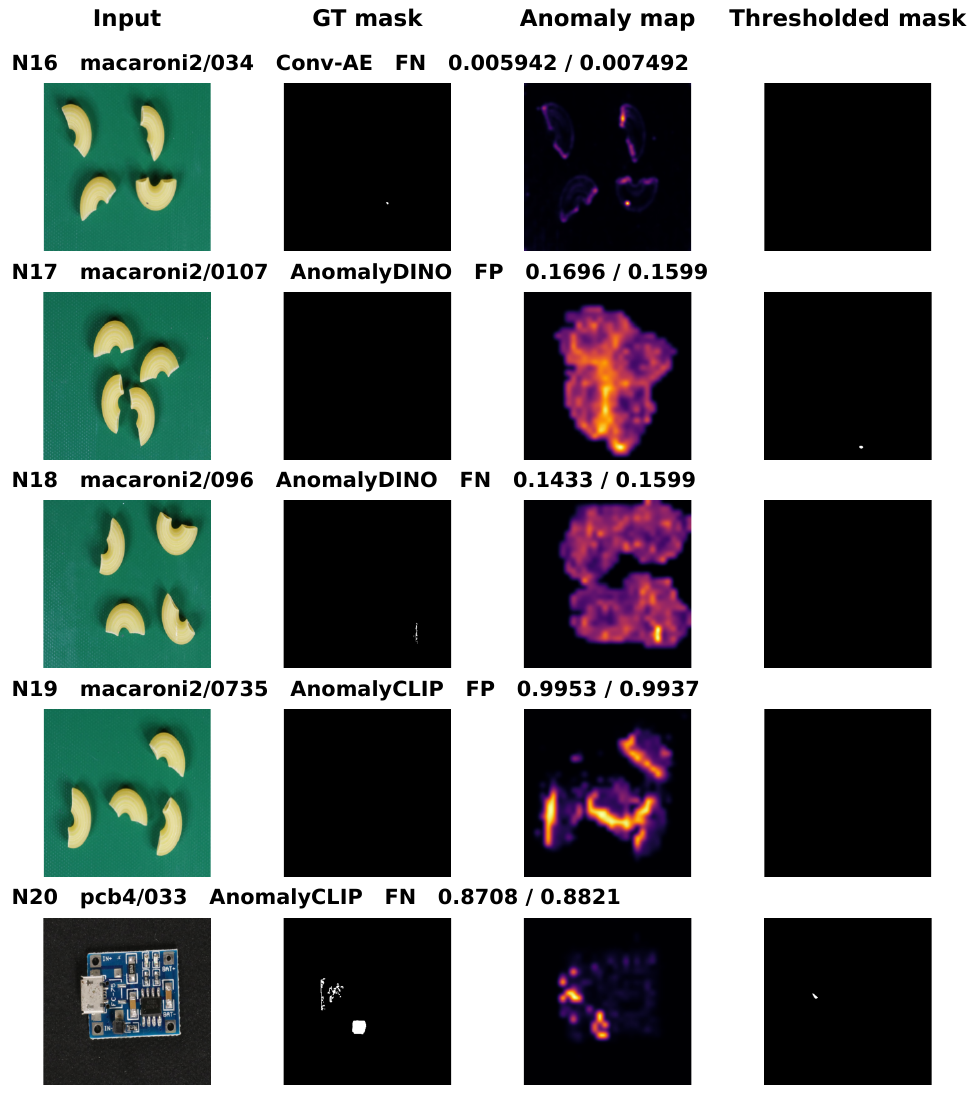}
\caption{\textbf{Baseline error atlas (\texttt{N01--N20}).} \emph{Top left (\texttt{N01--N05}).} False alarms on normal surfaces, contours, or components (\texttt{N01, N03, N05}) and missed tiny or thin defects (\texttt{N02, N04}). \emph{Top right (\texttt{N06--N10}).} Missed pin deformation and small component faults (\texttt{N06, N08, N10}), plus intact-component and background false alarms (\texttt{N07, N09}). \emph{Bottom left (\texttt{N11--N15}).} Reconstruction and ECC misalignment false alarms (\texttt{N11, N13, N15}) and misses involving missing or deformed components (\texttt{N12, N14}). \emph{Bottom right (\texttt{N16--N20}).} Tiny rim misses (\texttt{N16, N18}), contour false alarms (\texttt{N17, N19}), and partial localization below the image threshold (\texttt{N20}).}
\label{fig:app:baseline_errors}
\end{figure}

\begin{figure}[p]
\centering
\includegraphics[width=.468\textwidth]{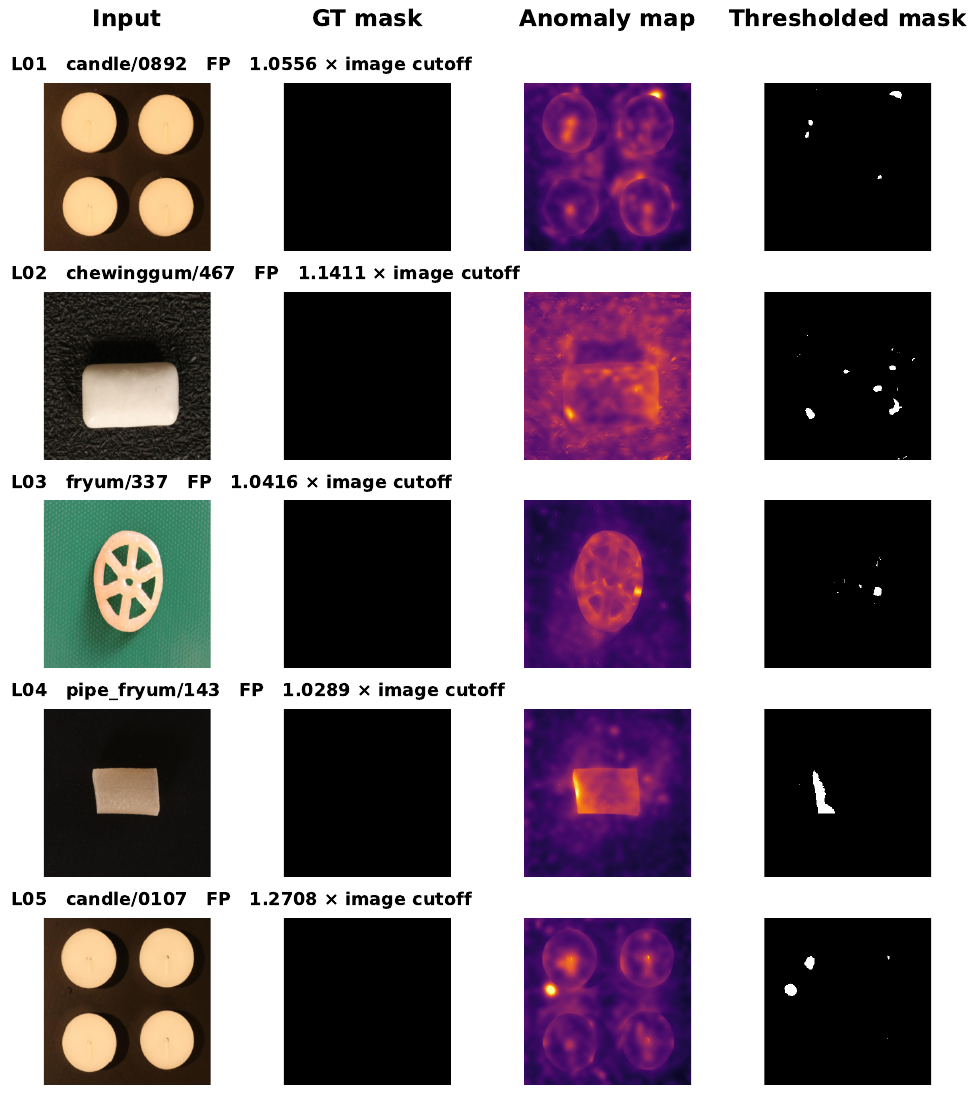}\hfill
\includegraphics[width=.468\textwidth]{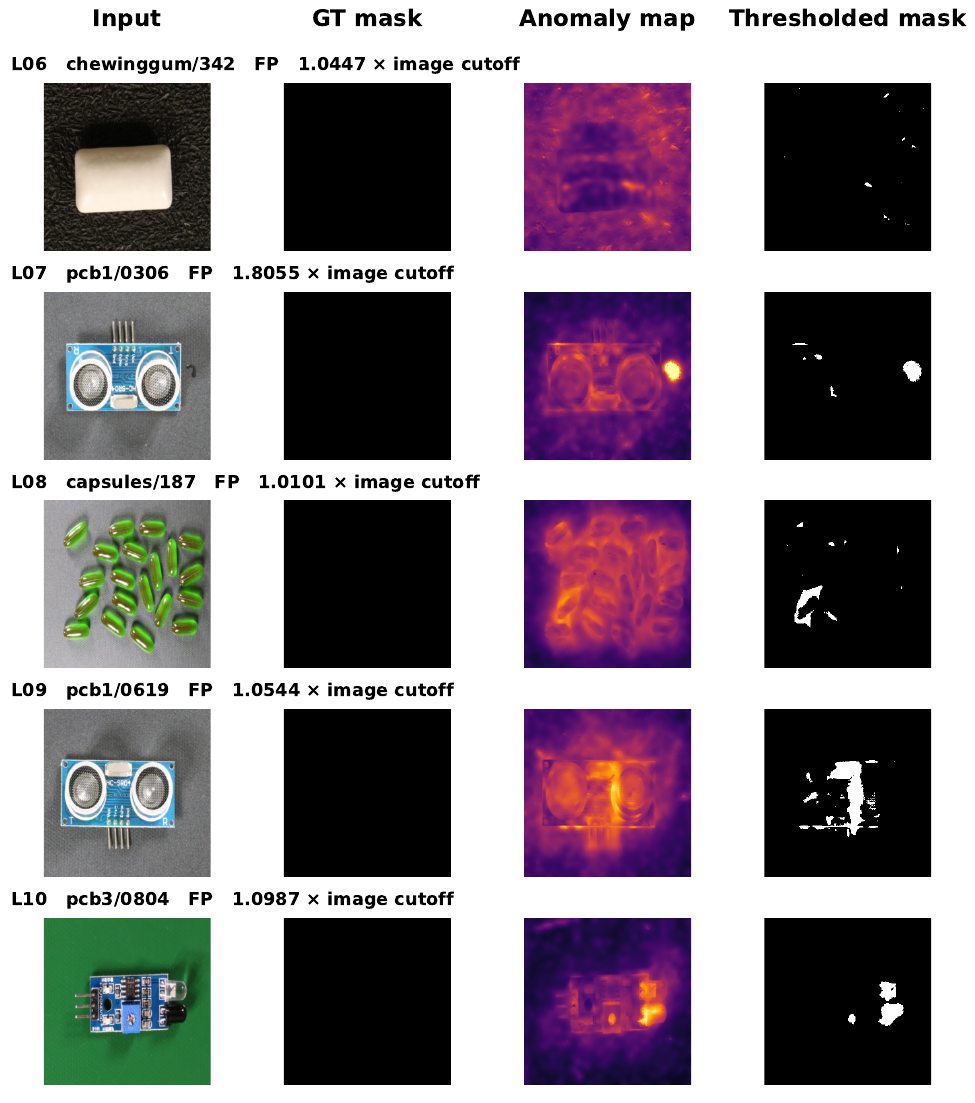}\par\vspace{5pt}
\includegraphics[width=.468\textwidth]{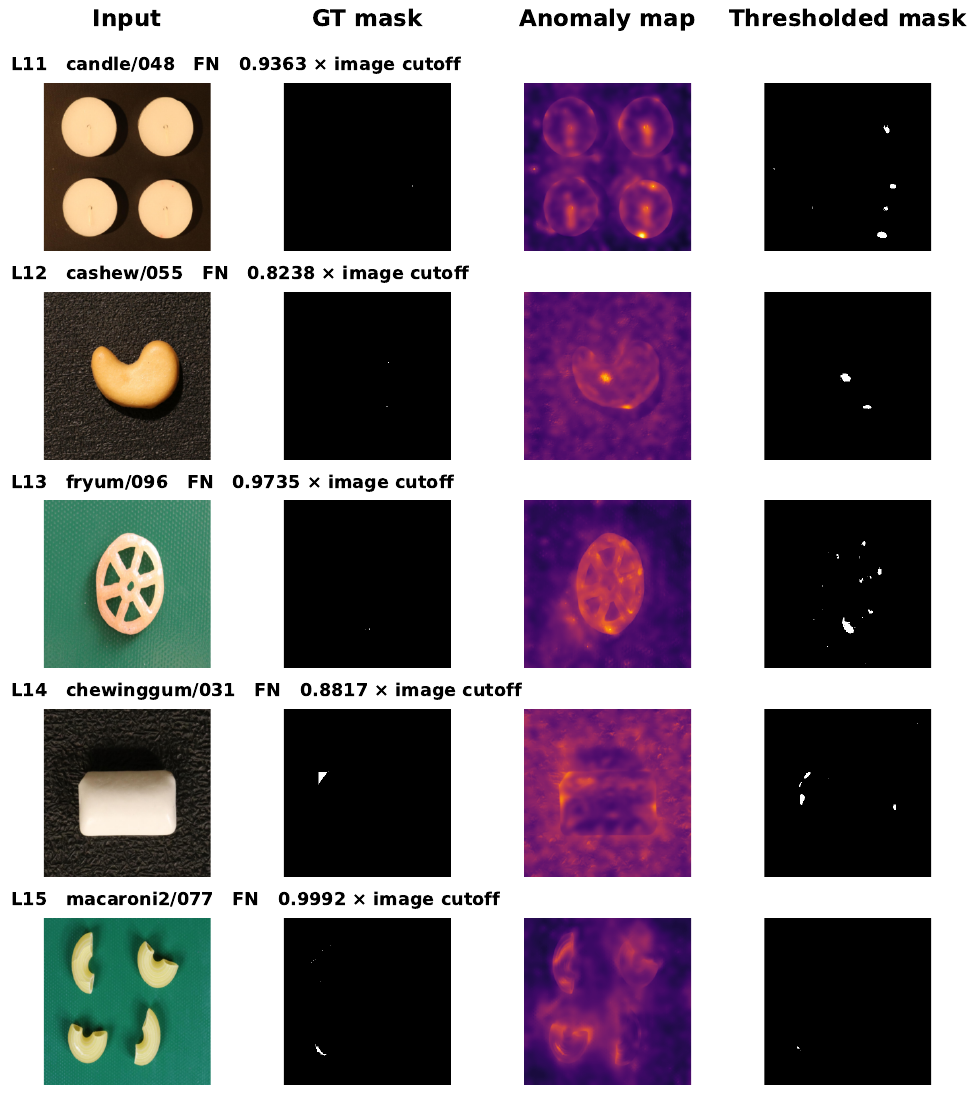}\hfill
\includegraphics[width=.468\textwidth]{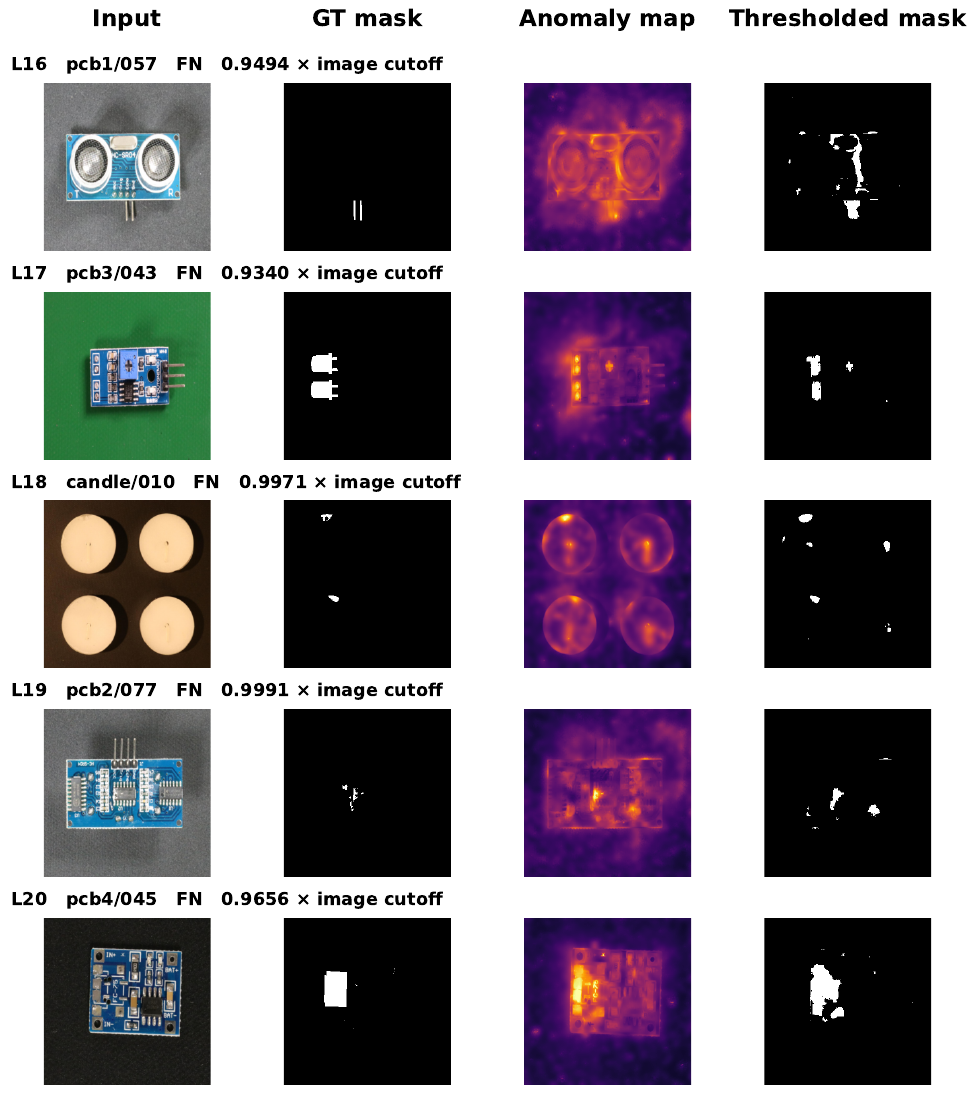}
\caption{\textbf{LoupeAD error atlas (\texttt{L01--L20}, 4-shot seed~0).} The top row shows false positives. \emph{Top left (\texttt{L01--L05}).} Rim and corner hotspots (\texttt{L01--L04}, $1.03\text{--}1.14\times\tau_{95}$) and a background speck (\texttt{L05}). \emph{Top right (\texttt{L06--L10}).} Textured substrate (\texttt{L06}), off-board particle (\texttt{L07}), and variation among intact components (\texttt{L08--L10}). The bottom row shows false negatives. \emph{Bottom left (\texttt{L11--L15}).} Sub-25-pixel surface marks localized by the pixel mask (\texttt{L11--L13}) and faint rim flaws (\texttt{L14--L15}). \emph{Bottom right (\texttt{L16--L20}).} Subtle pin or component deformations (\texttt{L16--L17}) and localized defects below the 20-normal image cutoff (\texttt{L18--L20}, $0.97\text{--}0.999\times\tau_{95}$).}
\label{fig:app:loupe_errors}
\end{figure}

\vspace{16pt}
\begin{multicols}{2}
\paragraph{Image and pixel thresholds.}
Figures~\ref{fig:app:baseline_errors} and~\ref{fig:app:loupe_errors} show the RGB input, ground-truth mask, continuous anomaly map, and thresholded binary mask for each VisA image~\cite{visa} (CC BY 4.0). For each category, an image triggers an alarm when $s(I)>\tau_{95}$, where $\tau_{95}$ is calibrated on normal images. The binary mask uses a separate pixel threshold at the 99.5th percentile of calibration-normal map pixels (RGB-guided for LoupeAD). A missed image alarm can still have high mask overlap with ground truth (\texttt{L11, L13, L18--L20}). A normal contour hotspot can exceed the image cutoff with few activated pixels (\texttt{N01, L01}).

\end{multicols}

\FloatBarrier

\twocolumn
\pdfbookmark[1]{References}{supplement.references}
\begingroup
\small
\let\paperBibitem\bibitem
\renewcommand{\bibitem}[2][]{\paperBibitem[#1]{supp.#2}}

\endgroup
\end{document}